\pdfoutput=1
\documentclass{article}
\PassOptionsToPackage{dvipsnames,table}{xcolor}
\usepackage{aibl_arxiv}

\usepackage{url}
\usepackage{amsfonts,amsmath,amssymb}
\usepackage{array,booktabs,multirow,colortbl}
\usepackage{tocloft,titletoc}
\usepackage{wrapfig}

\providecommand{\eg}{\emph{e.g}.}

\begin{document}
\suppressfloats[t]

\aiblmaketitle
  {ReFOCUS: Object-Centric Learning and Reframing for Multi-View Object Insertion}
  {Chae Yeon Lim$^{1,2,*,\dagger}$, \ Sanghyun Jo$^{1,2,*}$, \ Seong Je Oh$^{1,*}$, \ Donghwan Lee$^{1}$, \ Kyungsu Kim$^{1,\dagger}$}
  {$^{1}$Seoul National University \quad $^{2}$OGQ\\[0.15em]
   {\small $^{*}$equal contribution, $^{\dagger}$corresponding authors: \texttt{lim.cychae@gmail.com} (C.~Y.~Lim), \texttt{kyskim@snu.ac.kr} (K.~Kim)}}
  {Reference-guided multi-view object insertion requires preserving object appearance and spatial placement across camera viewpoints. Existing methods can omit inserted objects under large viewpoint changes despite plausible background reconstruction. Through attention analysis, we associate this failure with reduced attention to the edited reference and increased attention to object-free source views. We propose \emph{ReFOCUS}, which combines foreground--background balanced learning with geometry-aligned object reframing. Balanced learning strengthens foreground supervision, while reframing jointly regenerates object-centered views around a shared 3D location to improve object detail and placement. The method requires neither ground-truth target masks at inference nor per-scene 3D optimization. We also construct \emph{uCO3D-SE3D++}, comprising 10,582 multi-view insertion samples. Experiments on rendered and real-capture benchmarks show improvements in object persistence and placement. On the 45 SE3D-Wide views at angles of at least $90^\circ$, ReFOCUS raises VLM-assessed object presence from 66.7\% for Omni-3DEdit to 100\%, while achieving a Mask IoU of 0.389 versus 0.129 for the best baseline. For downstream 3D reconstruction on a 42-scene subset, our method achieves an F-score of 0.629, compared with 0.416 for the best baseline. We will publicly release code and uCO3D-SE3D++ upon publication.}
  {\aiblresource{Lab}{https://aibl.snu.ac.kr}}

\section{Introduction}
\label{sec:intro}

Diffusion-based image editing has made substantial progress in reference-guided object insertion into real-world scenes \cite{yang2023paint,chen2024anydoor,yu2025omnipaint}. In multi-view scenes, however, an inserted object must remain recognizable and correctly placed as the camera viewpoint changes. Editing views independently does not ensure consistent appearance, placement, or occlusion across cameras. Joint multi-view editing methods instead use scene information and camera relationships to coordinate the edits \cite{cao2024mvinpainter,alzayer2026coupled,zhao2025tinker}.

\begin{wrapfigure}{r}{0.42\textwidth}
\vspace{-0.8em}
\centering
\includegraphics[width=\linewidth]{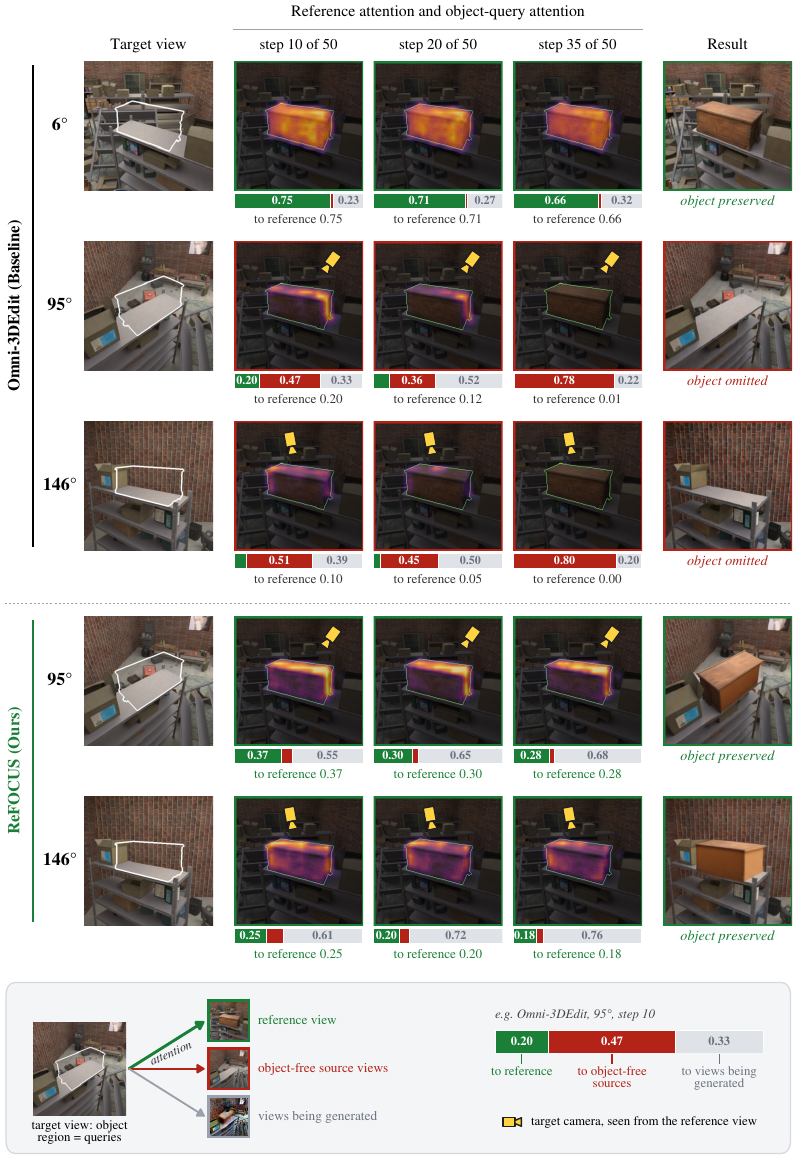}
\caption{\textbf{Reference attention and object persistence.}
[CVPR'26] Omni-3DEdit (Baseline)~\cite{liyi2026omni} omits objects at large viewpoint changes,
whereas ReFOCUS preserves them. Bars show attention distribution across input groups,
with values below indicating the total reference attention.}
\label{fig:attention}
\end{wrapfigure}

Conventional 3D editing methods typically use explicit scene representations and iterative optimization \cite{haque2023instruct,mirzaei2023spin,chen2024gaussianeditor,lee2025editsplat}. Recent methods such as MVInpainter, TINKER, and Omni-3DEdit~\cite{liyi2026omni} generate edited multi-view images with less reliance on per-scene optimization. Yet these methods can produce plausible backgrounds while weakening or entirely omitting the inserted object. We refer to this failure as \emph{object omission}. It occurs particularly when the object occupies a small image region or the target viewpoint differs substantially from the reference viewpoint. We examine this failure by analyzing the attention distributions of Omni-3DEdit across viewpoints. Figure~\ref{fig:attention} shows that attention to the edited reference decreases as the viewpoint difference increases. At $95^\circ$ and $146^\circ$, reference attention drops to 0.12 and 0.05, respectively, and the object disappears. ReFOCUS preserves the object at both viewpoints, with reference attention of 0.30 and 0.20, respectively. This example suggests that reduced attention to the reference is associated with object omission. Consistent background generation alone does not ensure that the edit is preserved.

\Needspace*{30\baselineskip}
We propose \emph{ReFOCUS} to address two limitations: imbalanced foreground--background supervision during training, which contributes to object omission, and limited spatial representation of small objects during inference, which degrades object detail and placement. First, because small objects occupy relatively few pixels, a spatially averaged reconstruction loss assigns little weight to errors in the object region. We use foreground--background balanced learning to give object and background errors equal weight, without modifying the pretrained architecture. Second, small or distant objects occupy few latent tokens at a fixed generation resolution. We therefore introduce geometry-aligned object reframing. The method estimates a common 3D object location, rotates virtual cameras toward that location, and jointly regenerates object-centered views at higher effective resolution. The refined regions are composited into the original views without ground-truth target masks or per-scene 3D optimization.

We also construct \emph{uCO3D-SE3D++}, a pseudo-paired dataset containing 10,204 real-world and 378 rendered multi-view insertion samples. We evaluate object appearance, placement, and persistence on rendered and real-capture benchmarks. On the 45 SE3D-Wide views at angles of at least $90^\circ$, ReFOCUS raises VLM-assessed object presence from 66.7\% for Omni-3DEdit to 100\% (Table~\ref{tab:main_results}). In the same bin, it achieves a Mask IoU of 0.389, compared with 0.129 for TRELLIS~\cite{xiang2025structured}, the best baseline on this metric. For downstream 3D reconstruction with VGGT on 42 scenes, it achieves an object-level F-score of 0.629, compared with 0.416 for the best baseline.

Our contributions are as follows:

\textbullet\enspace We characterize \emph{object omission} in reference-guided multi-view insertion and observe that it is associated with reduced reference attention at large viewpoint differences.

\textbullet\enspace We introduce \emph{ReFOCUS}, which combines foreground--background balanced learning with geometry-aligned object reframing to improve object persistence and placement without changing the pretrained architecture or optimizing a 3D representation for each scene.

\textbullet\enspace We construct \emph{uCO3D-SE3D++}, a pseudo-paired multi-view insertion dataset, and evaluate ReFOCUS on rendered and real-capture benchmarks, including downstream object-level 3D reconstruction.
\section{Related Work}

\begin{table}[!t]
\centering
\caption{\textbf{Comparison of insertion and editing methods.}
Task support indicates reference conditioning and multi-view
output capabilities. Geometry and object control summarizes
geometric guidance, foreground supervision, refinement,
and cross-view reframing. Data and efficiency describes
removal-based training pairs and per-scene optimization.}
\label{tab:comparison}

\vspace{3pt}
\begingroup

\ifdefined\checkmark
  \def\rfyes{\textcolor[HTML]{1E8449}{\ensuremath{\checkmark}}}
\else
  \def\rfyes{\textcolor[HTML]{1E8449}{\ensuremath{\surd}}}
\fi

\def\rfno{\textcolor[HTML]{C62828}{\ensuremath{\times}}}

\definecolor{rfgroup}{RGB}{239,240,242}
\definecolor{rfhead}{RGB}{245,246,248}
\definecolor{rfours}{RGB}{228,241,232}
\definecolor{rfseparator}{RGB}{185,190,195}

\newcommand{\rfsep}{%
  \color{rfseparator}\vrule width 0.5pt
}

\small
\setlength{\tabcolsep}{3pt}
\renewcommand{\arraystretch}{1.18}

\fitbox{%
\begin{tabular}{@{}lcc!{\rfsep}cccc!{\rfsep}cc@{}}

\hline
\noalign{\vskip 3pt}

\rowcolor{rfhead}
&
\multicolumn{2}{c!{\rfsep}}{%
  \textbf{Task Support}}
&
\multicolumn{4}{c!{\rfsep}}{%
  \textbf{Geometry \& Object Control}}
&
\multicolumn{2}{c}{%
  \textbf{Data \& Efficiency}}
\\

\noalign{\vskip 2pt}

\cline{2-3}
\cline{4-7}
\cline{8-9}

\noalign{\vskip 2pt}

Method
& \shortstack{Reference\\image}
& \shortstack{Edited\\multi-view RGB}
& \shortstack{3D geometry\\guidance}
& \shortstack{Object-weighted\\supervision}
& \shortstack{Second-pass\\refinement}
& \shortstack{Cross-view\\reframing}
& \shortstack{Removal-based\\multi-view pairs}
& \shortstack{No per-scene\\optimization}
\\

\noalign{\vskip 3pt}
\hline

\rowcolor{rfgroup}
\multicolumn{9}{@{}l}{%
  \cellcolor{rfgroup}%
  \textbf{(a) Reference-guided object insertion}}
\\

Single-image insertion~\cite{
song2023objectstitch,
chen2024anydoor,
song2024imprint,
yu2025omnipaint,
winter2025objectmate,
song2026insert}
& \rfyes & \rfno
& \rfno & \rfno & \rfno & \rfno
& \rfno & \rfyes
\\

DIRECT~\cite{gong2026direct} \venue{ICML'26}
& \rfyes & \rfno
& \rfyes & \rfno & \rfno & \rfno
& \rfno & \rfyes
\\

\rowcolor{rfgroup}
\multicolumn{9}{@{}l}{%
  \cellcolor{rfgroup}%
  \textbf{(b) Multi-view edit propagation}}
\\

MVInpainter~\cite{cao2024mvinpainter} \venue{NeurIPS'24}
& \rfyes & \rfyes
& \rfno & \rfno & \rfno & \rfno
& \rfno & \rfyes
\\

Coupled Diffusion Sampling~\cite{alzayer2026coupled} \venue{CVPR'26}
& \rfyes & \rfyes
& \rfyes & \rfno & \rfno & \rfno
& \rfno & \rfyes
\\

TINKER~\cite{zhao2025tinker} \venue{ICLR'26}
& \rfyes & \rfyes
& \rfyes & \rfno & \rfno & \rfno
& \rfno & \rfyes
\\

Omni-3DEdit~\cite{liyi2026omni} \venue{CVPR'26}
& \rfyes & \rfyes
& \rfyes & \rfno & \rfno & \rfno
& \rfyes & \rfyes
\\

JointEdit3D~\cite{zhu2026jointedit3d} \venue{arXiv'26}
& \rfyes & \rfyes
& \rfyes & \rfyes & \rfno & \rfno
& \rfno & \rfyes
\\

\rowcolor{rfgroup}
\multicolumn{9}{@{}l}{%
  \cellcolor{rfgroup}%
  \textbf{(c) Region refinement and 3D scene editing}}
\\

HierEdit~\cite{zhang2026hieredit} \venue{CVPR'26}
& \rfno & \rfno
& \rfno & \rfno & \rfyes & \rfno
& \rfno & \rfyes
\\

ReFocusEraser~\cite{zheng2026refocuseraser} \venue{ICLR'26}
& \rfno & \rfno
& \rfno & \rfno & \rfyes & \rfno
& \rfno & \rfyes
\\

InstaInpaint~\cite{you2026instainpaint} \venue{NeurIPS'25}
& \rfyes & \rfno
& \rfyes & \rfno & \rfno & \rfno
& \rfno & \rfyes
\\

Explicit 3D editors~\cite{
haque2023instruct,
chen2024gaussianeditor,
lee2025editsplat}
& \rfno & \rfno
& \rfyes & \rfno & \rfno & \rfno
& \rfno & \rfno
\\

\hline

\rowcolor{rfours}
\textbf{ReFOCUS (Ours)}
& \rfyes & \rfyes
& \rfyes & \rfyes & \rfyes & \rfyes
& \rfyes & \rfyes
\\

\hline

\end{tabular}%
}

\endgroup
\end{table}

\subsection{Reference-guided object insertion}
Reference-guided editing methods insert a specified object into a target scene while preserving its identity. Paint by Example~\cite{yang2023paint} and ObjectStitch~\cite{song2023objectstitch} established exemplar-based compositing. AnyDoor~\cite{chen2024anydoor}, IMPRINT~\cite{song2024imprint}, IP-Adapter~\cite{ye2023ip}, and MimicBrush~\cite{chen2024zero} improve reference conditioning and appearance preservation. ObjectMate~\cite{winter2025objectmate} uses recurring object instances to supervise composition, while OmniPaint~\cite{yu2025omnipaint} and Insert Anything~\cite{song2026insert} extend object insertion and editing. Other methods incorporate geometric information. DIRECT~\cite{gong2026direct} uses 3D constraints; LaConIC~\cite{maillard2025laconic} uses 3D scene layouts; Bifr\"ost~\cite{li2024bifrost} predicts a 2.5D object location with a multimodal LLM and conditions compositing on depth; and Depth-to-RGB (D2R)~\cite{jo2026depth} predicts composite depth for reference-based insertion. Paired training data remain difficult to obtain. ObjectDrop~\cite{winter2024objectdrop} and Paint by Inpaint~\cite{wasserman2025paint} derive insertion pairs from object removal, whereas ORIDa~\cite{kim2025orida} provides real-world compositions. These approaches primarily address individual images rather than the persistence of inserted objects across multiple views.

\subsection{Multi-view edit propagation}
Multi-view generation, video diffusion, and scene completion provide priors for synthesizing related scene views \cite{huang2025mv,gao2024cat3d,jiang2025vace,weber2025fillerbuster}. Several methods use these priors to propagate image edits. MVInpainter~\cite{cao2024mvinpainter} uses video priors and reference attention to inpaint masked target views without camera poses. Coupled Diffusion Sampling~\cite{alzayer2026coupled} couples the sampling trajectories of a 2D editor and a camera-conditioned multi-view model without training. TINKER~\cite{zhao2025tinker} propagates edits from one or a few reference views and uses depth-conditioned generation for scene completion. Omni-3DEdit~\cite{liyi2026omni}, the closest method to ours, adapts a pretrained multi-view generator with LoRA using synthetically constructed edit pairs. For object addition, it uses synthesized object-removed views as inputs and the original captured views as targets, reversing its removal pairs. The model conditions jointly on source views and an edited reference. We find that Omni-3DEdit can preserve the background while omitting the inserted object in target views where it should remain visible. This occurs especially when the object is small or the reference and target cameras differ substantially in viewpoint. ReFOCUS addresses these cases by balancing foreground and background training losses and refining object regions jointly across views during inference.

\subsection{Region refinement and 3D scene editing}
A second generation pass can improve visual quality in small edited regions. HierEdit~\cite{zhang2026hieredit} refines local regions after global editing, and ReFocusEraser~\cite{zheng2026refocuseraser} uses camera-adaptive zoom for small-object removal. Diffusion Handles~\cite{pandey2024diffusion} estimates depth to lift object activations into 3D, transform them, and project them back into the image. These methods operate on single images. For multi-view editing, the refinement regions must also correspond to the same object across cameras. One solution is to construct an explicit 3D scene representation. InstaInpaint~\cite{you2026instainpaint} predicts an edited 3D scene from an image-space proposal, whereas other methods optimize a NeRF~\cite{haque2023instruct,mirzaei2023spin} or a 3D Gaussian representation \cite{kerbl20233d,chen2024gaussianeditor,lee2025editsplat} for each scene. ReFOCUS instead lifts the reference mask into 3D using estimated depth, refines its depth scale against initial multi-view predictions, and projects the resulting 3D region into each target view for refinement. This aligns the regions across cameras without fitting a per-scene 3D representation (Table~\ref{tab:comparison}).

\section{Method}

\begin{figure}[t]
    \includegraphics[width=\linewidth]{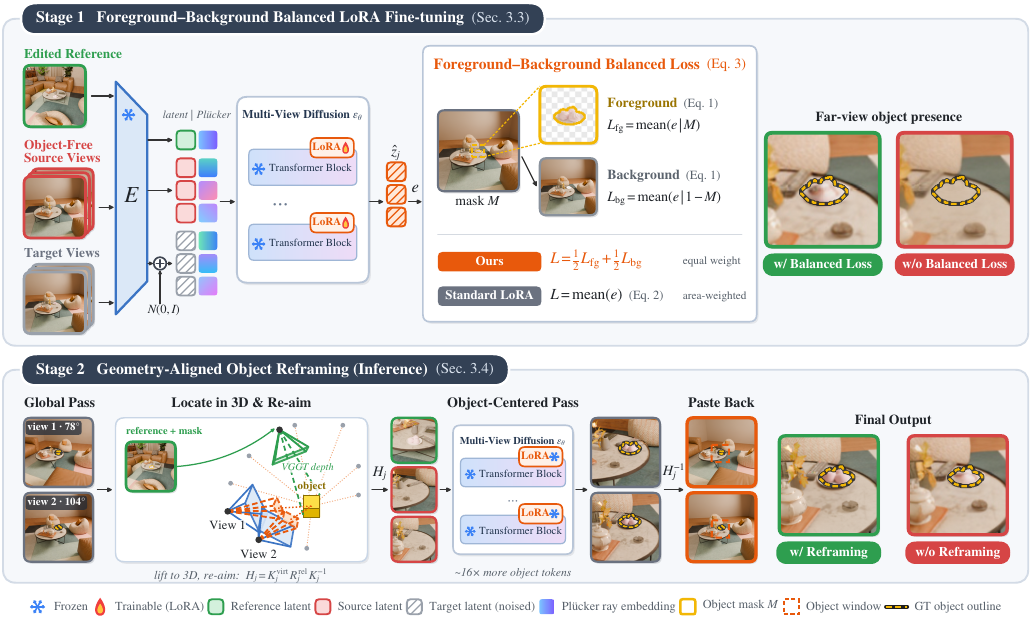}
    \caption{\textbf{Overview of ReFOCUS.} Stage 1 uses foreground--background balanced LoRA fine-tuning. Stage 2 jointly refines object-centered views using geometry-aligned reframing, without per-scene 3D optimization.}
\label{fig:method}
\end{figure}

We introduce \textbf{ReFOCUS}, an object-centric framework for reference-guided multi-view object insertion. As shown in Fig.~\ref{fig:method}, it combines two components. Foreground--background balanced learning increases the contribution of object-region errors during training. Geometry-aligned object reframing increases the effective resolution of the inserted object during inference.

\Needspace*{21\baselineskip}
\subsection{Problem Formulation}

\begin{wrapfigure}{r}{0.36\textwidth}
\vspace{-0.8em}
\centering
\includegraphics[width=\linewidth]{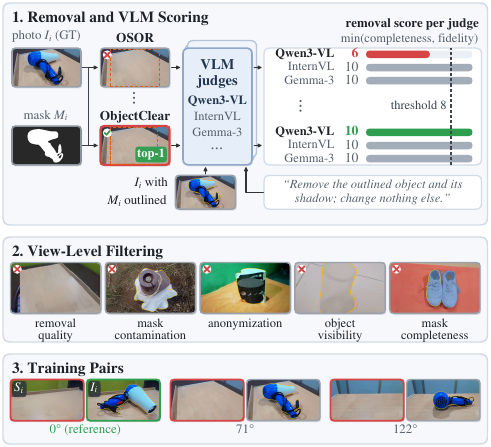}
\caption{\textbf{Construction of uCO3D-SE3D++.} OSOR and ObjectClear generate object-free views, which are filtered for quality and paired with original multi-view observations.}
\label{fig:dataset}
\end{wrapfigure}
We consider $N$ posed views of a scene with camera intrinsics $\{K_i\}_{i=1}^{N}$ and camera-to-world poses $\{T_i\}_{i=1}^{N}$. The inputs are object-free source images $\{S_i\}_{i=1}^{N}$, an edited reference image $I_r$ containing the object, and the reference object mask $M_r$. Our goal is to generate edited target views $\{\hat I_i\}_{i\neq r}$ that preserve the original scene and contain the inserted object wherever it should be visible.

Recent multi-view diffusion methods support reference-guided editing across cameras~\cite{zhao2025tinker,liyi2026omni}. However, they can weaken or omit objects that are small or seen under large viewpoint changes. We adapt a pretrained multi-view diffusion editor without modifying the backbone architecture or performing per-scene 3D optimization.

\subsection{Multi-View Insertion Data Construction}
\label{sec:data}

Training multi-view insertion requires paired views of a scene with and without the target object. Because such pairs are scarce, we construct \textbf{uCO3D-SE3D++} from uCO3D~\cite{liu2025uncommon}, as illustrated in Fig.~\ref{fig:dataset}. We remove foreground objects with OSOR~\cite{zhou2026osor} and ObjectClear~\cite{zhao2025objectclear}, which were selected for their cross-view consistency among the twelve object-removal methods that we evaluated (Appendix~\ref{sec:apx_data}). Unlike Omni-3DEdit~\cite{liyi2026omni},
we explicitly sample wide-baseline views,
requiring at least one view separated by
$60^\circ$ or more from the reference.

We assess candidates for removal on the basis of completeness and background fidelity, scoring each criterion from 0 to 10 using Qwen3-VL-32B~\cite{bai2025qwen3vl}.
For each view, we select the candidate with the highest minimum score. We retain this candidate only if both criteria score at least 8.
The selected removal regions are composited into the original images, with pixels elsewhere being preserved.
The removal process also eliminates anonymization artifacts, such as mosaic patterns, associated with the target objects. We then filter the views based on the presence of removal artifacts, mask quality, and object visibility.
Mask completeness is verified using projected 3D points.
Subsequent quality validation is performed by Qwen3-VL-32B, InternVL3.5-38B~\cite{wang2025internvl3} and Gemma-3-27B~\cite{team2025gemma}, which evaluate all retained views. Of these, 96.88\% meet the quality criteria across all three models.

The object-free images serve as source views, and the original photographs serve as object-present targets. We retain calibrated sequences with at least six valid views, including one at least $60^\circ$ from the reference. The dataset contains 10,204 real-world samples across 305 categories and 378 rendered samples from SceneEdit3D, the dataset introduced with JointEdit3D~\cite{zhu2026jointedit3d}, for a total of 10,582 multi-view insertion samples.

\subsection{Foreground--Background Balanced Learning}
\label{sec:loss}

Let $z_j$ and $\hat z_j$ denote the ground-truth and predicted clean latents of target view $j$, respectively. We define the channel-averaged reconstruction error at latent location $p$ as $e_j(p)=\frac{1}{C}\|\hat z_j(p)-z_j(p)\|_2^2$, where $C$ is the number of latent channels. Let $M_j(p)\in[0,1]$ denote the object instance mask, downsampled to the latent resolution using area averaging. We compute foreground and background reconstruction losses separately:
\begin{equation}
\begin{aligned}
L_j^{\mathrm{fg}}
&=
\frac{\sum_p M_j(p)e_j(p)}
{\sum_p M_j(p)},\\
L_j^{\mathrm{bg}}
&=
\frac{\sum_p (1-M_j(p))e_j(p)}
{\sum_p (1-M_j(p))}.
\end{aligned}
\label{eq:region_loss}
\end{equation}

For views containing both regions, the standard loss can be expressed as
\begin{equation}
\begin{aligned}
L_j^{\mathrm{frame}}
&=\frac{1}{|\mathcal{P}|}
\sum_{p\in\mathcal{P}}e_j(p)\\
&=\rho_j L_j^{\mathrm{fg}}
+(1-\rho_j)L_j^{\mathrm{bg}},
\end{aligned}
\label{eq:standard_loss}
\end{equation}
where $\mathcal{P}$ denotes the latent spatial grid and $\rho_j=\frac{1}{|\mathcal{P}|}\sum_p M_j(p)$ is the area fraction of the foreground. When $\rho_j$ is small, foreground errors have little influence on the overall training loss.

We replace the area-dependent weights with a fixed foreground weight $\alpha$:
\begin{equation}
\begin{aligned}
\mathcal{L}_{\mathrm{bal}}
&=
\frac{1}{|\mathcal{J}|}
\sum_{j\in\mathcal{J}}w(\sigma)\ell_j,\\
\ell_j
&=
\begin{cases}
\alpha L_j^{\mathrm{fg}}
+(1-\alpha)L_j^{\mathrm{bg}},
& \rho_j>0,\\
L_j^{\mathrm{bg}},
& \rho_j=0,
\end{cases}
\end{aligned}
\label{eq:balanced_loss}
\end{equation}
where $\mathcal{J}$ denotes the supervised target views and $w(\sigma)$ is the noise-level weighting inherited from the pretrained diffusion model. We set $\alpha=0.5$, so the foreground and background contribute equally when both regions are present.

Across the 21,040 supervised target views of one training epoch, the mean foreground fraction of the latent grid is 11.3\% (median 5.5\%; Appendix~\ref{sec:apx_loss}). With $\alpha=0.5$, the nominal foreground weight is approximately $4.4\times$ larger at the mean area fraction and $9.1\times$ larger at the median than under the standard loss. No additional network parameters are required. Region-balanced objectives have also been used for single-image and video insertion~\cite{li2026insertfuse,chen2025omniinsert}; we adopt equal foreground--background weighting for multi-view LoRA adaptation to mitigate object omission.

\subsection{Geometry-Aligned Object Reframing}
\label{sec:reframing}

At fixed resolution, small objects occupy few latent tokens, which limits the detail available for generation. We use a second inference pass with virtual cameras oriented toward a common 3D object location to increase the object's effective spatial resolution. This pass does not require object masks for the target views or ground-truth 3D geometry.

We first generate edited target views $\{\hat I_j^{(1)}\}$ using the original cameras (\emph{global pass}). We lift the reference mask $M_r$ into a 3D point set $\mathcal{X}$ using VGGT~\cite{wang2025vggt} depth aligned to the input camera poses. To account for depth uncertainty, we scale these points along the reference camera rays: $\mathcal{X}(f)=\{c_r+f(x-c_r)\mid x\in\mathcal{X}\}$, where $c_r$ is the reference camera center. We choose the scale that best aligns reprojected points with changes in the global pass target images:

\begingroup
\small
\begin{equation}
f^\ast=\arg\max_{f\in[0.5,1.5]}
\frac{1}{|\mathcal{J}||\mathcal{X}|}
\sum_{j\in\mathcal{J}}
\sum_{x\in\mathcal{X}(f)}
B_j(\pi_j(x))
-\lambda|f-1|,
\label{eq:depth_vote}
\end{equation}
\endgroup

where $\mathcal{J}$ denotes the target views, $B_j$ is a change mask obtained from the blurred difference between $\hat I_j^{(1)}$ and the source $S_j$, $\pi_j$ denotes camera projection, and $\lambda=0.02$.

After depth calibration, we remove outliers and
extend the calibrated points along the reference
camera rays by up to $0.6\,e_{\mathrm{obj}}$, where $e_{\mathrm{obj}}$ denotes the estimated object width, to account for
unobserved object thickness.
The resulting point set defines a shared
\emph{3D window}, whose projection into view $j$
determines a square \emph{object window} of side
$s_j$, set to $1.6$ times the larger projected extent. For each view, we construct a virtual camera that retains the original camera center and rotates toward the center of the projected 3D window.
Unlike conventional cropping, this preserves a
centered principal point while enabling
geometry-consistent multi-view generation.
All cameras share the zoom factor $\zeta=\mathrm{clip}(W_{\mathrm{img}}/\max_j s_j,1,4)$,
where $W_{\mathrm{img}}$ is the image width.
The rotation-induced homography is
$H_j=K_j^{\mathrm{virt}}R_j^{\mathrm{rel}}K_j^{-1}$,
where $R_j^{\mathrm{rel}}$ is the relative rotation
from the original to the virtual camera and
$K_j^{\mathrm{virt}}$ scales the focal length
of $K_j$ by $\zeta$.
We warp the source images and edited reference
into these virtual cameras and jointly regenerate
the target views with the same model
(\emph{object-centered pass}). The refined outputs are inverse-warped and
composited onto the original source views (details in Appendix~\ref{sec:apx_method}):
\begin{equation}
\hat I_j=(1-\Omega_j)S_j+ \Omega_j\mathcal{W}(\hat I_j^{(2)};H_j^{-1}),
\label{eq:paste}
\end{equation}
where $\mathcal{W}$ denotes image warping and
$\Omega_j$ is a feathered mask derived from the
projected object points.

\section{Experiments}
\label{sec:experiments}

\definecolor{rfgroup}{RGB}{239,240,242}

\begin{figure}[!t]
\centering
\includegraphics[width=\textwidth]{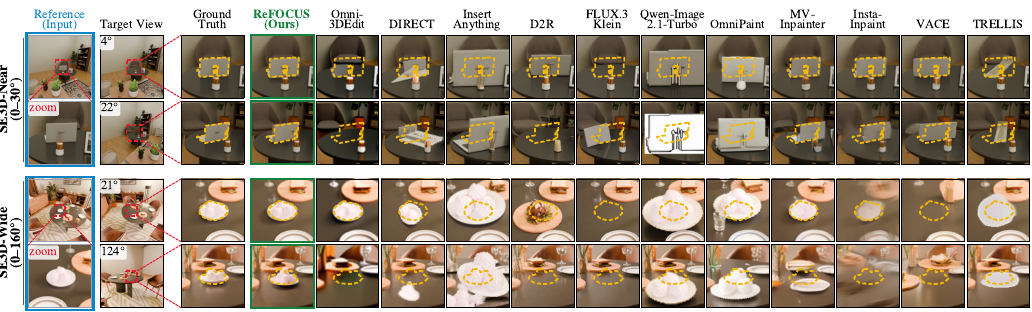}
\caption{\textbf{Qualitative comparison on SE3D-Near and SE3D-Wide.} Object regions are enlarged; ReFOCUS results are outlined in green. Angles indicate reference-to-target viewpoint differences.}
\label{fig:qualitative_comparison}
\end{figure}

\begin{table}[!t]
\centering
\caption{\textbf{Quantitative comparison on SE3D-Near and SE3D-Wide.} SE3D-Near contains 690 views from 138 scenes; the 475 views of SE3D-Wide (55 scenes) are grouped by angle at the object. Geo is reported for Wide views at $\geq30^\circ$. Best/second-best results are \textbf{bold}/\underline{underlined}, including ties.}
\label{tab:main_results}
\small
\setlength{\tabcolsep}{3pt}
\renewcommand{\arraystretch}{1.12}
\fitbox{%
\begin{tabular}{@{}c@{}}
\begin{tabular}{@{}l*{16}{r}@{}}
\toprule
Method & \multicolumn{5}{c}{\textbf{SE3D-Near}} & \multicolumn{11}{c}{\textbf{SE3D-Wide}} \\
\cmidrule(lr){2-6} \cmidrule(lr){7-17}
& \multicolumn{5}{c}{$0$--$30^\circ$ ($n=690$)} & \multicolumn{5}{c}{$0$--$30^\circ$ ($n=322$)} & \multicolumn{6}{c}{$30$--$60^\circ$ ($n=81$)} \\
\cmidrule(lr){2-6}\cmidrule(lr){7-11}\cmidrule(lr){12-17}
& IoU$\uparrow$ & LPIPS$\downarrow$ & Pres.$\uparrow$ & SC$\uparrow$ & PQ$\uparrow$ & IoU$\uparrow$ & LPIPS$\downarrow$ & Pres.$\uparrow$ & SC$\uparrow$ & PQ$\uparrow$ & IoU$\uparrow$ & LPIPS$\downarrow$ & Geo$\uparrow$ & Pres.$\uparrow$ & SC$\uparrow$ & PQ$\uparrow$ \\
\midrule
\rowcolor{rfgroup}\multicolumn{17}{@{}l}{\cellcolor{rfgroup}\textbf{(a) Single-view insertion and editing}} \\
AnyDoor~\cite{chen2024anydoor} \venue{CVPR'24}
& .192 & .446 & 96.8 & .852 & .728 & .156 & .475 & 93.8 & .801 & .698 & .135 & .460 & .361 & \underline{95.1} & .774 & .685 \\
OmniPaint~\cite{yu2025omnipaint} \venue{ICCV'25}
& .249 & .424 & 95.7 & .834 & .732 & .229 & .442 & \textbf{96.6} & .847 & .749 & .180 & .451 & .439 & \underline{95.1} & .853 & .762 \\
Insert Anything~\cite{song2026insert} \venue{AAAI'26}
& .195 & .404 & \textbf{97.5} & \underline{.931} & .839 & .162 & .442 & \underline{96.0} & .872 & .794 & .148 & .447 & .398 & 92.6 & .816 & .754 \\
DIRECT~\cite{gong2026direct} \venue{ICML'26}
& .421 & .403 & 81.9 & .699 & .599 & .392 & .407 & 84.2 & .769 & .667 & .255 & .431 & .521 & 82.7 & .732 & .626 \\
D2R~\cite{jo2026depth} \venue{arXiv'26}
& .236 & .433 & 88.6 & .773 & .745 & .207 & .467 & 89.4 & .682 & .698 & .166 & .468 & .432 & 79.0 & .622 & .621 \\
FLUX.3-Klein~\cite{bfl2026flux3klein} \venue{Released 2026-10}
& .062 & .476 & 60.7 & .567 & .524 & .072 & .473 & 66.5 & .610 & .572 & .065 & .480 & .257 & 65.4 & .631 & .591 \\
Qwen-Image-2.1-Turbo~\cite{qwen2026image21turbo} \venue{Released 2026-10}
& .218 & .407 & 95.7 & .929 & \underline{.896} & .195 & .427 & 90.1 & \underline{.891} & \underline{.833} & .158 & .444 & .485 & 90.1 & \underline{.883} & \underline{.826} \\
\midrule
\rowcolor{rfgroup}\multicolumn{17}{@{}l}{\cellcolor{rfgroup}\textbf{(b) Multi-view and video}} \\
MVInpainter~\cite{cao2024mvinpainter} \venue{NeurIPS'24}
& .525 & .246 & 91.6 & .723 & .630 & \underline{.458} & .293 & 94.1 & .737 & .626 & \underline{.302} & \underline{.370} & \underline{.672} & 92.6 & .701 & .588 \\
VACE~\cite{jiang2025vace} \venue{ICCV'25}
& .423 & .281 & 90.6 & .808 & .743 & .347 & .334 & 93.8 & .789 & .715 & .229 & .388 & .566 & 91.4 & .720 & .653 \\
Fillerbuster~\cite{weber2025fillerbuster} \venue{3DV'26}
& .511 & .262 & 87.0 & .694 & .593 & .447 & .301 & 93.2 & .726 & .606 & .284 & .407 & .586 & 79.0 & .560 & .459 \\
Omni-3DEdit~\cite{liyi2026omni} \venue{CVPR'26}
& .295 & .278 & 81.0 & .686 & .589 & .287 & .307 & 83.5 & .709 & .598 & .167 & .396 & .551 & 72.8 & .593 & .499 \\
\midrule
\rowcolor{rfgroup}\multicolumn{17}{@{}l}{\cellcolor{rfgroup}\textbf{(c) 3D-based}} \\
TRELLIS~\cite{xiang2025structured} \venue{CVPR'25}
& .464 & .431 & 79.0 & .537 & .479 & .422 & .456 & 85.7 & .602 & .509 & .287 & .464 & .461 & 76.5 & .522 & .452 \\
Gen. Obj. Insertion~\cite{zhong2025generative} \venue{VisInf'25}
& .449 & .282 & 82.5 & .680 & .592 & .383 & .337 & 85.7 & .664 & .561 & .195 & .427 & .509 & 67.9 & .479 & .400 \\
InstaInpaint~\cite{you2026instainpaint} \venue{NeurIPS'25}
& \underline{.555} & \underline{.173} & 93.9 & .899 & .831 & \underline{.458} & \underline{.241} & 90.1 & .836 & .738 & .236 & .379 & .507 & 66.7 & .533 & .422 \\
\midrule
\rowcolor{ForestGreen!12}
\textbf{ReFOCUS (Ours)}
& \textbf{.610} & \textbf{.163} & \underline{97.2} & \textbf{.959} & \textbf{.920} & \textbf{.582} & \textbf{.200} & \underline{96.0} & \textbf{.938} & \textbf{.888} & \textbf{.484} & \textbf{.284} & \textbf{.916} & \textbf{97.5} & \textbf{.923} & \textbf{.851} \\
\bottomrule

\end{tabular}\\[8pt]
\begin{tabular}{@{}l*{12}{r}@{}}
\toprule
Method & \multicolumn{12}{c}{\textbf{SE3D-Wide}} \\
\cmidrule(lr){2-13}
& \multicolumn{6}{c}{$60$--$90^\circ$ ($n=27$)} & \multicolumn{6}{c}{$\geq90^\circ$ ($n=45$)} \\
\cmidrule(lr){2-7}\cmidrule(lr){8-13}
& IoU$\uparrow$ & LPIPS$\downarrow$ & Geo$\uparrow$ & Pres.$\uparrow$ & SC$\uparrow$ & PQ$\uparrow$ & IoU$\uparrow$ & LPIPS$\downarrow$ & Geo$\uparrow$ & Pres.$\uparrow$ & SC$\uparrow$ & PQ$\uparrow$ \\
\midrule
\rowcolor{rfgroup}\multicolumn{13}{@{}l}{\cellcolor{rfgroup}\textbf{(a) Single-view insertion and editing}} \\
AnyDoor~\cite{chen2024anydoor} \venue{CVPR'24}
& .066 & .439 & .303 & \textbf{100.0} & .674 & .600 & .079 & .417 & .312 & 93.3 & .673 & .624 \\
OmniPaint~\cite{yu2025omnipaint} \venue{ICCV'25}
& .081 & .421 & .384 & \textbf{100.0} & \underline{.833} & .733 & .102 & .391 & .471 & \textbf{100.0} & \underline{.838} & .771 \\
Insert Anything~\cite{song2026insert} \venue{AAAI'26}
& .071 & .405 & .345 & 92.6 & .767 & .737 & .090 & .394 & .328 & \underline{97.8} & .722 & .696 \\
DIRECT~\cite{gong2026direct} \venue{ICML'26}
& .012 & .451 & .265 & 55.6 & .478 & .426 & .090 & .425 & .451 & 88.9 & .769 & .669 \\
D2R~\cite{jo2026depth} \venue{arXiv'26}
& .075 & .433 & .261 & 66.7 & .519 & .507 & .079 & .409 & .230 & 64.4 & .407 & .433 \\
FLUX.3-Klein~\cite{bfl2026flux3klein} \venue{Released 2026-10}
& .078 & .446 & .392 & 77.8 & .756 & .730 & .061 & .450 & .488 & 82.2 & .804 & .767 \\
Qwen-Image-2.1-Turbo~\cite{qwen2026image21turbo} \venue{Released 2026-10}
& .095 & .407 & .500 & \underline{96.3} & \textbf{.930} & \textbf{.874} & .118 & .415 & \underline{.551} & \underline{97.8} & \textbf{.922} & \textbf{.876} \\
\midrule
\rowcolor{rfgroup}\multicolumn{13}{@{}l}{\cellcolor{rfgroup}\textbf{(b) Multi-view and video}} \\
MVInpainter~\cite{cao2024mvinpainter} \venue{NeurIPS'24}
& \underline{.141} & .400 & .544 & 88.9 & .533 & .470 & .100 & .405 & .387 & 64.4 & .458 & .398 \\
VACE~\cite{jiang2025vace} \venue{ICCV'25}
& .079 & .416 & .352 & 88.9 & .470 & .581 & .098 & \underline{.361} & .324 & 75.6 & .507 & .449 \\
Fillerbuster~\cite{weber2025fillerbuster} \venue{3DV'26}
& .095 & .428 & .155 & 22.2 & .137 & .111 & .059 & .445 & .004 & 2.2 & .022 & .022 \\
Omni-3DEdit~\cite{liyi2026omni} \venue{CVPR'26}
& .133 & \underline{.386} & \underline{.619} & 77.8 & .619 & .533 & .080 & .372 & .494 & 66.7 & .520 & .480 \\
\midrule
\rowcolor{rfgroup}\multicolumn{13}{@{}l}{\cellcolor{rfgroup}\textbf{(c) 3D-based}} \\
TRELLIS~\cite{xiang2025structured} \venue{CVPR'25}
& .059 & .432 & .172 & 55.6 & .367 & .330 & \underline{.129} & .410 & .276 & 84.4 & .442 & .442 \\
Gen. Obj. Insertion~\cite{zhong2025generative} \venue{VisInf'25}
& .069 & .444 & .155 & 18.5 & .096 & .085 & .067 & .422 & .112 & 22.2 & .091 & .111 \\
InstaInpaint~\cite{you2026instainpaint} \venue{NeurIPS'25}
& .028 & .451 & .006 & 0.0 & .007 & .004 & .031 & .430 & .007 & 2.2 & .016 & .016 \\
\midrule
\rowcolor{ForestGreen!12}
\textbf{ReFOCUS (Ours)}
& \textbf{.326} & \textbf{.313} & \textbf{.853} & \textbf{100.0} & .807 & \underline{.741} & \textbf{.389} & \textbf{.294} & \textbf{.796} & \textbf{100.0} & .836 & \underline{.791} \\
\bottomrule

\end{tabular}
\end{tabular}}
\end{table}

\paragraph{Datasets.}
We use two test sets derived from the SceneEdit3D (SE3D) dataset introduced with JointEdit3D~\cite{zhu2026jointedit3d}. The dataset provides paired object-present and object-free renderings from identical cameras and ground-truth object masks. SE3D-Near contains 138 scenes and 690 target views within $30^\circ$ of the reference. SE3D-Wide contains 55 scenes and 475 target views spanning $0^\circ$--$160^\circ$, including 45 views at angles of at least $90^\circ$. Viewing angles are measured between the reference and target cameras at the object. SE3D-Wide therefore includes both small and large viewpoint differences; its $0^\circ$--$30^\circ$ bin is not the SE3D-Near test set. Neither set shares objects or rooms with the training data, and both contain small objects.

For real-capture evaluation, we use 360-USID~\cite{wu2025aurafusion360} and our S24-Capture dataset (17 target views from five scenes), spanning viewpoint changes from $10.1^\circ$ to $155.0^\circ$. Neither dataset is used for training. All methods are evaluated on identical target views with the same edited reference and mask. Single-view methods process each target independently, while multi-view methods receive all source views and camera poses. Dataset composition and preprocessing details are provided in Appendix~\ref{sec:apx_protocol}.

\paragraph{Implementation Details.}
ReFOCUS fine-tunes only the LoRA modules of Omni-3DEdit~\cite{liyi2026omni} (12.6M parameters) on uCO3D-SE3D++ using the foreground--background balanced loss ($\alpha=0.5$; Sec.~\ref{sec:loss}). Training runs for 7,500 steps with batch size 1 at $576\times576$ resolution; each sample contains the edited reference and four target views, each paired with its object-free source view. We train the rank-8 LoRA with a learning rate of $3\times10^{-5}$ in mixed precision on a single NVIDIA RTX A6000 GPU (about 8.5 hours).

During inference, we run the backbone sampler with 50 steps and a guidance scale of 3.0, and we use VGGT~\cite{wang2025vggt} depth for reframing. For methods requiring a placement box, we derive a 3D box from VGGT depth within the reference mask and project it into the target views; ground-truth target boxes are not used for generation. Because boxes estimated from a single view can drift at large viewpoint differences, we enlarge them by $2\times$. On a held-out development set of 8 SceneEdit3D scenes (72 target views),
disjoint from the training data and SE3D-Near/Wide,
this increases the fraction of views whose ground-truth
object is fully enclosed from 43\% ($1.1\times$)
to 69\% ($2\times$).
ReFOCUS does not require a placement box.
\paragraph{Evaluation Metrics.}
\label{sec:metrics}
\begin{figure}[!t]
\centering

\includegraphics[width=\textwidth]
{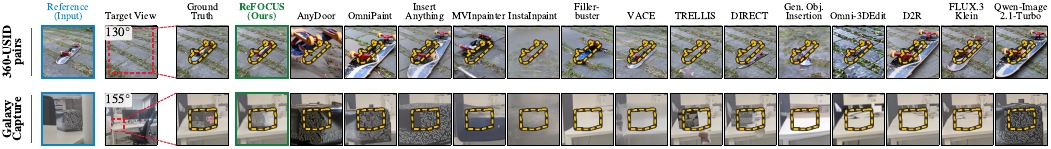}

\caption{\textbf{Real-capture comparisons.} Object-region crops from 360-USID and S24-Capture. ReFOCUS outputs are outlined in green.}
\label{fig:realcap}
\end{figure}
We use ten image-space metrics (prompts and exact definitions in Appendix~\ref{sec:apx_protocol}). For VLM-based evaluation, we adapt VIEScore~\cite{ku2024viescore} to reference-guided insertion, reporting semantic consistency (SC), perceptual quality (PQ), and object presence (Pres.) separately. Qwen3-VL-32B~\cite{bai2025qwen3vl}, at temperature 0, evaluates each generated target view in a single call. The evaluator receives standardized crops of the reference, object-free input, and generated output. 
Target crops are identical across methods and use ground-truth boxes only for evaluation (Appendix~\ref{sec:apx_protocol}).

The evaluator scores object presence ($p$),
reference identity ($i$), and visual quality ($q$)
on a 0--10 scale. We report SC $=\min(p,i)/10$, PQ $=q/10$, and Pres. as the percentage of views with $p\geq5$ within the evaluation crop.

\emph{Geometric correctness (Geo).} To evaluate spatial accuracy beyond presence and
semantic scores, Claude Opus 5.5 compares aligned
crops of the object-free input, ground truth, and
generated result, scoring position, scale,
orientation, and contact/occlusion.
Geo is the mean of the four scores normalized
to $[0,1]$, with zero assigned to missing objects
(details in Appendix~\ref{sec:apx_protocol}).

All 2D metrics are computed on the object region of every target view, including views where the object is omitted. DINO~\cite{oquab2023dinov2} similarity measures feature-level appearance, and CLIP~\cite{radford2021learning} similarity measures semantic alignment; both are cosine similarities between generated and ground-truth object crops. Mask IoU measures overlap between the region changed by each method and the ground-truth object mask, reflecting placement and extent. PSNR~\cite{johnson2006signal}, SSIM~\cite{wang2004image}, and LPIPS~\cite{zhang2018unreasonable} measure pixel-level, structural, and perceptual fidelity to the ground-truth images inside the ground-truth object mask, respectively (Appendix~\ref{sec:apx_metrics}). For downstream reconstruction, we report F-score at 5\% of object size (F@5\%)~\cite{knapitsch2017tanks} and size-normalized Chamfer distance against point clouds reconstructed from ground-truth images using the same pipeline. Higher values are better except for LPIPS and Chamfer.

\paragraph{Multi-View Evaluation on Rendered Scenes.}

We compare ReFOCUS with 14 baselines on SE3D-Near and SE3D-Wide: single-view insertion and editing models (AnyDoor, OmniPaint, Insert Anything, DIRECT, D2R, FLUX.3-Klein~\cite{bfl2026flux3klein}, and Qwen-Image-2.1-Turbo~\cite{qwen2026image21turbo}), multi-view and video models (MVInpainter, VACE, Fillerbuster, and Omni-3DEdit), and 3D-based methods (TRELLIS, Gen.\ Obj.\ Insertion~\cite{zhong2025generative}, and InstaInpaint). We compare only with methods whose code is publicly available and run their released implementations (settings in Appendix~\ref{sec:apx_protocol}); Coupled Diffusion Sampling, TINKER, and JointEdit3D are therefore not included. Table~\ref{tab:main_results} reports five metrics for views below $30^\circ$ and adds Geo for SE3D-Wide views at $\geq30^\circ$; Appendix~\ref{sec:apx_quant} reports the remaining metrics. On SE3D-Near, ReFOCUS achieves the highest SC (0.959), PQ (0.920), and Mask IoU (0.610), and the lowest LPIPS (0.163). Its presence rate is 97.2\%, second to Insert Anything (97.5\%).

Large viewpoint changes expose two distinct failure patterns. At angles of at least $90^\circ$, AnyDoor, OmniPaint, and Insert Anything retain high presence rates (93.3\%--100\%) but obtain a Mask IoU of only 0.079--0.102, which is consistent with box-conditioned baselines filling the enlarged projected boxes instead of recovering the object extent. In this bin, the projected box fully encloses the ground-truth object in only 29\% of the views (Appendix~\ref{sec:apx_boxes}), so the results of box-conditioned baselines reflect placement estimation as well as insertion quality. Several multi-view and 3D-based methods instead omit the object frequently: InstaInpaint and Fillerbuster obtain 2.2\% presence, while MVInpainter and Omni-3DEdit obtain 64.4\% and 66.7\%, respectively. ReFOCUS combines 100\% presence with a Mask IoU of 0.389, compared with 0.129 for TRELLIS, the best baseline on this metric. It therefore improves spatial agreement as well as object persistence; its advantage is not the presence rate alone. Qwen-Image-2.1-Turbo obtains higher SC and PQ in both bins at or above $60^\circ$, but ReFOCUS has the highest Mask IoU and lowest LPIPS in every angular bin. Figure~\ref{fig:qualitative_comparison} illustrates object omission, distortion, and spatial mismatch; Appendix~\ref{sec:apx_qual} shows more examples.

\paragraph{Real-Capture Evaluation.}

\begin{table}[!t]
\centering
\caption{\textbf{Real-capture results on 360-USID and S24-Capture} (17 target views, five scenes)\textbf{.} Metrics follow Sec.~\ref{sec:metrics}; best/second-best results are \textbf{bold}/\underline{underlined}, including ties. All ten metrics are in Appendix~\ref{sec:apx_quant}.}
\label{tab:realcap}
\small
\setlength{\tabcolsep}{3pt}
\renewcommand{\arraystretch}{1.10}
\fitbox{%
\begin{tabular}{@{}l*{6}{c}@{}}
\toprule
Method & IoU$\uparrow$ & LPIPS$\downarrow$ & Geo$\uparrow$ & Pres.$\uparrow$ & SC$\uparrow$ & PQ$\uparrow$ \\
\midrule
\rowcolor{rfgroup}\multicolumn{7}{@{}l}{\cellcolor{rfgroup}\textbf{(a) Single-view insertion and editing}} \\
AnyDoor~\cite{chen2024anydoor} & .114 & .580 & .272 & \textbf{100.0} & .776 & .618 \\
OmniPaint~\cite{yu2025omnipaint} & .132 & .681 & .287 & 76.5 & .653 & .612 \\
Insert Anything~\cite{song2026insert} & .129 & .631 & .338 & 88.2 & .865 & .829 \\
DIRECT~\cite{gong2026direct} & \underline{.427} & .581 & \underline{.757} & \textbf{100.0} & .947 & .882 \\
D2R~\cite{jo2026depth} & .152 & .562 & .394 & \textbf{100.0} & \underline{.959} & \underline{.894} \\
FLUX.3-Klein~\cite{bfl2026flux3klein} & .220 & .583 & .429 & 88.2 & .853 & .853 \\
Qwen-Image-2.1-Turbo~\cite{qwen2026image21turbo} & .248 & .561 & .474 & \textbf{100.0} & \textbf{1.000} & \textbf{.941} \\
\midrule
\rowcolor{rfgroup}\multicolumn{7}{@{}l}{\cellcolor{rfgroup}\textbf{(b) Multi-view and video}} \\
MVInpainter~\cite{cao2024mvinpainter} & .150 & .590 & .499 & 70.6 & .629 & .535 \\
VACE~\cite{jiang2025vace} & .134 & .574 & .547 & 88.2 & .776 & .706 \\
Fillerbuster~\cite{weber2025fillerbuster} & .200 & .552 & .635 & 82.4 & .700 & .594 \\
Omni-3DEdit~\cite{liyi2026omni} & .123 & \underline{.433} & .740 & 82.4 & .741 & .635 \\
\midrule
\rowcolor{rfgroup}\multicolumn{7}{@{}l}{\cellcolor{rfgroup}\textbf{(c) 3D-based}} \\
TRELLIS~\cite{xiang2025structured} & .327 & .643 & .574 & \underline{94.1} & .682 & .559 \\
Gen. Obj. Insertion~\cite{zhong2025generative} & .129 & .652 & .524 & 82.4 & .724 & .571 \\
InstaInpaint~\cite{you2026instainpaint} & .130 & .572 & .399 & 41.2 & .388 & .282 \\
\midrule
\rowcolor{ForestGreen!12}
\textbf{ReFOCUS (Ours)} & \textbf{.546} & \textbf{.419} & \textbf{.809} & \textbf{100.0} & .894 & .829 \\
\bottomrule
\end{tabular}}
\end{table}

We evaluate ReFOCUS on real-capture scenes from 360-USID and S24-Capture (17 target views from five scenes). Table~\ref{tab:realcap} and its ten-metric version in Appendix~\ref{sec:apx_quant} show that ReFOCUS ranks first in all six non-VLM metrics: DINO, CLIP, Mask IoU, PSNR, SSIM, and LPIPS. It also ties for the highest presence rate at 100\% and achieves the highest Geo score (0.809 versus 0.757 for DIRECT), which is consistent with more accurate object placement, scale, orientation, and contact/occlusion. Mask IoU is 0.546, compared with 0.427 for DIRECT, the strongest competing result, while LPIPS decreases from 0.433 for Omni-3DEdit to 0.419. On 360-USID, the reference-derived placement boxes cover 86.3\% of the image on average (Appendix~\ref{sec:apx_boxes}), which limits the box-conditioned baselines on this set. Given the small number of views, these results should be read together with the rendered benchmarks.

ReFOCUS does not lead in SC or PQ; Qwen-Image-2.1-Turbo, D2R, and DIRECT score higher on both. Qwen-Image-2.1-Turbo scores 1.000 and 0.941, respectively, compared with 0.894 and 0.829 for ReFOCUS, but has lower Mask IoU (0.248 versus 0.546). This difference shows that favorable VLM ratings do not necessarily imply close spatial agreement with ground truth. Figure~\ref{fig:realcap} illustrates errors in object scale, extent, and position that remain despite recognizable appearance.

\paragraph{Downstream 3D Reconstruction.}

\begin{figure}[!t]
\centering
\includegraphics[width=\linewidth]{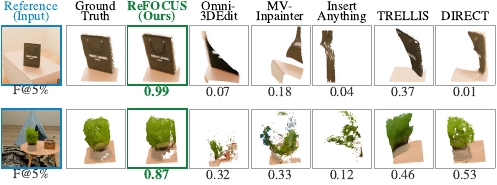}

\caption{\textbf{Downstream 3D reconstruction.} VGGT-1B uses nine generated views without the reference. Ground truth uses the corresponding ground-truth images. Renderings from $+30^\circ$ of two selected examples illustrate pronounced reconstruction differences.}
\label{fig:downstream_3d}
\end{figure}

\begin{table}[t]
\centering
\caption{\textbf{3D reconstruction on 42 SE3D-Wide scenes.} Higher F@5\% and lower Chamfer are better.}
\label{tab:3d_reconstruction}
\small
\setlength{\tabcolsep}{6pt}
\fitbox{%
\begin{tabular}{@{}lcc@{}}
\toprule
Method & F@5\%$\uparrow$ & Chamfer$\downarrow$ \\
\midrule
\rowcolor{rfgroup}\multicolumn{3}{@{}l}{\cellcolor{rfgroup}\textbf{(a) Single-view insertion and editing}} \\
AnyDoor~\cite{chen2024anydoor} \venue{CVPR'24} & .247 & .146 \\
OmniPaint~\cite{yu2025omnipaint} \venue{ICCV'25} & .254 & .146 \\
Insert Anything~\cite{song2026insert} \venue{AAAI'26} & .242 & .141 \\
DIRECT~\cite{gong2026direct} \venue{ICML'26} & .392 & .096 \\
D2R~\cite{jo2026depth} \venue{arXiv'26} & .311 & .136 \\
FLUX.3-Klein~\cite{bfl2026flux3klein} \venue{Released 2026-10} & .206 & .154 \\
Qwen-Image-2.1-Turbo~\cite{qwen2026image21turbo} \venue{Released 2026-10} & .236 & .159 \\
\midrule
\rowcolor{rfgroup}\multicolumn{3}{@{}l}{\cellcolor{rfgroup}\textbf{(b) Multi-view and video}} \\
MVInpainter~\cite{cao2024mvinpainter} \venue{NeurIPS'24} & .393 & .095 \\
VACE~\cite{jiang2025vace} \venue{ICCV'25} & .319 & .099 \\
Fillerbuster~\cite{weber2025fillerbuster} \venue{3DV'26} & .316 & .124 \\
Omni-3DEdit~\cite{liyi2026omni} \venue{CVPR'26} & .377 & \underline{.092} \\
\midrule
\rowcolor{rfgroup}\multicolumn{3}{@{}l}{\cellcolor{rfgroup}\textbf{(c) 3D-based}} \\
TRELLIS~\cite{xiang2025structured} \venue{CVPR'25} & \underline{.416} & .108 \\
Gen. Obj. Insertion~\cite{zhong2025generative} \venue{VisInf'25} & .283 & .148 \\
InstaInpaint~\cite{you2026instainpaint} \venue{NeurIPS'25} & .352 & .124 \\
\midrule
\rowcolor{ForestGreen!12}
\textbf{ReFOCUS (Ours)} & \textbf{.629} & \textbf{.053} \\
\bottomrule
\end{tabular}}
\end{table}

Of the 55 SE3D-Wide objects, we use 42: for each, every method inserts the object into nine target views, and VGGT-1B~\cite{wang2025vggt} reconstructs the object in 3D from these nine generated views. The other 13 are excluded because some of their target views are heavily occluded or seen from a very different elevation (9), or because a reconstruction or a baseline output is unavailable for at least one method (4; Appendix~\ref{sec:apx_recon}).

We compare each reconstruction with a point cloud obtained from ground-truth images using the same pipeline.

ReFOCUS achieves an F-score of 0.629 at 5\% of object size and a normalized Chamfer distance of 0.053. The best competing values are 0.416 and 0.092, respectively (Table~\ref{tab:3d_reconstruction}). 
Figure~\ref{fig:downstream_3d} illustrates improved geometric fidelity in novel-view reconstructions.

\paragraph{Ablation Study.}

\begin{table}[!ht]
\centering

\caption{\textbf{Ablation study.}
Top: all 475 SE3D-Wide views.
Bottom: crop vs.\ rotation on 45 views at $\geq90^\circ$.
Best/second-best values are
\textbf{bold}/\underline{underlined} within each block.
Full metrics are in Appendix~\ref{sec:apx_quant}.}

\label{tab:ablation}
\vspace{-3pt}
\small
\setlength{\tabcolsep}{2pt}
\renewcommand{\arraystretch}{1.10}
\fitbox{%
\begin{tabular}{@{}l*{6}{c}@{}}
\toprule
Method & IoU$\uparrow$ & LPIPS$\downarrow$ & Geo$\uparrow$ & Pres.$\uparrow$ & SC$\uparrow$ & PQ$\uparrow$ \\
\midrule
\rowcolor{rfgroup}\multicolumn{7}{@{}l}{\cellcolor{rfgroup}\textbf{(a) Training and reframing ($n=475$)}} \\
Omni-3DEdit & .238 & .333 & .657 & 79.8 & .666 & .566 \\
+ LoRA (Standard Loss, 3k) & .445 & .286 & .764 & 88.2 & .740 & .627 \\
+ Balanced LoRA (3k) & .458 & .271 & .860 & \textbf{97.1} & \underline{.839} & .715 \\
+ Balanced LoRA (7.5k) & \underline{.463} & \underline{.257} & \underline{.864} & 96.0 & .827 & .706 \\
\quad + 2D Crop Zoom & .451 & .300 & .738 & 90.1 & \underline{.839} & \underline{.776} \\
\rowcolor{ForestGreen!12}
\textbf{\quad + Geometry-aligned reframing (Ours)} & \textbf{.533} & \textbf{.230} & \textbf{.888} & \underline{96.8} & \textbf{.918} & \textbf{.864} \\
\midrule
\rowcolor{rfgroup}\multicolumn{7}{@{}l}{\cellcolor{rfgroup}\textbf{(b) 3D-window variant ($\geq90^\circ$, $n=45$)}} \\
Crop, $K'=AK$ & \underline{.343} & \underline{.309} & \underline{.792} & \underline{97.8} & \underline{.818} & \underline{.756} \\
\rowcolor{ForestGreen!12}
\textbf{Rotation (Ours)} & \textbf{.389} & \textbf{.294} & \textbf{.796} & \textbf{100.0} & \textbf{.836} & \textbf{.791} \\
\bottomrule
\end{tabular}}
\end{table}

Table~\ref{tab:ablation} isolates the effects of training and reframing. Fine-tuning on uCO3D-SE3D++ with the standard loss raises IoU from 0.238 to 0.445. At the same number of steps (3k), the balanced loss further improves presence (88.2\% to 97.1\%) and Geo (0.764 to 0.860). Applied to the 7.5k-step model, reframing improves IoU (0.463 to 0.533), LPIPS (0.257 to 0.230), and Geo (0.864 to 0.888), while presence changes little (96.0\% to 96.8\%). It also outperforms 2D crop-and-zoom (0.451 IoU), with slightly lower PSNR and SSIM (Appendix~\ref{sec:apx_quant}).

2D crop-and-zoom crops each view independently around the object drawn by the first pass, with a per-view zoom and corrected intrinsics ($K'=AK$). Unlike independent 2D crop-and-zoom, cropping with a 3D window projects a shared 3D region of the object into each view and corrects intrinsics ($K'=AK$, where $A$ is the crop-and-resize transform) without rotation. We compare this crop with object-directed rotation. On the 45 views at angles of at least $90^\circ$, rotation improves IoU from 0.343 to 0.389 (+13.4\%), Geo from 0.792 to 0.796, SC/PQ from 0.818/0.756 to 0.836/0.791, and LPIPS from 0.309 to 0.294. Presence rises from 97.8\% to 100\%. These results are consistent with a benefit of rotation beyond 3D-window selection and intrinsic correction, although the subset is small ($n=45$) and the differences in Geo and presence (one view) are marginal.

\section{Conclusion}
\label{sec:conclusion}

We presented ReFOCUS for reference-guided multi-view object insertion. Balanced foreground supervision reduces object omission, while geometry-aligned reframing improves object quality and spatial agreement. In experiments on rendered and real-capture scenes, our method improves object persistence and placement, yielding higher 3D reconstruction quality on the evaluated subset. The method requires an additional inference pass and remains sensitive to errors in the estimated object geometry (Appendix~\ref{sec:apx_limit}).

\section*{Acknowledgments}

This work was partly supported by the KHIDI grant funded by the Korean government (MOHW) [No.RS-2025-02307233, No.RS-2026-25613012], the NRF or IITP grants funded by the Korean government (MSIT) [No.05-26-04-0094, No.RS-2026-25472075, No.RS-2025-02305581, No.RS-2025-25442338, and No.RS-2021-II211343], the ITIP grant funded by the Korean government (MOTIR) [No.RS-2026-25549946], the KOCCA grant funded by the Korean government (MCST) [No.RS-2026-25527029], the Research grant from SNU, and the Strategic Hub grant for International Research Collaboration of SNU.

Kyungsu Kim is affiliated with SNU's School of Transdisciplinary Innovations, Department of Biomedical Science, Interdisciplinary Program in AI (IPAI) \& Graduate School of AI, Interdisciplinary Program in Bioengineering, Medical Research Center, and AI Institute; and SNU Hospital's Institutes of Convergence Medicine with Innovative Technology and Healthcare AI Research.

\section*{LLM Usage Statement}
We used ChatGPT (OpenAI) and Claude (Anthropic)
as assistive tools in preparing this paper.

\textbf{Writing:} The tools assisted in drafting
and refining the manuscript, including wording,
terminology, and \LaTeX{} formatting.

\textbf{Related work:} The tools assisted in
summarizing prior papers; the authors verified
the cited works against their original sources.

\textbf{Code:} The tools assisted in debugging;
the authors reviewed and tested all code.

\textbf{Research:} Qwen3-VL-32B was used to select object-removal candidates during dataset construction, while Qwen3-VL-32B, InternVL3.5-38B, and Gemma-3-27B were used for subsequent removal-quality validation (Sec.~\ref{sec:data}). Qwen3-VL-32B was also used for presence, semantic consistency, and perceptual quality evaluation, while Claude Opus 5.5 evaluated geometric correctness (Geo) (Sec.~\ref{sec:experiments}).

The authors conceived the research ideas,
designed and conducted the experiments,
and verified the final manuscript.

\bibliographystyle{plainnat}
\bibliography{main_sh}

\clearpage
\appendix
\makeatletter
\@addtoreset{table}{section}
\@addtoreset{figure}{section}
\@addtoreset{equation}{section}
\makeatother
\renewcommand{\thetable}{\thesection\arabic{table}}
\renewcommand{\thefigure}{\thesection\arabic{figure}}
\renewcommand{\theequation}{\thesection\arabic{equation}}
\def\theHtable{\thesection.\arabic{table}}
\def\theHfigure{\thesection.\arabic{figure}}
\def\theHequation{\thesection.\arabic{equation}}

{\huge \centering \bfseries Appendix \par}
\addcontentsline{toc}{section}{Appendix}

\startcontents[appendix]
\printcontents[appendix]{}{1}{}

\clearpage

\noindent This appendix follows the order of the main paper. Appendix~\ref{sec:apx_data} documents the construction of uCO3D-SE3D++ (Sec.~\ref{sec:data}). Appendix~\ref{sec:apx_method} gives the details of balanced learning and geometry-aligned reframing (Secs.~\ref{sec:loss} and~\ref{sec:reframing}). Appendix~\ref{sec:apx_protocol} specifies the benchmarks, the baseline settings, and the metrics of Sec.~\ref{sec:experiments}. Appendix~\ref{sec:apx_quant} reports the full metrics for the tables of the main paper together with further analyses, including an out-of-distribution evaluation, and Appendix~\ref{sec:apx_qual} shows additional qualitative results. Appendix~\ref{sec:apx_limit} discusses limitations and the assets that we use, and Appendix~\ref{sec:apx_related} extends the discussion of related work.

\section{Construction of uCO3D-SE3D++}
\label{sec:apx_data}

\subsection{Source Data and Sample Format}
\label{sec:apx_data_format}
A sample of uCO3D-SE3D++ is a set of calibrated views of one scene. For every view it contains the object-free image, the original image with the object, the instance mask of the object, and the camera intrinsics and pose. During training, one object-present view serves as the edited reference, and the object-free views are the sources of the target views (Sec.~\ref{sec:experiments}). The real-world part contains 10,204 samples, each from a different uCO3D~\cite{liu2025uncommon} object video, covering 305 categories in 20 super-categories; each sample has 6--11 views (9.6 on average, 97,699 views in total). The rendered part contains 378 samples from the SceneEdit3D-15K training split, each with 17 views (6,426 views). SceneEdit3D~\cite{zhu2026jointedit3d} has no category labels; grouping the objects named in its edit prompts gives about 60 categories (e.g., pendant lights, armchairs, potted plants, vases), about 366 distinct object assets, and about 310 rooms. In total, uCO3D-SE3D++ has 10,582 samples and 104,125 views. Every sample includes a view at least $60^\circ$ away from the reference; the median maximum angle is $94^\circ$ for uCO3D and $110^\circ$ for SceneEdit3D.

\begin{itemize}
\item \textbf{Image resolution and views.} 98.2\% of the uCO3D frames are $1024\times576$ (portrait or landscape) and the rest have other aspect ratios; SceneEdit3D frames are $560\times560$ renders. A sample is built from the 49 frames of one sequence: the reference plus frames spread evenly along the camera path, always including the frame farthest from the reference (10 frames for uCO3D, 16 for SceneEdit3D). uCO3D views that fail a quality check are dropped, so uCO3D samples have 6 / 10 / 11 views (min / median / max); every SceneEdit3D sample has 17 views. For training, each uCO3D view is cropped to $576\times576$ around the object, with the intrinsics adjusted, and SceneEdit3D renders are resized to $576\times576$. A training item uses the reference and four target views spread over the range of angles to the reference, including the nearest and the farthest, each with its object-free image.
\item \textbf{Reference view.} We do not use the edited frame provided by SceneEdit3D. In every sequence, the reference is the frame where the object appears largest among the frames where it is fully visible: it does not touch the image border and, for SceneEdit3D, less than 2\% of its amodal silhouette is occluded. A sample is kept only if some frame is at least $60^\circ$ from the reference, measured as the angle between the directions from the object center to the two cameras. If the uCO3D reference view fails a quality check, the largest remaining fully visible view becomes the reference and the angles are recomputed (1,536 samples, 15.1\%).
\item \textbf{Splits and overlap with the benchmarks.}
The uCO3D samples are used for training, while all
378 rendered samples are drawn from the SceneEdit3D-15K
training split. The final model is trained on uCO3D training samples
and 378 SceneEdit3D samples, each repeated eight times.
All 378 SceneEdit3D samples undergo an overlap audit
against SE3D-Near, SE3D-Wide, and the development set.
A sample is excluded if it shares a sample ID, an object
asset (DINOv2-g cosine similarity $\geq 0.85$ between
reference-object crops), or a room (cosine similarity
$\geq 0.80$ between object-free reference views)
with any evaluation scene. The overlap audit is enforced before every training run.
The maximum observed similarity between training and
evaluation scenes is 0.849 for objects and 0.798 for rooms.
\end{itemize}

\subsection{Choice of the Object-Removal Methods}
\label{sec:apx_data_removal}

Sec.~\ref{sec:data} selects OSOR and ObjectClear from
twelve object-removal methods spanning image-based,
video-based, multi-view, and 3DGS-based approaches.
Table~\ref{tab:apx_removal} summarizes the comparison
that led to this choice.

\paragraph{Evaluation set.}
We evaluate all methods on 15 uCO3D captures of single objects
(\eg, an iron, a pencil case, a laptop, and a stool), using all
49 views of each capture. The objects occupy 4--18\% of the frame.
Each method receives the same images, object masks dilated by
15\,px, and the cameras and sparse points provided by uCO3D,
using the authors' default settings. We report scores on the
13 scenes completed by all methods, corresponding to 637 views
per method. CoIn fails on one scene, and one towel scene is
excluded because CLIP does not recognize the towel even in the input.

\begin{figure}[t]
    \centering
    \includegraphics[width=\linewidth]{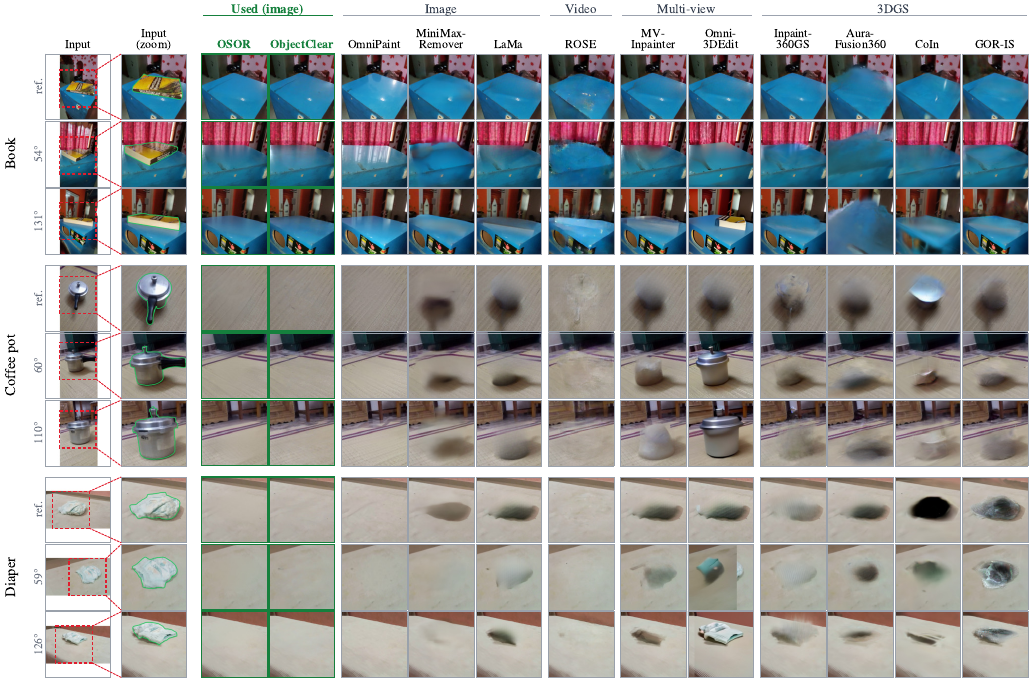}
    \caption{\textbf{Qualitative comparison of object-removal methods.}
    Representative views from three uCO3D captures are processed by all
    twelve evaluated methods. The same input views are used across
    methods; reference and wide-baseline views are shown for each
    capture.}
    \label{fig:apx_removal}
\end{figure}

\paragraph{Evaluation and selection.}
Removal completeness and background fidelity are scored by
Qwen3-VL-32B~\cite{bai2025qwen3vl} on a 0--10 scale.
Cross-view inconsistency measures the mean absolute RGB difference
inside the removed region between neighboring views after
homography alignment. Only OSOR, OmniPaint, and ObjectClear
score above 9 on both VLM criteria and pass the removal-quality criterion (both scores $\geq 8$; Appendix~\ref{sec:apx_data_filter}) on at least 95\% of views. Among these, OSOR and ObjectClear
have lower cross-view inconsistency than OmniPaint (16.7 and
17.1 vs.~20.8). Since our goal is to construct consistent
multi-view object-free observations, we select OSOR and
ObjectClear as complementary removal methods. Figure~\ref{fig:apx_removal} shows representative outputs from all
twelve removal methods on the same input views.

\begin{table}[t]
\centering
\caption{\textbf{Object-removal methods considered for uCO3D-SE3D++.}
15 uCO3D captures; scores on the 13 scenes completed by every method
(637 views each). Completeness and background fidelity are VLM scores
from 0 to 10; cross-view inconsistency is the mean absolute RGB
difference (0--255) inside the hole after homography alignment.
The selected methods are marked.}
\label{tab:apx_removal}
\vspace{-3pt}
\small
\setlength{\tabcolsep}{3.5pt}
\renewcommand{\arraystretch}{1.12}

\fitbox{%
\begin{tabular}{@{}lcccc@{}}
\toprule
Method & Compl.$\uparrow$ & Bg.\ fid.$\uparrow$ &
Cross-view incons.$\downarrow$ & Used \\
\midrule

\rowcolor{gray!15}
\multicolumn{5}{@{}l}{\textbf{(a) Image-based removal}} \\
OSOR~\cite{zhou2026osor}
& \textbf{9.20} & \textbf{9.51} & \textbf{16.7} & $\checkmark$ \\
ObjectClear~\cite{zhao2025objectclear}
& 9.06 & 9.36 & \underline{17.1} & $\checkmark$ \\
OmniPaint~\cite{yu2025omnipaint}
& \underline{9.16} & \underline{9.40} & 20.8 & \\
MiniMax-Remover~\cite{zi2026minimax}
& 4.84 & 4.06 & 25.1 & \\
LaMa~\cite{suvorov2022resolution}
& 4.22 & 3.45 & 24.8 & \\

\midrule
\rowcolor{gray!15}
\multicolumn{5}{@{}l}{\textbf{(b) Video-based removal}} \\
ROSE~\cite{miao2026rose}
& 6.15 & 5.45 & 22.9 & \\

\midrule
\rowcolor{gray!15}
\multicolumn{5}{@{}l}{\textbf{(c) Multi-view removal}} \\
MVInpainter~\cite{cao2024mvinpainter}
& 3.84 & 3.31 & 32.4 & \\
Omni-3DEdit~\cite{liyi2026omni}
& 3.05 & 2.65 & 47.5 & \\

\midrule
\rowcolor{gray!15}
\multicolumn{5}{@{}l}{\textbf{(d) 3DGS-based removal}} \\
Inpaint360GS~\cite{wang2026inpaint360gs}
& 3.05 & 2.59 & 25.4 & \\
AuraFusion360~\cite{wu2025aurafusion360}
& 3.45 & 2.76 & 22.0 & \\
CoIn~\cite{kim2026coin}
& 2.82 & 2.29 & 27.3 & \\
GOR-IS~\cite{zhao2026gor}
& 2.43 & 1.94 & 24.2 & \\

\bottomrule
\end{tabular}%
}

\vspace{4pt}
\end{table}

\subsection{Removal Scoring and View Filtering}
\label{sec:apx_data_filter}

We first apply OSOR to every view and evaluate the result using Qwen3-VL-32B~\cite{bai2025qwen3vl} for removal completeness and background fidelity, both rated on a 0--10 scale. A candidate passes if both scores are at least 8. If the OSOR result fails this threshold and the object mask is complete, we additionally apply ObjectClear and evaluate its output using the same criteria. Views without a passing candidate are discarded. For each remaining view, the selected removal region is composited into the original image, leaving all pixels outside the region unchanged. Prior to removal and scoring, we discard views with incomplete or contaminated object masks, insufficient object visibility, or anonymization patches covering the object. After view-level filtering, a sample is retained only if it contains at least six valid views, including the reference view and at least one view with a viewing angle difference of $\ge 60^\circ$ from the reference (Sec.~\ref{sec:data}). Table~\ref{tab:apx_funnel} summarizes the number of views and samples remaining after each filtering step.

\begin{itemize}
\item \textbf{Scoring prompt and inputs.} We adapt the editing-evaluation prompt from VIEScore~\cite{ku2024viescore}, incorporating the target-specific editing instruction shown verbatim below. The evaluator receives two images: the original image with the object mask outlined in green (using a stroke width of $\max(2,\mathrm{round}(3L/1024))$ pixels, where $L$ denotes the longer image side) and the full composited removal result. Both images are JPEG-encoded with their longer side capped at $768$ pixels. Queried with greedy decoding (temperature $0$), Qwen3-VL-32B outputs two scores, editing success and over-editing, which serve as removal completeness and background fidelity, respectively.
\item \textbf{Removal region and compositing.}
Each removal model receives the object mask dilated by $15$ pixels at a $1024$-pixel working resolution. The compositing region is defined as the union of this dilated mask and the region modified by the model: the predicted alpha region for OSOR, and the attention-guided fusion region (attention $>0.5$, followed by a $10$-pixel dilation) for ObjectClear. This preserves secondary removal effects outside the object mask, such as cast shadows. The resulting compositing region is feathered with a Gaussian kernel ($\sigma=2$ pixels) and blended into the original full-resolution image, leaving all pixels outside this region identical to the original capture.
\item \textbf{Mask and visibility filtering.}
All VLM-based filtering uses Qwen3-VL-32B queried with a $1.6\times$ expanded crop around the object mask bounding box, computing $P(\mathrm{yes})$ from the normalized first-token probabilities of ``yes'' and ``no'' (equivalent to greedy decoding at temperature $0$). For \textit{mask completeness}, we project the uCO3D object point cloud into each view using $5$-pixel splats, apply morphological closing, and remove connected components smaller than $5\%$ of the total projected area; a view is discarded if the mask dilated by $4$ pixels covers less than $80\%$ of this projected region. For \textit{mask contamination}, the VLM evaluates whether the mask includes non-object regions (e.g., a support, holder, or neighboring object), discarding the view when $P(\mathrm{yes})\geq0.5$. For \textit{object visibility}, whenever the mean absolute difference (MAD) between the original image and the removal result inside the mask is below $25$ on a $0$--$255$ scale, we query the VLM (without providing the object category) on whether a physical object is actually visible inside the outline, and discard the view when $P(\mathrm{yes})<0.5$.

\item \textbf{Removal-quality filtering.}
Rather than relying on a separate artifact classifier, we filter removal candidates directly using the VLM evaluation scores. Specifically, the editing-success score assesses whether the target object and its cast shadow are cleanly removed as instructed, whereas the over-editing score assesses whether unrelated scene content remains unaltered. Accordingly, a candidate is retained only if both scores are at least $8$.

\item \textbf{Anonymization patches.}
uCO3D applies frame-level anonymization to faces, text, logos, and screens using smooth, blurred elliptical patches. When such a patch occludes the target object, reliable observation is compromised. To detect this, we query Qwen3-VL-32B without the green object outline on whether an artificial blurred oval covers part of the main object, discarding the view when $P(\mathrm{yes})\geq0.5$. Because anonymization is applied independently per frame, we remove only the affected views rather than the entire multi-view sample. Anonymization patches outside the target object are left intact, as they appear identically in both the original and object-free images.
\end{itemize}

\paragraph{Scoring prompt.}
\begin{figure}[t]
    \centering
    \includegraphics[width=\linewidth]{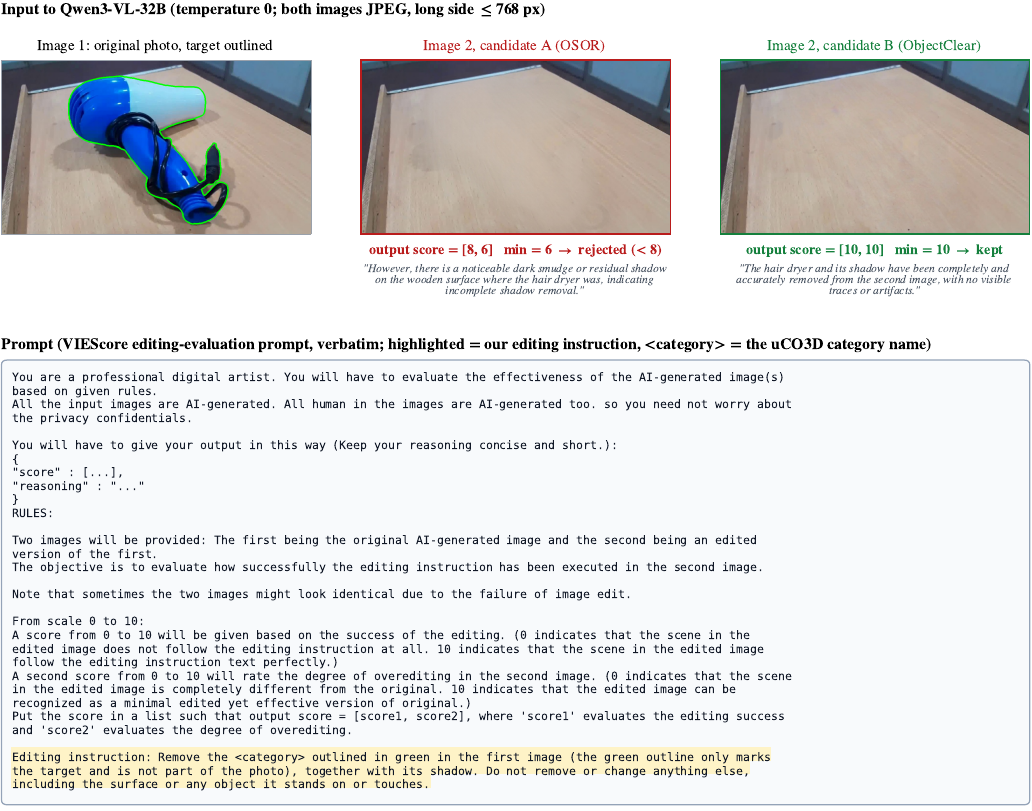}
    \caption{\textbf{Qualitative example of VLM-based removal scoring and reasoning.} Given the original image with a green-outlined target (Image 1) and two removal candidates (Image 2), Qwen3-VL-32B evaluates both completeness and background fidelity using the verbatim VIEScore prompt with our custom editing instruction. The model outputs two scores and a short justification. In this example, the candidate with scores $[8,6]$ is rejected because its minimum is below $8$, and the candidate with scores $[10,10]$ is retained.}
    \label{fig:apx_removal_prompt}
\end{figure}

An overview of the VLM-based scoring pipeline, including the inputs, the complete VIEScore prompt, target-specific editing instructions, and model reasoning examples, is illustrated in Figure~\ref{fig:apx_removal_prompt}.

\begin{table}[t]
\centering
\caption{\textbf{Filtering statistics of the real-world part.} Number of views and samples that remain after each step.}
\label{tab:apx_funnel}
\vspace{-3pt}
\small
\setlength{\tabcolsep}{4pt}
\fitbox{%
\begin{tabular}{@{}lcc@{}}
\toprule
Step & Views & Samples \\
\midrule
uCO3D sequences considered & 140,529 & 12,780 \\
Mask, anonymization, and visibility filters & 119,138 & 12,553 \\
Both removal scores $\geq 8$ & 106,685 & 12,440 \\
$\geq 6$ valid views, one at $\geq 60^\circ$ & 97,699 & 10,204 \\
\bottomrule
\end{tabular}%
}
\end{table}

\subsection{Cross-Model Quality Validation}
\label{sec:apx_data_validation}
After filtering, all 97,699 retained real-world views (Table~\ref{tab:apx_funnel}) are audited by three VLMs using the same evaluation prompt and pass criterion (both scores $\ge 8$): Qwen3-VL-32B~\cite{bai2025qwen3vl}, InternVL3.5-38B~\cite{wang2025internvl3}, and Gemma-3-27B~\cite{team2025gemma}. As reported in Table~\ref{tab:apx_validation}, $96.88\%$ of the retained views satisfy the quality criterion across all three evaluators simultaneously, which indicates that the retained views do not depend on a single VLM judge.

\begin{table}[t]
\centering
\caption{\textbf{Cross-model validation of the retained views.} Share of views that meet the quality criteria.}
\label{tab:apx_validation}
\vspace{-3pt}
\small
\setlength{\tabcolsep}{6pt}
\fitbox{%
\begin{tabular}{@{}lc@{}}
\toprule
Evaluator & Views passing (\%) \\
\midrule
Qwen3-VL-32B~\cite{bai2025qwen3vl} & 98.64 \\
InternVL3.5-38B~\cite{wang2025internvl3} & 99.10\\
Gemma-3-27B~\cite{team2025gemma} & 97.44 \\
\midrule
All three & 96.88 \\
\bottomrule
\end{tabular}%
}
\end{table}

\subsection{View Sampling and Statistics}
\label{sec:apx_data_stats}

\begin{figure}[!ht]
    \centering
    \includegraphics[width=\linewidth]{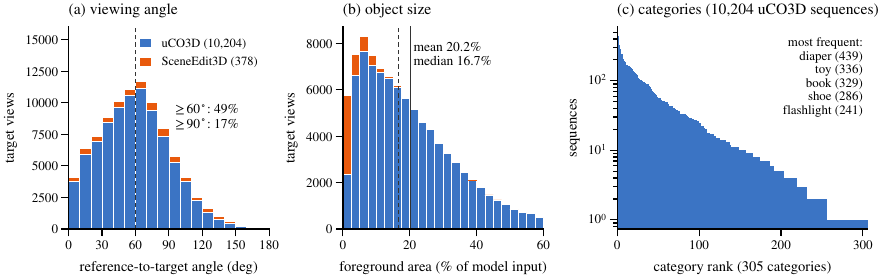}
    \caption{\textbf{Dataset statistics of uCO3D-SE3D++.}
    (a) Distribution of reference-to-target viewing angles, with 49\% of target views at $\geq 60^\circ$ and 17\% at $\geq 90^\circ$.
    (b) Distribution of foreground area fractions relative to the model input (mean 20.2\%, median 16.7\%).
    (c) Category frequency distribution across 305 object categories in the 10,204 uCO3D sequences, sorted by frequency.}
    \label{fig:data_histogram}
\end{figure}

A sequence is retained only if it contains at least six valid views, including the reference view and at least one target view with a reference-to-target angle of $\ge 60^\circ$. As shown in Fig.~\ref{fig:data_histogram}(a), $49\%$ of target views exhibit angular differences of at least $60^\circ$, and $17\%$ are at $\ge 90^\circ$, so wide-baseline views are well represented. Across all 104,125 views in uCO3D-SE3D++, Fig.~\ref{fig:data_histogram}(b) shows that foreground objects occupy an average of $20.2\%$ of the $576\times 576$ input image area (median $16.7\%$), so background positions dominate the standard loss on average, which motivates the foreground--background balanced loss introduced in Sec.~\ref{sec:loss}.

\subsection{Examples}
\label{sec:apx_data_examples}
\begin{figure}[t]
\centering
 \includegraphics[width=\linewidth]{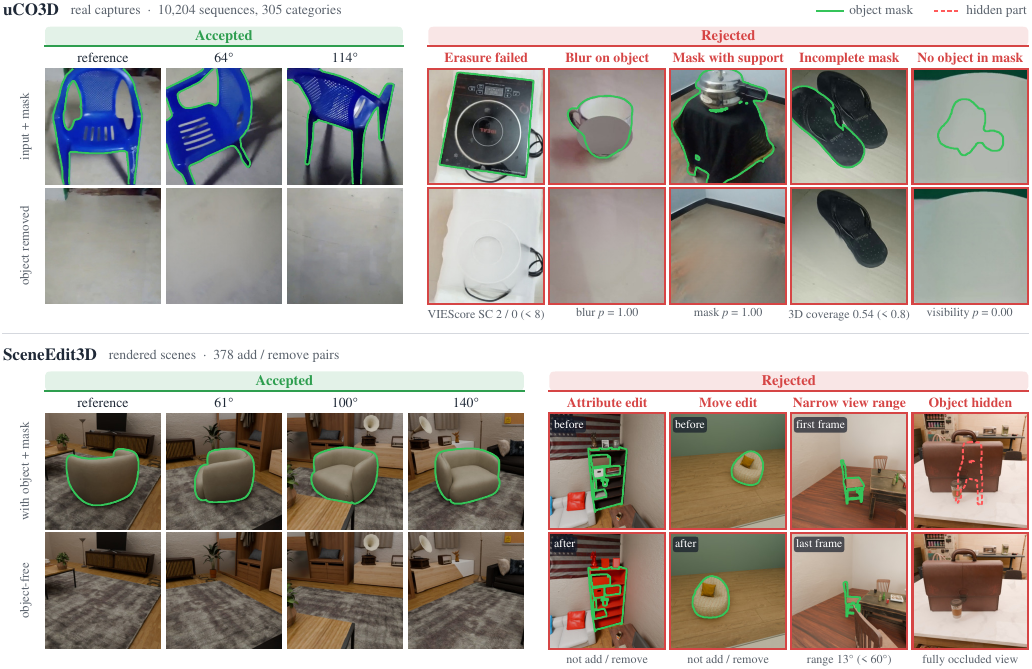}
    \caption{\textbf{Qualitative examples of dataset construction and filtering for uCO3D-SE3D++.}
    \textbf{Top:} Real multi-view captures from uCO3D (10,204 sequences across 305 categories). Accepted samples contain object-present views and their corresponding object-removed images across different viewpoints. Rejected samples illustrate failed object removal, object blurring, masks including supporting structures, incomplete object masks, and masks without visible objects.
    \textbf{Bottom:} Rendered add/remove pairs from SceneEdit3D (378 samples). Accepted samples provide aligned object-present and object-free views across wide camera baselines. Rejected samples include attribute edits, object movement, insufficient viewpoint variation, and fully occluded objects.
    Green contours indicate object masks, while dashed contours denote occluded object regions.}
\label{fig:apx_data_examples}
\end{figure}

Fig.~\ref{fig:apx_data_examples} shows samples of uCO3D-SE3D++ together with candidates rejected by the filters.

\section{Method Details}
\label{sec:apx_method}

\subsection{Balanced Loss: Effective Weights and Special Cases}
\label{sec:apx_loss}
\paragraph{Effective weights.}
In the standard loss (Eq.~\ref{eq:standard_loss}), the foreground and background terms of view $j$ are weighted by $\rho_j$ and $1-\rho_j$. The balanced loss (Eq.~\ref{eq:balanced_loss}) replaces these weights by $\alpha$ and $1-\alpha$ whenever $\rho_j>0$, so the two terms are rescaled by
\begin{equation}
\frac{\alpha}{\rho_j}\ \ \text{(foreground)}\qquad\text{and}\qquad\frac{1-\alpha}{1-\rho_j}\ \ \text{(background)}.
\label{eq:apx_weights}
\end{equation}
Across the 21,040 supervised target views sampled in one training epoch (5,260 multi-view training items $\times$ $4$ target views, where the $378$ small-object SceneEdit3D samples are oversampled $8\times$), the latent-grid foreground fraction $\rho_j$ has a mean of $11.3\%$ and a median of $5.5\%$ (smaller than the unweighted dataset-wide image-space statistics in Fig.~\ref{fig:data_histogram}(b)). With $\alpha=0.5$, these yield $0.5/0.113\approx4.4$ and $0.5/0.055\approx9.1$, the two factors quoted in Sec.~\ref{sec:loss}; the corresponding background factors are $0.5/0.887\approx0.56$ and $0.5/0.945\approx0.53$. Equivalently, every foreground location of view $j$ carries the weight $\alpha/(\rho_j|\mathcal{P}|)$ instead of $1/|\mathcal{P}|$.

\paragraph{Views without the object.}
If the object is not visible in a target view ($\rho_j=0$), Eq.~\ref{eq:balanced_loss} reduces to the background term, and the whole view is supervised without a foreground weight. In practice, this case does not occur in our training data: target views are sampled only from those containing visible objects, so none of the 21,040 supervised target views per training epoch has $\rho_j = 0$. The foreground can still be very small: the smallest non-zero fraction reaches $0.006\%$ of the latent grid, and $165$ views ($0.8\%$) exhibit $\rho_j < 0.1\%$, where the resulting foreground scaling factor $\alpha/\rho_j$ exceeds $500$.

\paragraph{Relation to other weighted objectives.}
JointEdit3D~\cite{zhu2026jointedit3d} also combines an edited-region term and a background term with equal weighting ($\lambda=0.5$), but differs from Eq.~\ref{eq:balanced_loss} in two key aspects. First, JointEdit3D averages each term across all spatiotemporal positions of the entire clip, causing frames with large edited regions to dominate the loss. In contrast, we normalize per target view, so that a distant view ($1\%$ object coverage) receives the same total foreground weight as a close-up view ($30\%$ coverage). Second, JointEdit3D estimates the edited region via the latent difference between the edited and source clips, which is thresholded relative to its maximum ($\tau=0.15$) and further reweighted by difference magnitude and temporal distance to the reference. Conversely, we directly apply the visible-object mask of each view without heuristic reweighting. A detailed comparison is provided in Appendix~\ref{sec:apx_related}.

\subsection{Depth-Scale Calibration and the 3D Window}
\label{sec:apx_calib}
Because the depth predicted for the reference view is uncertain, the lifted points $\mathcal{X}$ can project to the wrong region of distant target views. Eq.~\ref{eq:depth_vote} therefore searches a scale $f\in[0.5,1.5]$ along the reference camera rays and keeps the value whose reprojection best overlaps the regions that the global pass changed. The penalty $\lambda|f-1|$ with $\lambda=0.02$ favors the predicted depth when this evidence is weak. After calibration, object depths are clipped to their 10th--90th percentile and the points are extended along the reference rays by up to $0.6\,e_{\mathrm{obj}}$, where $e_{\mathrm{obj}}$ is the estimated object width, to cover the unobserved thickness of the object. The resulting point set is the 3D window shared by all views.
\begin{itemize}
\item \textbf{Change mask $B_j$.} For each target view $j$, the global-pass output and the object-free input are blurred with a Gaussian kernel ($\sigma=1.5\,\text{px}$). $B_j$ is a binary mask marking pixels whose largest per-channel absolute difference exceeds $\max(20, q_{90})$, where $q_{90}$ denotes the $90\text{th}$ percentile of the differences in that view (evaluated on $8$-bit intensities).
\item \textbf{Search grid.} The scaling factor $f$ takes $41$ values from $0.5$ to $1.5$ in steps of $0.025$. For each $f$, the scaled points $c_r + f(\mathbf{x}-c_r)$ are projected into every target view possessing a global-pass output. A view contributes the fraction of projected points falling on $B_j$, provided that more than $30\%$ of the points land inside the image domain. The score is defined as the mean over these views minus $0.02\vert f-1\vert$, and the maximizer $f$ is selected.
\item \textbf{Weak evidence.} Because the threshold is set per view at the $90\text{th}$ percentile, $B_j$ does not specifically isolate the object when the global pass omits it. In such cases, it marks scattered re-generation artifacts that lack cross-view consistency, resulting in a nearly flat score landscape over $f$. The penalty term then stabilizes $f$ at or near $1$. If a scene lacks global-pass outputs entirely, we default to $f=1$. On SE3D-Near, the selected $f$ equals $1$ in $31$ of $138$ scenes, with a median of $1.00$ and $80\%$ of values lying within $[0.925, 1.13]$ (SE3D-Wide: median $1.025$, range $[0.925, 1.10]$).
\item \textbf{Outliers, $e_{\mathrm{obj}}$, and extension.} We remove depth outliers by clipping the reference depth to the $10\text{th}$--$90\text{th}$ percentile of depths inside the reference mask (eroded by $5\,\text{px}$), and lift every pixel of the full mask using the depth of the nearest interior pixel so that thin structures (e.g., a cord) retain valid depths, before applying the voted scale $f$. Here, $e_{\mathrm{obj}}$ is defined as twice the $95\text{th}$ percentile of the distances from the lifted points to their mean, measured in the plane perpendicular to the mean reference ray (i.e., the lateral width of the object). Finally, each point is replicated along its own reference ray at offsets $\{0, 0.25, 0.5, 0.75, 1\}\times 0.6\,e_{\mathrm{obj}}$ away from the camera.
\item \textbf{Window center and size.} We avoid using a single global 3D center. In each view, the window is centered on the bounding box of the projected 3D window (or the reference mask for the reference view), and the virtual camera is rotated about its center so that its optical axis passes through that target pixel. All views share a uniform window size: $1.6$ times the maximum projected bounding-box dimension across views, clamped to $[140\,\text{px}, W_{\mathrm{img}}]$. If the computed window spans the entire frame, the original camera is preserved.
\end{itemize}

\subsection{Virtual Cameras: Rotation Versus Cropping}
\label{sec:apx_camera}
Let $c_j$ be the center of camera $j$, $R_j$ its world-to-camera rotation, and $o$ the center of the 3D window. In the frame of the original camera, the object lies in the direction $d_j=R_j(o-c_j)/\lVert o-c_j\rVert$. The virtual camera retains $c_j$ and aligns its optical axis with this direction via a relative rotation $R_j^{\mathrm{rel}}$ satisfying $R_j^{\mathrm{rel}}d_j=(0,0,1)^\top$. In practice, $d_j$ is computed as the ray through the center $m_j$ of the projected 3D window, $d_j=K_j^{-1}\tilde{m}_j/\lVert K_j^{-1}\tilde{m}_j\rVert$. We fix the roll by keeping the new horizontal axis $b_1$ perpendicular to the original image's vertical axis $e_y=(0,1,0)^\top$: setting $b_3=d_j$, $b_1=(e_y\times b_3)/\lVert e_y\times b_3\rVert$, and $b_2=b_3\times b_1$, we obtain $R_j^{\mathrm{rel}}=[b_1\ b_2\ b_3]^\top$. Thus, the virtual camera pans and tilts toward the object without rotating about its optical axis, reducing to $R_j^{\mathrm{rel}}=I$ when the window is already centered. Its intrinsics place the principal point at the image center $(W_{\mathrm{img}}/2,H_{\mathrm{img}}/2)$, where $H_{\mathrm{img}}$ is the image height, and scale the focal lengths by the shared zoom factor $\zeta$,
\begin{equation}
K_j^{\mathrm{virt}}=\begin{pmatrix} \zeta f_x & 0 & W_{\mathrm{img}}/2\\ 0 & \zeta f_y & H_{\mathrm{img}}/2\\ 0 & 0 & 1\end{pmatrix}.
\label{eq:apx_kvirt}
\end{equation}
Since the original and virtual cameras share their center, a pixel $q$ of the original image and the pixel $q'$ of the virtual image that see the same ray are related by $q'\simeq K_j^{\mathrm{virt}}R_j^{\mathrm{rel}}K_j^{-1}q=H_jq$ for any scene depth. Warping the source views and the edited reference with $H_j$, and warping the result back with $H_j^{-1}$ in Eq.~\ref{eq:paste}, therefore requires no depth, while sharing one zoom factor across all views keeps the relative scale of the object unchanged.

Cropping the object window instead yields $K_j'=A_jK_j$ with
\begin{equation}
A_j=\begin{pmatrix} a_j & 0 & -a_ju_j\\ 0 & a_j & -a_jv_j\\ 0 & 0 & 1\end{pmatrix},
\label{eq:apx_crop}
\end{equation}
where $(u_j,v_j)$ is the top-left corner of the crop and $a_j$ is its resize factor. The principal point of $K_j'$ becomes $(a_j(c_x-u_j),\,a_j(c_y-v_j))$, which shifts away from the image center whenever the object is not centered in view $j$, while the camera orientation stays fixed. In contrast, rotation keeps the principal point at the image center and changes the orientation instead, forming the comparison in the lower block of Table~\ref{tab:ablation}.

The backbone receives cameras exclusively through per-pixel Pl\"ucker coordinates concatenated to each latent: for every cell of the $72\times72$ latent grid, we compute the unit ray direction $r$ and its moment $c\times r$ from the intrinsics in normalized image coordinates and the camera pose relative to a common reference camera. A virtual camera therefore enters only through $K_j^{\mathrm{virt}}$ and the rotated pose. Off-center principal points do occur in our training data: uCO3D views are cropped to an object-centered square of side $\min(H,W)$, which moves the principal point by a median of $9.1\%$ of the crop side ($90\text{th}$ percentile $25.7\%$; views whose principal point would leave the crop are skipped), whereas SceneEdit3D frames are resized without cropping. On SE3D-Wide, the 3D-window crop of Table~\ref{tab:ablation} produces offsets of the same order (median $12.9\%$, $90\text{th}$ percentile $25.7\%$), but places the principal point outside the image in $3.6\%$ of the views, a case that does not occur in training. Rotation, by contrast, keeps the principal point at the image center in every view.

\subsection{Object-Centered Pass and Compositing}
\label{sec:apx_pass}
The complete inference procedure is as follows.
\begin{enumerate}
\item \textbf{Global pass.} Generate $\{\hat I_j^{(1)}\}$ from the sources and the edited reference with the original cameras.
\item \textbf{Lifting and calibration.} Lift $M_r$ to 3D with VGGT depth and select the depth scale $f^\ast$ (Eq.~\ref{eq:depth_vote}).
\item \textbf{3D window.} Remove outliers and extend the points by up to $0.6\,e_{\mathrm{obj}}$ (Appendix~\ref{sec:apx_calib}).
\item \textbf{Object windows.} Project the 3D window into every view to obtain the side $s_j$, and set the shared zoom $\zeta=\mathrm{clip}(W_{\mathrm{img}}/\max_js_j,1,4)$.
\item \textbf{Reframing.} Build the virtual cameras (Appendix~\ref{sec:apx_camera}) and warp the sources and the edited reference with $H_j$.
\item \textbf{Object-centered pass.} Jointly regenerate the target views with the same model in the virtual cameras.
\item \textbf{Compositing.} Warp the outputs back with $H_j^{-1}$ and blend them into the sources with the feathered mask $\Omega_j$ (Eq.~\ref{eq:paste}).
\end{enumerate}
\begin{itemize}
\item \textbf{Mask $\Omega_j$.} In-front projected points of the 3D window are rasterized at $560\times 560$, closed with a $9\times 9$ kernel, and filled via their convex hull. We dilate the hull with an elliptical kernel of radius $d=\max(9,\lfloor 0.25\sqrt{a}\rfloor)$\,px ($a$: hull area in pixels) and feather it with a Gaussian kernel of size $2\lfloor d/2\rfloor+1$.

\item \textbf{Out-of-frame and occluded views.} No views are skipped during regeneration. After inverse warping, $\Omega_j$ is zeroed outside the valid frame, or set to $0$ everywhere if the 3D window projects outside the image or behind the camera (falling back to the global-pass output). For occlusions, $\Omega_j$ spans the full projected footprint without separate visibility masks, allowing the generator to preserve occluders implicitly from the source view.

\item \textbf{Seed, sampler, and warping.} Both passes share the same model, sampler ($50$ steps, guidance scale $3.0$), and seed ($23$), with the second pass using the virtual cameras and Pl\"ucker embeddings. Inputs are warped to virtual cameras via bicubic interpolation for $\zeta>1$ (area interpolation otherwise) with reflection padding, and outputs are Gaussian low-pass filtered ($\sigma=0.45\zeta$) before bilinear inverse warping.
\end{itemize}

\subsection{Hyperparameters}
\label{sec:apx_hparams}
Table~\ref{tab:apx_hparams} collects the training and inference settings.

\begin{table}[t]
\centering
\caption{\textbf{Training and inference settings of ReFOCUS.}}
\label{tab:apx_hparams}
\vspace{-3pt}
\small
\setlength{\tabcolsep}{4pt}
\renewcommand{\arraystretch}{1.10}
\fitbox{%
\begin{tabular}{@{}lp{0.50\columnwidth}@{}}
\toprule

\rowcolor{gray!15}
\multicolumn{2}{@{}l}{\textbf{Training}} \\
Backbone & Omni-3DEdit~\cite{liyi2026omni}, LoRA modules only (12.6M trainable parameters) \\
LoRA rank & 8 \\
Learning rate & $3\times10^{-5}$ \\
Steps / batch size & 7,500 / 1 \\
Resolution & $576\times576$ \\
Views per sample & edited reference and 4 target views, each with its object-free source \\
Foreground weight $\alpha$ & 0.5 \\
Precision / hardware & mixed precision, one RTX A6000 (about 8.5 hours) \\
Optimizer, schedule, seed & AdamW (PyTorch defaults), constant learning rate without warm-up, seed 23 \\
LoRA target modules & Omni-3DEdit's existing LoRA adapters in every attention projection ($q,k,v$, output), feed-forward, transformer in/out projection, and residual-block convolution \\

\midrule
\rowcolor{gray!15}
\multicolumn{2}{@{}l}{\textbf{Inference}} \\
Sampler & 50 steps, guidance scale 3.0 \\
Depth & VGGT~\cite{wang2025vggt} \\
Depth scale $f$ / penalty $\lambda$ & $[0.5,1.5]$ / 0.02 \\
Thickness extension & up to $0.6\,e_{\mathrm{obj}}$ \\
Object window & $1.6\times$ the larger projected extent \\
Zoom factor $\zeta$ & shared, clipped to $[1,4]$ \\
Views per call & one call per scene: edited reference, 10 object-free sources (reference and 9 targets), 10 outputs (21 frames) \\
Blur for $B_j$, grid of $f$, feather of $\Omega_j$ & Gaussian $\sigma=1.5$\,px, threshold $\max(20,q_{90})$ / 41 values, step 0.025 / hull dilated by $\max(9,\lfloor0.25\sqrt{a}\rfloor)$\,px, Gaussian feather \\

\bottomrule
\end{tabular}%
}
\end{table}

\subsection{Computational Cost}
\label{sec:apx_cost}
ReFOCUS adds one forward pass of VGGT and one object-centered pass to the global pass of the backbone. Table~\ref{tab:apx_cost} reports the runtime and peak GPU memory for each stage. All timings are measured sequentially on a single NVIDIA RTX A6000 GPU ($48$\,GB) across four SE3D-Wide scenes, each comprising one reference view and nine target views at $560\times 560$ resolution (with the backbone operating at $576\times 576$ using $50$ sampling steps and a guidance scale of $3.0$). We report the per-scene runtime averaged over the second through fourth scenes, excluding one-off model loading ($\approx 83$\,s for VGGT-1B), alongside the peak GPU memory of each step. Overall, ReFOCUS requires $323.0$\,s per scene ($35.9$\,s per target view), which is roughly $2.2\times$ the $146.7$\,s runtime ($16.3$\,s per target view) of Omni-3DEdit under identical settings, while maintaining comparable peak memory ($29.9$\,GB vs.\ $30.4$\,GB).

\begin{table}[t]
\centering
\caption{\textbf{Inference cost per scene.}}
\label{tab:apx_cost}
\vspace{-3pt}
\small
\setlength{\tabcolsep}{5pt}
\fitbox{%
\begin{tabular}{@{}lcc@{}}
\toprule
Step & Time (s) & Peak memory (GB) \\
\midrule
Global pass (as in Omni-3DEdit) & 158.9 & 29.9 \\
VGGT depth and calibration & 3.7 & 15.0 \\
Object-centered pass & 160.4 & 29.9 \\
\midrule
Total & 323.0 & 29.9 \\
\bottomrule
\end{tabular}%
}
\end{table}

\section{Experimental Protocols}
\label{sec:apx_protocol}

\subsection{SE3D-Near and SE3D-Wide}
\label{sec:apx_se3d}
Both test sets are built from SceneEdit3D~\cite{zhu2026jointedit3d}, which provides object-present and object-free renderings from identical cameras together with ground-truth object masks. SE3D-Near has 138 scenes and 690 target views within $30^\circ$ of the reference. SE3D-Wide has 55 scenes and 475 target views with angles of up to $160^\circ$; its four bins contain 322, 81, 27, and 45 views. The angle of target view $j$ is measured at the object,
\begin{equation}
\theta_j=\arccos\frac{(c_r-o)^\top(c_j-o)}{\lVert c_r-o\rVert\,\lVert c_j-o\rVert},
\label{eq:apx_angle}
\end{equation}
where $c_r$ and $c_j$ are the centers of the reference and the target camera and $o$ is the object center.
\subsection{Evaluation Benchmarks and Decontamination}
\label{sec:apx_benchmarks}
For both synthetic benchmarks, the 3D object center $o$ is defined as the coordinate-wise median of the 3D points obtained by back-projecting the reference ground-truth object mask using ground-truth depth, and the viewing angle is measured between the rays from $o$ to the reference and target camera centers. Each candidate scene provides one reference view and nine candidate target views subsampled from a $25$-frame clip.

\begin{itemize}
\item \textbf{SE3D-Near ($138$ scenes, $690$ views).} Starting from \texttt{Add} samples in the SceneEdit3D validation split disjoint from existing evaluation splits (held-out $45$ and validation $42$), we retain $210$ scenes whose reference object occupies $<2\%$ of the image area and that contain at least five target views with visible object area $\ge 0.05\%$. Removing $40$ scenes overlapping with the training set ($19$ object-similar and $22$ room-similar, with one overlapping in both) yields $170$ scenes. Quality filtering of the reference mask (requiring no image-border contact, occlusion $<2\%$, largest connected component $\ge 90\%$, and area $\ge 0.05\%$) removes $32$ scenes ($24$ occluded, $4$ fragmented, $4$ truncated), leaving $138$ scenes. From visible, untruncated candidate views, we uniformly sample five target views sorted by viewing angle (always including the widest-angle view), yielding $690$ target views spanning $0.1^\circ$--$30.3^\circ$.

\item \textbf{SE3D-Wide ($55$ scenes, $475$ views).} Starting from unseen \texttt{Add} scenes in the SceneEdit3D training split never used during training, $117$ scenes satisfy the small-object criteria above while having a maximum viewing angle $\ge 30^\circ$. Removing $46$ training-overlapping scenes and $16$ scenes failing reference quality filtering yields $55$ scenes. We evaluate on the $475$ valid target views common to all compared baselines ($46$ scenes contribute all nine candidate views and $9$ scenes contribute $5$--$8$ views).
\end{itemize}

\paragraph{Train--evaluation decontamination.}
To prevent object or scene leakage, we compare every evaluation candidate against the full training set ($378$ SceneEdit3D scenes and 10,204 uCO3D sequences; Appendix~\ref{sec:apx_data_format}) using exact scene-ID matching and cosine similarity of DINOv2-giant CLS embeddings computed on cropped reference objects and object-free reference frames. Scenes with object similarity $\ge 0.85$ (calibrated against six visually verified cross-room same-object pairs scoring $0.906$--$0.985$) or room similarity $\ge 0.80$ are excluded, and an automated pre-training check enforces zero violations. Across the final splits, there are zero ID overlaps, zero object pairs $\ge 0.85$ (maximum $0.849$), and zero room pairs $\ge 0.80$ (maximum $0.798$); manual inspection of the closest pairs confirmed distinct objects in different rooms sharing only coarse categories (e.g., teapots, angel figurines, pendant lights).

\paragraph{Object size distribution.}
Recomputed directly from ground-truth masks, foreground objects occupy a median area of $0.78\%$ on SE3D-Near and $0.95\%$ on SE3D-Wide in reference views (every reference object is below $2\%$ by construction). Table~\ref{tab:apx_obj_size} summarizes target-view object area statistics across angular intervals, showing that objects remain small in every angular bin.

\begin{table}[t]
\centering
\caption{\textbf{Foreground object area statistics across target views.} Percentage of image area occupied by ground-truth object masks across angular intervals.}
\label{tab:apx_obj_size}
\vspace{-3pt}
\small
\setlength{\tabcolsep}{4.5pt}
\begin{tabular}{@{}lccccc@{}}
\toprule
Split / Angle Range & Views & Median & Mean & IQR & Max \\
\midrule
SE3D-Near (All) & $690$ & $0.74\%$ & $0.81\%$ & $0.31$--$1.27\%$ & $2.04\%$ \\
\midrule
SE3D-Wide (All) & $475$ & $0.86\%$ & $0.88\%$ & $0.42$--$1.26\%$ & $2.94\%$ \\
\quad $0^\circ$--$30^\circ$ & $322$ & $0.76\%$ & $0.82\%$ & $0.40$--$1.23\%$ & $2.04\%$ \\
\quad $30^\circ$--$60^\circ$ & $81$ & $0.87\%$ & $0.90\%$ & $0.44$--$1.25\%$ & $2.94\%$ \\
\quad $60^\circ$--$90^\circ$ & $27$ & $0.90\%$ & $1.04\%$ & $0.57$--$1.56\%$ & $1.90\%$ \\
\quad $\ge 90^\circ$ & $45$ & $1.08\%$ & $1.14\%$ & $0.85$--$1.44\%$ & $2.07\%$ \\
\bottomrule
\end{tabular}
\end{table}

\paragraph{Development set for scale calibration.}
We use a separate eight-scene development set (\texttt{00015107}, \texttt{00015113}, \texttt{00015117}, \texttt{00015125}, \texttt{00015147}, \texttt{00015191}, \texttt{00015197}, \texttt{00015199}) from the SceneEdit3D validation split (verified to be disjoint from the training set, SE3D-Near, and SE3D-Wide) to calibrate spatial scale hyperparameters. As detailed in Appendix~\ref{sec:apx_boxes} and Table~\ref{tab:apx_boxes}, evaluating reference-derived 3D bounding boxes across candidate multipliers $\{1.1, 1.5, 1.75, 2.0, 2.5\}$ yields full object enclosure rates of $43\%$, $62\%$, $68\%$, $69\%$, and $74\%$, respectively, motivating the $2\times$ enlargement used for box-conditioned baselines. On the same development set, we set the object-window expansion multiplier of ReFOCUS (Sec.~\ref{sec:reframing}) to $1.6\times$ to balance target enclosure against the shared zoom factor $\zeta \in [1,4]$.

\subsection{Real-Capture Set}
\label{sec:apx_real}
The real-capture set comprises $17$ target views across five real-world scenes (Table~\ref{tab:apx_real}). Every input and ground-truth pixel in this set is an actual photograph, with no 3DGS renderings used. For the four scenes from 360-USID~\cite{wu2025aurafusion360} (\texttt{carton}, \texttt{cone}, \texttt{striped cone}, and \texttt{skateboard}), each view pairs an object-free photograph with a with-object photograph captured from a nearby camera position and aligned via a SIFT+RANSAC homography. For S24-Capture (\texttt{tissue box}), four viewpoints (A--D) were captured handheld with and without the object at $3$--$9$\,s intervals and aligned using SIFT+RANSAC homographies (achieving median residuals of $1.7$--$2.0$\,px at $3000\times 4000$ resolution). Object masks for S24-Capture are obtained with SAM~2.1-L~\cite{ravi2025sam} prompted by the bounding box and center click of the largest image-difference region; view C serves as the reference and the remaining three (D, A, B) serve as targets.

\begin{itemize}
\item \textbf{Pair alignment quality and parallax limitation.} On 360-USID, candidate pairs are accepted only if background alignment achieves $\text{PSNR}\ge 24$\,dB, median alignment residual is $\le 1.5$\,px (at $720$\,px width), and the camera baseline is $\le 0.12\times$ the object distance ($\approx 7^\circ$). Because only one pair met these thresholds on \texttt{skateboard}, we relaxed them to $22$\,dB, $2.0$\,px, and $0.15\times$ distance for that scene. Across the $14$ selected 360-USID target views, background alignment reaches $24.0$--$25.2$\,dB ($0.32$--$0.46$\,px residual) on \texttt{carton}, $24.0$--$25.3$\,dB ($0.33$--$0.45$\,px) on \texttt{cone}, $25.3$--$26.6$\,dB ($0.49$--$0.67$\,px) on \texttt{striped cone}, and $22.0$--$23.3$\,dB ($0.47$--$0.60$\,px) on \texttt{skateboard}, with camera baselines spanning $0.045$--$0.132\times$ the object distance ($3^\circ$--$8^\circ$). Because the ground-truth with-object photograph is captured from a viewpoint $3^\circ$--$8^\circ$ offset from the object-free input camera, minor object parallax persists after homography alignment, placing an inherent upper bound on pixel-wise metrics such as PSNR even for an ideal method.

\item \textbf{Target view selection protocol.} For each 360-USID scene, we designate the valid pair with the widest angular spread to all other valid pairs as the reference view (breaking ties by larger mask area). Target views are then matched without replacement to five angular bins ($\{10^\circ, 30^\circ, 50^\circ, 70^\circ, \ge 90^\circ\}$ relative to the reference), selecting the closest pair within $15^\circ$ of each bin center (and the widest pair $\ge 80^\circ$ for the last bin). Leaving unfilled bins empty yields $4, 3, 3,$ and $4$ target views across the four scenes ($14$ total). On S24-Capture, all four captured viewpoints are used without subsampling: view C serves as the reference, and views D ($59^\circ$), A ($146^\circ$), and B ($155^\circ$) serve as targets. All selection rules and view lists were finalized prior to running any method.
\end{itemize}

\begin{table}[t]
\centering
\caption{\textbf{Scenes of the real-capture set.}}
\label{tab:apx_real}
\vspace{-3pt}
\small
\setlength{\tabcolsep}{4pt}
\fitbox{%
\begin{tabular}{@{}llcc@{}}
\toprule
Source & Object & Target views & Angles \\
\midrule
360-USID & carton & 4 & $39.0^\circ$--$138.2^\circ$ \\
360-USID & cone & 3 & $10.1^\circ$--$131.6^\circ$ \\
360-USID & striped cone & 3 & $13.4^\circ$--$40.4^\circ$ \\
360-USID & skateboard & 4 & $27.3^\circ$--$129.8^\circ$ \\
S24-Capture & tissue box & 3 & $59.0^\circ$--$155.0^\circ$ \\
\midrule
Total & & 17 & $10.1^\circ$--$155.0^\circ$ \\
\bottomrule
\end{tabular}%
}
\end{table}

\subsection{Placement Boxes for Box-Conditioned Baselines}
\label{sec:apx_boxes}
Baselines that require a placement box receive a box derived without ground-truth information: a 3D bounding box is fitted to the VGGT depth inside the reference mask and projected into each target view. Because boxes estimated from a single view drift at large viewpoint differences, they are enlarged by a $2\times$ box scale. As shown in Table~\ref{tab:apx_boxes} (measured across $72$ target views on the $8$ development scenes), a $2\times$ scale balances the object enclosure rate ($69\%$) against the resulting box area ($25.5\%$ of the image); larger scales yield diminishing gains in enclosure while substantially inflating the box area.

Table~\ref{tab:apx_box_stats} reports the image area covered by these $2\times$ boxes and their object enclosure rates ($\ge 99\%$ mask coverage) across evaluation benchmarks. On SE3D-Wide at viewing angles $\ge 90^\circ$, the projected box encloses the ground-truth object in only $29\%$ of views, which we attribute to single-view depth drift, whereas on 360-USID scenes, depth uncertainty causes the projected box to cover $69.8\%$--$100\%$ of the image (mean $86.3\%$). Under this box-conditioned evaluation protocol, baseline results reflect both reference-derived placement estimation and object insertion quality, whereas ReFOCUS operates without placement boxes.

\begin{table}[t]
\centering
\caption{\textbf{Effect of the box scale on the development set.} Share of views whose ground-truth object is fully enclosed ($\ge 99\%$ coverage) by the projected box, and share of the image covered by the box.}
\label{tab:apx_boxes}
\vspace{-3pt}
\small
\setlength{\tabcolsep}{5pt}
\fitbox{%
\begin{tabular}{@{}lcc@{}}
\toprule
Box scale & Object enclosed (\%) & Box area (\% of image) \\
\midrule
$1.1\times$ & 43 & 8.8 \\
$1.5\times$ & 62 & 16.2 \\
$1.75\times$ & 68 & 20.9 \\
$2\times$ (used) & 69 & 25.5 \\
$2.5\times$ & 74 & 34.0 \\
\bottomrule
\end{tabular}%
}
\end{table}

\begin{table}[t]
\centering
\caption{\textbf{Placement box statistics across evaluation benchmarks.} Image area covered by the $2\times$-enlarged placement boxes and share of target views where the ground-truth object is fully enclosed ($\ge 99\%$ coverage). Boxes drift at wide angles (SE3D-Wide) or span nearly the entire frame due to depth errors (360-USID).}
\label{tab:apx_box_stats}
\vspace{-3pt}
\small
\setlength{\tabcolsep}{4.5pt}
\fitbox{%
\begin{tabular}{@{}lcccc@{}}
\toprule
Benchmark / Angle range & Views & Mean area (\%) & Median area (\%) & Object enclosed (\%) \\
\midrule
SE3D-Near (All) & 690 & 7.6 & 4.2 & 93 \\
\midrule
SE3D-Wide (All) & 475 & 7.6 & 6.8 & 72 \\
\quad $0^\circ$--$30^\circ$ & 322 & 6.8 & 6.0 & 80 \\
\quad $30^\circ$--$60^\circ$ & 81 & 8.6 & 8.1 & 70 \\
\quad $60^\circ$--$90^\circ$ & 27 & 11.4 & 10.6 & 52 \\
\quad $\ge 90^\circ$ & 45 & 8.5 & 7.9 & 29 \\
\midrule
Real-Capture (All) & 17 & 71.8 & 77.5 & 100 \\
\quad 360-USID & 14 & 86.3 & 84.1 & 100 \\
\quad S24-Capture (\texttt{tissue box}) & 3 & 4.3 & 5.2 & 100 \\
\bottomrule
\end{tabular}%
}
\end{table}

\subsection{Baseline Settings}
\label{sec:apx_baselines}
All baselines are run with their released implementations. Single-view methods process one object-free target view at a time, and multi-view methods receive all object-free source views along with camera poses when supported (Sec.~\ref{sec:experiments}). Ground-truth target boxes are not used for generation by any method. Table~\ref{tab:apx_baselines} lists the inputs and settings of each baseline.

\begin{table}[t]
\centering
\caption{\textbf{Inputs and settings of the 14 baselines.}
Methods are grouped by their underlying editing paradigms.}
\label{tab:apx_baselines}
\vspace{-3pt}
\small
\setlength{\tabcolsep}{4pt}
\renewcommand{\arraystretch}{1.14}

\fitbox{%
\begin{tabular}{@{}lllllll@{}}
\toprule
Method & Target-view input & Reference & Placement
& Resolution & Sampling & Output \\
\midrule

\rowcolor{gray!15}
\multicolumn{7}{@{}l}{\textbf{(a) Single-view insertion and editing}} \\
AnyDoor~\cite{chen2024anydoor} \venue{CVPR'24}
& one view, square crop of $1.5$--$3\times$ the box
& image and mask & box as target mask
& 512 & DDIM 50 steps, CFG 5 & crop pasted back \\

OmniPaint~\cite{yu2025omnipaint} \venue{ICCV'25}
& one view, full frame & object on white
& box as mask (region blacked out)
& 560 & 28 steps & full frame \\

Insert Anything~\cite{song2026insert} \venue{AAAI'26}
& one view, square crop around the box
& object on white (Redux) & dilated box as mask
& 768 (diptych) & 50 steps, guidance 30 & crop pasted back \\

DIRECT~\cite{gong2026direct} \venue{ICML'26}
& one view + rendered proxy
& image and mask (TRELLIS proxy)
& box sets proxy position and scale
& 1024 & 28 steps, guidance 30 & patch pasted back \\

D2R~\cite{jo2026depth} \venue{arXiv'26}
& one view, window of $3\times$ the box
& image and mask & box as insertion region
& 1024 & 28 steps & pasted back \\

FLUX.3-Klein~\cite{bfl2026flux3klein} \venue{Released 2026-10}
& one view & object on white
& box as mask image, instruction
& 1024 & 16 steps & full frame \\

Qwen-Image-2.1-Turbo~\cite{qwen2026image21turbo}
\venue{Released 2026-10}
& one view & object on white
& box as mask image, instruction
& 1024 & 8 steps & full frame \\

\midrule
\rowcolor{gray!15}
\multicolumn{7}{@{}l}{\textbf{(b) Multi-view and video}} \\
MVInpainter~\cite{cao2024mvinpainter} \venue{NeurIPS'24}
& reference + 9 views
& reference as edited first frame
& box mask per view
& 512 & DDIM 50 steps, CFG 7.5 & box region composited \\

VACE~\cite{jiang2025vace} \venue{ICCV'25}
& 37-frame clip, each view $\times$4
& reference as frame 0, object on white
& box mask, region filled gray
& 560 & 50 steps, CFG 5 & full frame \\

Fillerbuster~\cite{weber2025fillerbuster} \venue{3DV'26}
& reference + 9 views, ray maps
& reference as known view
& box as unknown region
& 512 & 50 steps, CFG 7 & full frame \\

Omni-3DEdit~\cite{liyi2026omni} \venue{CVPR'26}
& object-free views, cameras
& reference as edited view
& none
& 576 & 50 steps, CFG 3 & full frame \\

\midrule
\rowcolor{gray!15}
\multicolumn{7}{@{}l}{\textbf{(c) 3D-based}} \\
TRELLIS~\cite{xiang2025structured} \venue{CVPR'25}
& cameras, object-free view
& image and mask $\to$ 3D Gaussians
& object fitted inside the box
& 518 in / 560 render
& default sampler & render composited \\

Gen. Obj. Insertion~\cite{zhong2025generative} \venue{VisInf'25}
& reference + 9 views (14 frames), DPT depth
& reference as first view
& box mask per view
& 512 & 25 steps, CFG 1$\to$2.5 & full frame \\

InstaInpaint~\cite{you2026instainpaint} \venue{NeurIPS'25}
& reference + 3 views per call, cameras
& reference as unmasked view
& box as hole
& 512 & feed-forward & rendered frame \\

\bottomrule
\end{tabular}%
}
\end{table}

\paragraph{AnyDoor, OmniPaint, Insert Anything, and DIRECT.}
We use the released weights: the AnyDoor checkpoint (\texttt{epoch=1-step=8687}), the OmniPaint insertion LoRA on FLUX.1-dev, the Insert Anything LoRA on FLUX.1-Fill-dev with FLUX.1-Redux, and the DIRECT weights on FLUX.1-Fill-dev. Each method receives the reference image with its object mask, one object-free target view, and the projection of the enlarged placement box as its binary target mask. AnyDoor and Insert Anything follow their native crop-and-paste pipelines: they crop a square window around the box (AnyDoor at $512\times 512$, Insert Anything as a $768$-pixel diptych with the reference), generate the region, and paste it back into the view. OmniPaint generates the full $560\times 560$ frame with the box region blacked out, and we retain its entire output frame. Because the DIRECT release only provides an interactive demo requiring manual proxy placement, we automate this step with one fixed 3D pose per scene: a TRELLIS proxy generated from the reference image is kept upright, fitted to the reference silhouette in the reference camera, placed at the distance of the box center from the reference camera (which determines its scale), and rendered into each target camera. DIRECT's generation ($1024\times 1024$, $28$ steps, guidance $30$) and patch paste-back with AdaIN color correction remain unchanged. All methods use default sampling with seed $23$ without additional compositing. Outputs are resized to $560\times 560$ for evaluation, and views whose projected box falls outside the image retain the object-free input.

\paragraph{D2R, FLUX.3-Klein, and Qwen-Image-2.1-Turbo.}
These three methods follow a unified evaluation protocol. Each model receives one object-free target view of $560\times 560$ pixels, the reference object, and the projected placement box of Appendix~\ref{sec:apx_boxes}, without additional views or camera poses. All models run at $1024\times 1024$ with Lanczos resampling between $1024\times 1024$ and $560\times 560$, using a fixed random seed across all views. D2R~\cite{jo2026depth} executes its two stages, namely Depth Anything V2 (ViT-L) with the D2R adapter ($50\text{K}$ training steps) for composite-depth prediction followed by FLUX.1-Fill-dev with FLUX.1-Redux and the D2R LoRA ($40\text{K}$ training steps) for depth-conditioned rendering, using $28$ sampling steps with the box as the insertion region. Because the target objects are small, D2R operates on a square window centered at the box with a side length equal to three times the longer box side (clipped to the image frame), which is upsampled to $1024\times 1024$ and subsequently downsampled and pasted back at the same location; the reference object is segmented using its mask and placed on a white square canvas. FLUX.3-Klein~\cite{bfl2026flux3klein} and Qwen-Image-2.1-Turbo~\cite{qwen2026image21turbo} are instruction-based editors without dedicated mask inputs. They receive three images (the object-free target view, the reference object on a white background, and the placement box rendered as a binary mask) paired with the instruction: \emph{``Image 1 is the background. Image 2 is the reference. Insert the main subject from the reference image into the background image. Integrate the reference subject naturally with coherent perspective, scale, lighting, contact shadows and occlusion. Preserve unrelated background content. Return only a single edited version of the background image. Image 3 is a binary target-region mask aligned with Image 1. Place the reference subject in its white region; black indicates the surrounding background.''} FLUX.3-Klein runs for $16$ sampling steps and Qwen-Image-2.1-Turbo for $8$ steps, both without classifier-free guidance. The reported metrics are evaluated on the full generated frames: the $1024\times 1024$ output is downsampled to $560\times 560$ without pasting back inside the box, meaning pixels outside the box are also regenerated by the model.

\paragraph{MVInpainter, VACE, Fillerbuster, and Omni-3DEdit.}
Each call processes the reference view alongside nine target views; scenes with more target views are partitioned into multiple calls, each including the reference. MVInpainter (\texttt{MVInpainter-O-512}) runs in novel-view insertion mode on ten frames at $512\times 512$, taking the reference photo as the edited first frame, the object-free target views with box masks as the remaining frames, and ``a \emph{noun}'' as the prompt (where \emph{noun} denotes the object category from the dataset metadata, e.g., \texttt{skateboard} or \texttt{tissue box}). Rather than camera poses, it uses optical flow (RAFT) computed from the object-free frames and runs DDIM for $50$ steps (CFG $7.5$), preserving input pixels outside the mask. VACE (\texttt{Wan2.1-VACE-1.3B}) takes a $37$-frame video at $560\times 560$, where frame $0$ is the reference photo and target views follow in capture-trajectory order (SceneEdit3D) or angular order relative to the reference (real captures). Each target view is repeated four times to occupy one temporal latent frame of the Wan VAE, with its box region filled in gray and masked; the cut-out object on white is supplied as VACE's reference image with the prompt ``a \emph{noun}''. VACE samples via flow-matching Euler for $50$ steps (CFG $5$, shift $16$), taking one of the four generated copies per view. Fillerbuster processes the ten views with per-call normalized Pl\"ucker ray maps computed from camera poses, treating the reference as fully known and the box region in each target view as unknown; it runs at $512\times 512$ for $50$ steps with multi-view CFG $7$ and an empty text prompt. Omni-3DEdit runs in its official $21$-frame setting at $576\times 576$ without boxes, taking the ten object-free views as sources, the reference photo as the edited condition view, and the same ten cameras as targets; it samples via Euler EDM for $50$ steps (CFG $3$), including its final phase where pretrained SEVA continues from the condition view. VACE, Fillerbuster, and Omni-3DEdit regenerate full frames, which are retained as-is and resized to $560\times 560$.

\paragraph{TRELLIS, Gen.\ Obj.\ Insertion, and InstaInpaint.}
TRELLIS (\texttt{TRELLIS-image-large}, default sampler) lifts the reference image (using its object mask as the alpha channel) into 3D Gaussians, which we position in the scene since TRELLIS lacks scene context: the asset is kept upright along the scene up-axis estimated from camera poses, its yaw is grid-searched, its scale and image-plane position are optimized to match the reference silhouette within the enlarged box, and its depth along reference rays is selected to maximize overlap with the unenlarged box. The placed Gaussians are rendered into each target camera, depth-occluded using the object-free scene depth, and alpha-composited onto the target view with raw colors (without relighting or cast shadows). Gen.\ Obj.\ Insertion is designed to inpaint a single view from a text prompt and a 3D box, propagate it via multi-view diffusion, and fit 3DGS; we adapt it by replacing the text-driven first view with our reference photo (omitting text prompts) and supplying the enlarged reference-only placement box projected into every view as its mask. Its diffusion model processes the reference and nine target views stretched to $14$ frames alongside DPT depth at $512\times 512$ for $25$ steps (CFG ramping from $1$ to $2.5$), and we evaluate its multi-view diffusion outputs directly without final 3DGS fitting. InstaInpaint is a feed-forward model taking four posed views at $512\times 512$; each call supplies the unmasked reference view and three target views with their boxes as holes, and we evaluate the predicted 3D Gaussians rendered at the target cameras.

\paragraph{Methods that are not compared.}
Coupled Diffusion Sampling~\cite{alzayer2026coupled}, TINKER~\cite{zhao2025tinker}, and JointEdit3D~\cite{zhu2026jointedit3d} had no public implementation when the experiments were run and are therefore not included (Sec.~\ref{sec:experiments}).

\subsection{VLM-Based Metrics}
\label{sec:apx_vlm}
\paragraph{Presence, identity, and quality metrics.}
Pres., SC, and PQ are obtained from a single call to Qwen3-VL-32B~\cite{bai2025qwen3vl} at temperature $0$ for each generated target view. The evaluator receives three crops resized to $512$ pixels: the reference crop expanded by $1.6\times$ around the object mask, and crops of the object-free input and generated output centered on the target ground-truth bounding box enlarged by $2\times$ (at least $160$ pixels). It outputs presence $p$, identity $i$, and quality $q$ on a $0$--$10$ scale, yielding $\mathrm{SC}=\min(p,i)/10$, $\mathrm{PQ}=q/10$, and Pres.\ as the fraction of views with $p\ge 5$. As sanity checks on SE3D-Wide, the evaluator detects presence in $97.3\%$ of ground-truth images versus $1.7\%$ of object-free inputs.

\begin{itemize}
\item \textbf{Evaluation prompt.} The evaluation prompt, followed in the same message by the three images:
\begin{quote}\small
You are an expert judge of object insertion into photographs of a 3D scene.\\
You get three images.\\
Image 1 (REFERENCE): the object that had to be inserted, shown in an edited photo of the scene. The object may be seen from a different viewpoint than in Image 3.\\
Image 2 (BEFORE): a crop of another view of the same scene before the insertion, around the place where the object belongs.\\
Image 3 (AFTER): the same crop after a method inserted the object.\\[3pt]
Rate three things from 0 to 10.\\
(a) PRESENCE: compared with Image 2, does Image 3 contain a newly added, solid object near the centre of the crop? 0 = nothing was added (Image 3 shows the same scene as Image 2), or only a blur, smear or faint ghost was added. 10 = a clear, solid object was added.\\
(b) IDENTITY: is the added object the same physical object as in Image 1 - same category, shape, proportions, colours, materials and parts - allowing for the change of viewpoint? 0 = a different object, or no added object. 10 = clearly the same object.\\
(c) QUALITY: is the added object well formed - complete, sharp, not duplicated, not melted or distorted, not transparent, with a plausible size and support (standing on a surface or hanging, as in Image 1)? 0 = broken or no added object. 10 = a clean, realistic object.\\
Judge only the added object, not the rest of the image. Objects that were already in Image 2 do not count.\\[3pt]
Answer with JSON only: \texttt{\{"presence": <0-10>, "identity": <0-10>, "quality": <0-10>, "reasoning": "<one or two sentences>"\}}
\end{quote}

\item \textbf{Threshold calibration ($p\ge 5$).} The threshold $p\ge 5$ is the midpoint of the $0$--$10$ scale. As detailed in Appendix~\ref{sec:apx_human} and Table~\ref{tab:apx_human}, we validated this threshold against human annotations on $513$ generated outputs: $147$ outputs from the SceneEdit3D validation set where Omni-3DEdit omits the object ($49$ views $\times$ $3$ models) and $366$ outputs from 360-USID views separated by $\ge 90^\circ$ from the reference ($61$ views $\times$ $6$ models). Each output is labeled as \emph{drawn}, \emph{wrong place}, \emph{faint}, \emph{drawn over an occluder}, \emph{wrong pose}, or \emph{missing}. Treating all non-\emph{missing} labels as present, $p\ge 5$ achieves $98.2\%$ agreement ($504$ of $513$ outputs, with $5$ false positives and $4$ false negatives), and any threshold from $1$ to $6$ yields over $94\%$ agreement.
\end{itemize}

\paragraph{Geometry score (Geo).}
Because Pres., SC, and PQ evaluate the object inside a ground-truth-centered crop without directly comparing against ground-truth geometry, an object placed at an inaccurate location, scale, or pose within that window can still score high. Geo directly evaluates the 3D geometry of the inserted object relative to the ground-truth view. For each generated target view, a VLM, Claude Opus 5.5 (\texttt{claude-opus-5-5}), receives three $512$-pixel crops of the same square window centered at the ground-truth object box enlarged by $3\times$ (at least $224$ pixels): the object-free input, the ground-truth image, and the generated output, without access to the reference image or method identity. It rates position, scale, orientation, and contact/occlusion on a $0$--$10$ scale, and Geo is computed as the mean of the four scores divided by $10$ (assigning $0$ across all dimensions if no solid object is added). Geo is reported on SE3D-Wide, the real-capture set, and our ablation studies.

\begin{itemize}
\item \textbf{Evaluation prompt.} The evaluation prompt, followed in the same message by the three images:
\begin{quote}\small
You are an expert judge of the 3D geometry of object insertion into photographs of a 3D scene. Judge ONLY geometry: where the inserted object is, how large it is, which way it is turned, and how it sits among the scene parts. Ignore colour, texture, sharpness and fine detail.\\
You get three images, all the same crop of one camera view:\\
Image 1 (BEFORE): the view before the insertion.\\
Image 2 (GROUND TRUTH): the same view with the object correctly inserted. The inserted object is what is new in Image 2 compared with Image 1.\\
Image 3 (RESULT): the same view after a method inserted the object.\\[3pt]
Compare the newly added object in Image 3 with the object in Image 2 and rate from 0 to 10.\\
(a) POSITION: it occupies the same place, on the same supporting surface. 0 = no object was added, or it is clearly somewhere else. 10 = the same place.\\
(b) SCALE: it has the same size relative to the scene. 0 = no object was added, or it is far too large or too small. 10 = the same size.\\
(c) ORIENTATION: the same side of the object faces the camera and it is turned and tilted the same way. 0 = no object was added, or it is clearly turned differently. 10 = the same pose.\\
(d) CONTACT\_OCCLUSION: it touches the same surface in the same way (not floating, not sunk in), and it hides and is hidden by the same scene parts. 0 = no object was added, or this is clearly wrong. 10 = the same.\\
Only a newly added solid object counts; objects that were already in Image 1 do not. A blur, smear or faint ghost is not an added object (score 0). Score geometry even if the added object looks different from Image 2 (other colours, blurry, simplified): a different-looking object at the right place, size and pose still gets high geometry scores, and a perfect-looking object at the wrong place, size or pose gets low ones.\\[3pt]
Answer with JSON only: \texttt{\{"position": <0-10>, "scale": <0-10>, "orientation": <0-10>, "contact\_occlusion": <0-10>, "reasoning": "<one sentence>"\}}
\end{quote}

\item \textbf{Calibration.} On the $513$ human-annotated views described above, Geo separates \emph{drawn} (correctly placed) objects from all other views with an AUC of $0.986$, and from \emph{drawn at the wrong place} objects with an AUC of $0.968$. Mean Geo scores are $0.72$ for \emph{drawn}, $0.36$ for \emph{drawn at the wrong place}, $0.37$ for \emph{faint}, and $0.02$ for \emph{missing}. As controls on the real-capture set, ground-truth images achieve $1.00$ while object-free inputs receive $0.00$. Across all $15$ methods on SE3D-Wide, Geo correlates with Mask IoU (Spearman $\rho=0.85$).

\item \textbf{Execution.} Each view is evaluated via a separate non-interactive call to the Claude Code CLI (\texttt{version 2.1.326}) with reasoning effort set to high, tools disabled, no session persistence, and prompt caching turned off. Because the CLI does not expose temperature or seed parameters, default settings are used and each score is obtained from a single call. All calls returned valid JSON outputs across $513$ calibration views, 7,125 SE3D-Wide views ($475\text{ views}\times 15\text{ methods}$), $289$ real-capture views ($17\text{ views}\times 15\text{ methods}$ plus $34$ control views), and 3,316 ablation views.
\end{itemize}

\subsection{Agreement of the Presence Score with Human Labels}
\label{sec:apx_human}
The binary presence decision ($p\ge 5$) agrees with human annotations on $98.2\%$ ($504$ of $513$) of evaluated outputs, comprising $147$ from the SceneEdit3D validation set and $366$ from 360-USID (Table~\ref{tab:apx_human}).

\begin{itemize}
\item \textbf{Annotated outputs and labeling protocol.} The labeled outputs come from Omni-3DEdit and intermediate variants of our model (no other baseline outputs are included). The first subset comprises $49$ target views from the SceneEdit3D validation set where Omni-3DEdit omits the object, each evaluated for Omni-3DEdit and two variants of our model ($147$ outputs). The second subset comprises $61$ target views separated by $\ge 90^\circ$ from the reference across the four 360-USID scenes, each evaluated for Omni-3DEdit and five variants of our model ($366$ outputs). Annotations were produced by three annotators who reviewed and corrected initial pre-labels proposed by Claude. Each output is assigned one of six labels: \emph{drawn} (a recognizable instance of the object near the ground-truth location), \emph{wrong place} (an object with minimal overlap with the ground-truth location), \emph{faint} (blurred or fragmentary), \emph{drawn over an occluder}, \emph{wrong pose}, or \emph{missing}. For binary agreement, every label except \emph{missing} is counted as present.

\item \textbf{Confusion matrix and error analysis.} Across all $513$ outputs, the $p\ge 5$ decision yields $504$ agreements ($98.2\%$), $5$ false positives, and $4$ false negatives (Table~\ref{tab:apx_human}). All $5$ false positives occur on the SceneEdit3D validation set, arising when faint or melted residue scores at or above the threshold ($p\ge 5$) or when Omni-3DEdit alters or duplicates existing background objects (e.g., an extra floor lamp, duplicated wall pictures, or a re-rendered lamp and vase) that the VLM judge mistakes for the inserted object. The $4$ false negatives ($3$ on SceneEdit3D validation and $1$ on 360-USID) correspond to off-center objects generated near the edge of the evaluated crop or \emph{faint}/blurred instances scored below $5$.
\end{itemize}

\begin{table}[t]
\centering
\caption{\textbf{Agreement between the presence decision and human labels.} FP: labeled \emph{missing} but $p\geq5$. FN: labeled present (any non-\emph{missing} label) but $p<5$.}
\label{tab:apx_human}
\vspace{-3pt}
\small
\setlength{\tabcolsep}{5pt}
\fitbox{%
\begin{tabular}{@{}lcccc@{}}
\toprule
Source & Outputs & Agreement (\%) & FP & FN \\
\midrule
SceneEdit3D validation & 147 & 94.6 & 5 & 3 \\
360-USID & 366 & 99.7 & 0 & 1 \\
\midrule
All & 513 & 98.2 & 5 & 4 \\
\bottomrule
\end{tabular}%
}
\end{table}

\subsection{Image-Space Metrics}
\label{sec:apx_metrics}

\begin{table}[t]
\centering
\caption{\textbf{Background change and the Mask IoU threshold on SE3D-Wide (475 views).} Background PSNR compares the output with the object-free input outside the dilated evaluation window (median over views; $\infty$: identical). $T>20$: share of views in which the method's own background change raises the threshold.}
\label{tab:apx_iou_bg}
\small
\setlength{\tabcolsep}{4pt}
\begin{tabular}{@{}lccc@{}}
\toprule
Method & Mask IoU & Background PSNR (dB) & $T>20$ (\%) \\
\midrule
AnyDoor & .140 & 43.5 & 0.0 \\
OmniPaint & .200 & 35.0 & 0.4 \\
Insert Anything & .148 & 43.5 & 0.0 \\
DIRECT & .318 & $\infty$ & 0.0 \\
D2R & .180 & 39.2 & 0.0 \\
FLUX.3-Klein & .070 & 27.7 & 29.5 \\
Qwen-Image-2.1-Turbo & .176 & 33.3 & 3.4 \\
\midrule
MVInpainter & \underline{.380} & 41.8 & 0.0 \\
VACE & .288 & 35.9 & 0.0 \\
Fillerbuster & .362 & 33.2 & 0.6 \\
Omni-3DEdit & .238 & 24.6 & 72.6 \\
\midrule
TRELLIS & .350 & $\infty$ & 0.0 \\
Gen.\ Obj.\ Insertion & .303 & 30.3 & 5.3 \\
InstaInpaint & .355 & 34.4 & 10.5 \\
\midrule
ReFOCUS (Ours) & \textbf{.533} & $\infty$ & 0.0 \\
\bottomrule
\end{tabular}
\end{table}

All image-space metrics are evaluated on the object region across every target view, including views where a method fails to insert the object, so omissions lower the average scores rather than being excluded. DINO~\cite{oquab2023dinov2} and CLIP~\cite{radford2021learning} measure cosine similarity between the generated and ground-truth object crops, Mask IoU compares the spatial region modified by a method against the ground-truth object mask, and PSNR, SSIM, and LPIPS evaluate pixel- and perceptual-level fidelity within the ground-truth object mask.

\begin{itemize}
\item \textbf{DINO and CLIP.} DINO uses DINOv2 ViT-g/14 (class token) and CLIP uses CLIP ViT-L/14 with OpenAI weights. Both metrics are computed on the same masked object crop: a square window centered on the ground-truth object bounding box with a side length of $1.1\times$ its longer side (minimum $32$ pixels, using reflection padding at image borders), resized to $512\times 512$ via bicubic interpolation. In both the generated and ground-truth crops, all pixels outside the ground-truth object mask are filled with neutral gray ($128$). Each crop is then resized to $224\times 224$ for feature extraction, and the score is reported as the cosine similarity between the two embeddings. Consequently, a missing or misplaced object lowers the score, whereas background variations have no effect.

\item \textbf{Mask IoU.} The modified region is extracted within a square evaluation window centered on the ground-truth object box with a side length of $3\times$ its longer side (minimum $96$ pixels). Both the generated output and the object-free input are smoothed with a Gaussian filter ($\sigma=1.5$ pixels), and their pixel-wise difference is computed as the maximum absolute difference across RGB channels. A pixel is classified as changed if this difference exceeds an adaptive per-image threshold $T=\max(20,\,d_{95})$, where $d_{95}$ denotes the $95\text{th}$ percentile of the same difference outside the $15$-pixel-dilated evaluation window. The resulting binary mask is cleaned using a $3\times 3$ morphological opening, and connected components smaller than $0.03\%$ of the image area are discarded; Mask IoU is then computed between this remaining region and the ground-truth object mask. Because $T$ adapts to each output's background variation, methods that regenerate the entire frame are not penalized for global background shifts, as only changes exceeding background fluctuations are counted. On SE3D-Wide, $T$ rises above $20$ in $72.6\%$ of views for Omni-3DEdit and $29.5\%$ for FLUX.3-Klein, while remaining at $20$ in nearly all views for other methods (Table~\ref{tab:apx_iou_bg}). Whole-frame regeneration baselines (VACE, Fillerbuster, Gen.\ Obj.\ Insertion, and InstaInpaint) achieve Mask IoUs of $0.288$--$0.362$, outperforming methods that paste their output back into the background such as AnyDoor, Insert Anything, and D2R ($0.140$--$0.180$), which indicates that full-frame regeneration does not by itself lower this metric.

\item \textbf{PSNR, SSIM, and LPIPS.} PSNR is computed over pixels inside the ground-truth object mask at the native $560\times 560$ resolution. SSIM and LPIPS (AlexNet backbone) are evaluated on the $512\times 512$ masked object crop described above; their spatial error maps (the per-pixel SSIM map averaged across RGB channels and the spatial LPIPS map) are averaged only over pixels inside the ground-truth mask so that the neutral gray background does not dilute the scores.
\end{itemize}

\subsection{3D Reconstruction Protocol}
\label{sec:apx_recon}
For each of the $42$ evaluated objects (from the $55$ SE3D-Wide scenes), the nine generated target views (excluding the reference view) are passed to VGGT-1B~\cite{wang2025vggt}, and the object point cloud $P$ is extracted from the resulting reconstruction. Applying the identical pipeline to the nine ground-truth target images yields the reference point cloud $G$. With Euclidean point-to-set distance $d(x,S)=\min_{y\in S}\lVert x-y\rVert$ and object size $s$, precision and recall at threshold $\tau=0.05\,s$ are defined as
\begin{equation}
\begin{aligned}
\mathrm{Pr}&=\frac{|\{x\in P: d(x,G)<\tau\}|}{|P|},\\
\mathrm{Re}&=\frac{|\{y\in G: d(y,P)<\tau\}|}{|G|},
\end{aligned}
\label{eq:apx_pr}
\end{equation}
and $\text{F@}5\%$ is their harmonic mean~\cite{knapitsch2017tanks}. The size-normalized Chamfer distance is
\begin{equation}
\mathrm{CD}=\frac{1}{2s}\Big(\frac{1}{|P|}\sum_{x\in P}d(x,G)+\frac{1}{|G|}\sum_{y\in G}d(y,P)\Big).
\label{eq:apx_cd}
\end{equation}

\begin{itemize}
\item \textbf{Object scale and metric implementation.} The object size $s$ is defined as the diagonal length of the axis-aligned bounding box spanned by the $2\text{nd}$ and $98\text{th}$ coordinate percentiles of the ground-truth object points $G$. Eq.~\ref{eq:apx_cd} matches our exact implementation: Euclidean distances are unsquared, each direction is averaged over its respective point set, and the sum is normalized by $2s$. Precision and recall follow the strict inequalities in Eq.~\ref{eq:apx_pr} at $\tau=0.05\,s$.

\item \textbf{Reconstruction, alignment, and object-point extraction.} Each view is cropped to a square centered on the ground-truth object box with a side length of $3\times$ its longer side (minimum $160$ pixels, identical across all methods), resized to $560\times 560$, and assigned updated camera intrinsics. VGGT-1B predicts depth, confidence, and camera poses across the nine crops, and a single similarity transform maps the predicted camera centers to the known camera centers. Points below the $20\text{th}$ percentile of per-view depth confidence are discarded, as are points lacking consistent depth (within $1.5\%$) in at least two other views. Ground-truth object points $G$ are taken from the ground-truth reconstruction within eroded ground-truth object masks. Each method's reconstruction is aligned to the ground-truth reconstruction via a robust similarity transform (three iterative refits on the $80\%$ smallest residuals) estimated on shared background pixels outside the dilated ground-truth masks. Its object points $P$ are extracted as points inside the bounding box of $G$ (expanded on each side by $15\%$ of its extent plus $0.02\,s$) that lie farther than $0.02\,s$ from ground-truth background points within that box, isolating geometry added beyond the background. Ground-truth masks are used only during evaluation, as with the 2D metrics.

\item \textbf{Evaluated subset ($42$ of $55$ SE3D-Wide objects).} Nine objects (\texttt{00006489}, \texttt{00007803}, \texttt{00010566}, \texttt{00012080}, \texttt{00012124}, \texttt{00012396}, \texttt{00012448}, \texttt{00013765}, \texttt{00013789}) contain target views excluded from evaluation because camera elevation differs from the reference by $>20^\circ$ or $>30\%$ of the object is occluded; this filtering rule was fixed prior to running baselines with enlarged boxes and prior to any 3D reconstruction, so nine-view reconstructions are unavailable for single-view baselines run only on evaluated views. Four additional objects are excluded to evaluate all $15$ methods on a common subset: VGGT-1B fails on the ground-truth views of \texttt{00012132} (precluding scoring for any method), Omni-3DEdit fails scene alignment on \texttt{00012138}, and \texttt{00002524} and \texttt{00005568} lack complete baseline outputs. Evaluating across all $44$ objects where valid reconstructions exist yields similar margins, with ReFOCUS achieving an $\text{F@}5\%$ of $0.623$ and a Chamfer distance of $0.053$, compared to $0.410$ and $0.090$ for the best baselines.

\item \textbf{Handling of object omissions.} When fewer than $20$ reconstructed points remain inside the object box beyond the background, the method is treated as having omitted the object: $\text{F@}5\%$ is set to $0$, and the Chamfer distance is undefined and excluded from that method's mean Chamfer distance. This rule filters only failure cases; across the $42$ evaluated objects, it excludes zero objects for ReFOCUS and up to seven objects for a baseline (Insert Anything), which can only favor the baselines in mean Chamfer distance.
\end{itemize}

\section{Additional Quantitative Results}
\label{sec:apx_quant}

\subsection{Full Metrics on SE3D-Near and SE3D-Wide}
\label{sec:apx_quant_se3d}
Table~\ref{tab:main_results} reports five of the ten metrics on SE3D-Near and six on SE3D-Wide ($\ge 30^\circ$). Table~\ref{tab:apx_near9} gives all nine non-Geo metrics on SE3D-Near and Table~\ref{tab:apx_wide9} gives them on all $475$ views of SE3D-Wide; Table~\ref{tab:apx_bins4} gives the four remaining metrics in every angular bin.

\begin{table}[t]
\centering
\caption{\textbf{All nine metrics on SE3D-Near (690 views).}
Pres., SC, PQ, IoU, and LPIPS repeat Table~\ref{tab:main_results},
including its best/second-best marks.}
\label{tab:apx_near9}
\vspace{-3pt}
\small
\setlength{\tabcolsep}{5pt}
\renewcommand{\arraystretch}{1.12}
\fitbox{%
\begin{tabular}{@{}l*{9}{c}@{}}
\toprule
Method
& Pres.$\uparrow$
& SC$\uparrow$
& PQ$\uparrow$
& DINO$\uparrow$
& CLIP$\uparrow$
& IoU$\uparrow$
& PSNR$\uparrow$
& SSIM$\uparrow$
& LPIPS$\downarrow$ \\
\midrule

\rowcolor{gray!15}
\multicolumn{10}{@{}l}{\textbf{(a) Single-view insertion and editing}} \\
AnyDoor~\cite{chen2024anydoor} \venue{CVPR'24}
& 96.8 & .852 & .728 & .560 & .870 & .192 & 14.25 & .575 & .446 \\
OmniPaint~\cite{yu2025omnipaint} \venue{ICCV'25}
& 95.7 & .834 & .732 & .550 & .864 & .249 & 14.06 & .604 & .424 \\
Insert Anything~\cite{song2026insert} \venue{AAAI'26}
& \textbf{97.5} & \underline{.931} & .839 & .659 & .883 & .195 & 15.82 & .605 & .404 \\
DIRECT~\cite{gong2026direct} \venue{ICML'26}
& 81.9 & .699 & .599 & .634 & .896 & .421 & 15.61 & .601 & .403 \\
D2R~\cite{jo2026depth} \venue{arXiv'26}
& 88.6 & .773 & .745 & .608 & .881 & .236 & 14.67 & .559 & .433 \\
FLUX.3-Klein~\cite{bfl2026flux3klein} \venue{Released 2026-10}
& 60.7 & .567 & .524 & .395 & .843 & .062 & 14.30 & .607 & .476 \\
Qwen-Image-2.1-Turbo~\cite{qwen2026image21turbo} \venue{Released 2026-10}
& 95.7 & .929 & \underline{.896} & .690 & .899 & .218 & 15.52 & .600 & .407 \\

\midrule
\rowcolor{gray!15}
\multicolumn{10}{@{}l}{\textbf{(b) Multi-view and video}} \\
MVInpainter~\cite{cao2024mvinpainter} \venue{NeurIPS'24}
& 91.6 & .723 & .630 & .592 & .890 & .525 & 21.07 & .731 & .246 \\
VACE~\cite{jiang2025vace} \venue{ICCV'25}
& 90.6 & .808 & .743 & .679 & .904 & .423 & 18.76 & .688 & .281 \\
Fillerbuster~\cite{weber2025fillerbuster} \venue{3DV'26}
& 87.0 & .694 & .593 & .613 & .900 & .511 & 20.05 & .728 & .262 \\
Omni-3DEdit~\cite{liyi2026omni} \venue{CVPR'26}
& 81.0 & .686 & .589 & .620 & .893 & .295 & 19.31 & .708 & .278 \\

\midrule
\rowcolor{gray!15}
\multicolumn{10}{@{}l}{\textbf{(c) 3D-based}} \\
TRELLIS~\cite{xiang2025structured} \venue{CVPR'25}
& 79.0 & .537 & .479 & .541 & .872 & .464 & 15.23 & .617 & .431 \\
Gen. Obj. Insertion~\cite{zhong2025generative} \venue{VisInf'25}
& 82.5 & .680 & .592 & .610 & .894 & .449 & 19.55 & .709 & .282 \\
InstaInpaint~\cite{you2026instainpaint} \venue{NeurIPS'25}
& 93.9 & .899 & .831 & \underline{.843} & \underline{.944} & \underline{.555} & \textbf{23.62} & \textbf{.800} & \underline{.173} \\

\midrule
\rowcolor{ForestGreen!12}
\textbf{ReFOCUS (Ours)}
& \underline{97.2}
& \textbf{.959}
& \textbf{.920}
& \textbf{.892}
& \textbf{.957}
& \textbf{.610}
& \underline{23.32}
& \underline{.785}
& \textbf{.163} \\
\bottomrule
\end{tabular}%
}
\end{table}

\begin{table}[t]
\centering
\caption{\textbf{All nine metrics on all 475 views of SE3D-Wide.}
The rows of Omni-3DEdit and ReFOCUS repeat the upper block of
Table~\ref{tab:ablation}.}
\label{tab:apx_wide9}
\vspace{-3pt}
\small
\setlength{\tabcolsep}{5pt}
\renewcommand{\arraystretch}{1.12}
\fitbox{%
\begin{tabular}{@{}l*{9}{c}@{}}
\toprule
Method
& Pres.$\uparrow$
& SC$\uparrow$
& PQ$\uparrow$
& DINO$\uparrow$
& CLIP$\uparrow$
& IoU$\uparrow$
& PSNR$\uparrow$
& SSIM$\uparrow$
& LPIPS$\downarrow$ \\
\midrule

\rowcolor{gray!15}
\multicolumn{10}{@{}l}{\textbf{(a) Single-view insertion and editing}} \\
AnyDoor~\cite{chen2024anydoor} \venue{CVPR'24}
& 94.3 & .777 & .683 & .517 & .840 & .140 & 13.08 & .502 & .465 \\
OmniPaint~\cite{yu2025omnipaint} \venue{ICCV'25}
& \textbf{96.8} & .847 & .752 & .537 & .853 & .200 & 13.42 & .532 & .438 \\
Insert Anything~\cite{song2026insert} \venue{AAAI'26}
& \underline{95.4} & .842 & .775 & .602 & .863 & .148 & 14.40 & .514 & .436 \\
DIRECT~\cite{gong2026direct} \venue{ICML'26}
& 82.7 & .746 & .647 & .617 & .876 & .318 & 14.24 & .530 & .415 \\
D2R~\cite{jo2026depth} \venue{arXiv'26}
& 84.0 & .636 & .649 & .582 & .861 & .180 & 13.28 & .473 & .460 \\
FLUX.3-Klein~\cite{bfl2026flux3klein} \venue{Released 2026-10}
& 68.4 & .640 & .603 & .394 & .839 & .070 & 13.51 & .520 & .471 \\
Qwen-Image-2.1-Turbo~\cite{qwen2026image21turbo} \venue{Released 2026-10}
& 91.2 & \underline{.895} & \underline{.838} & .651 & .877 & .176 & 13.87 & .514 & .427 \\

\midrule
\rowcolor{gray!15}
\multicolumn{10}{@{}l}{\textbf{(b) Multi-view and video}} \\
MVInpainter~\cite{cao2024mvinpainter} \venue{NeurIPS'24}
& 90.7 & .693 & .589 & .560 & .868 & \underline{.380} & 16.83 & .612 & .323 \\
VACE~\cite{jiang2025vace} \venue{ICCV'25}
& 91.4 & .733 & .671 & .609 & .878 & .288 & 15.83 & .583 & .350 \\
Fillerbuster~\cite{weber2025fillerbuster} \venue{3DV'26}
& 78.1 & .597 & .498 & .601 & .874 & .362 & 16.63 & .613 & .340 \\
Omni-3DEdit~\cite{liyi2026omni} \venue{CVPR'26}
& 79.8 & .666 & .566 & .604 & .882 & .238 & 16.34 & .605 & .333 \\

\midrule
\rowcolor{gray!15}
\multicolumn{10}{@{}l}{\textbf{(c) 3D-based}} \\
TRELLIS~\cite{xiang2025structured} \venue{CVPR'25}
& 82.3 & .560 & .483 & .535 & .848 & .350 & 13.84 & .522 & .451 \\
Gen. Obj. Insertion~\cite{zhong2025generative} \venue{VisInf'25}
& 72.8 & .546 & .464 & .505 & .853 & .303 & 15.76 & .599 & .366 \\
InstaInpaint~\cite{you2026instainpaint} \venue{NeurIPS'25}
& 72.6 & .660 & .574 & \underline{.693} & \underline{.891}
& .355 & \underline{18.24} & \underline{.667} & \underline{.294} \\

\midrule
\rowcolor{ForestGreen!12}
\textbf{ReFOCUS (Ours)}
& \textbf{96.8}
& \textbf{.918}
& \textbf{.864}
& \textbf{.838}
& \textbf{.937}
& \textbf{.533}
& \textbf{18.76}
& \textbf{.671}
& \textbf{.230} \\
\bottomrule
\end{tabular}%
}
\end{table}

\begin{table}[t]
\centering
\caption{\textbf{DINO, CLIP, PSNR, and SSIM in the angular bins of SE3D-Wide.}
The other metrics of each bin are in Table~\ref{tab:main_results}.
Best/second-best results are bold/underlined, including ties.
PSNR and SSIM are computed inside the ground-truth object mask
(Appendix~\ref{sec:apx_metrics}).}
\label{tab:apx_bins4}
\vspace{-3pt}
\small
\setlength{\tabcolsep}{2.5pt}
\renewcommand{\arraystretch}{1.12}
\fitbox{%
\begin{tabular}{@{}l*{16}{c}@{}}
\toprule
& \multicolumn{4}{c}{$0$--$30^\circ$ ($n=322$)}
& \multicolumn{4}{c}{$30$--$60^\circ$ ($n=81$)}
& \multicolumn{4}{c}{$60$--$90^\circ$ ($n=27$)}
& \multicolumn{4}{c}{$\geq90^\circ$ ($n=45$)} \\
\cmidrule(lr){2-5}
\cmidrule(lr){6-9}
\cmidrule(lr){10-13}
\cmidrule(l){14-17}
Method
& DINO$\uparrow$ & CLIP$\uparrow$ & PSNR$\uparrow$ & SSIM$\uparrow$
& DINO$\uparrow$ & CLIP$\uparrow$ & PSNR$\uparrow$ & SSIM$\uparrow$
& DINO$\uparrow$ & CLIP$\uparrow$ & PSNR$\uparrow$ & SSIM$\uparrow$
& DINO$\uparrow$ & CLIP$\uparrow$ & PSNR$\uparrow$ & SSIM$\uparrow$ \\
\midrule

\rowcolor{gray!15}
\multicolumn{17}{@{}l}{\textbf{(a) Single-view insertion and editing}} \\
AnyDoor~\cite{chen2024anydoor} \venue{CVPR'24}
& .484 & .839 & 13.56 & .518 & .531 & .848 & 12.92 & .502
& .551 & .830 & 11.50 & .460 & .705 & .836 & 10.80 & .414 \\
OmniPaint~\cite{yu2025omnipaint} \venue{ICCV'25}
& .516 & .855 & 13.94 & .551 & .510 & .855 & 12.80 & .522
& .593 & .837 & 12.16 & .485 & .697 & .842 & 11.55 & .446 \\
Insert Anything~\cite{song2026insert} \venue{AAAI'26}
& .580 & .866 & 15.10 & .538 & .584 & .870 & 13.99 & .497
& .681 & .848 & 12.36 & .459 & .744 & .845 & 11.36 & .409 \\
DIRECT~\cite{gong2026direct} \venue{ICML'26}
& .637 & .891 & 15.04 & .549 & .549 & .866 & 13.91 & .529
& .500 & .809 & 11.39 & .480 & .664 & .828 & 10.81 & .427 \\
D2R~\cite{jo2026depth} \venue{arXiv'26}
& .561 & .864 & 13.89 & .492 & .563 & .868 & 12.89 & .454
& .679 & .853 & 11.56 & .431 & .709 & .834 & 10.63 & .400 \\
FLUX.3-Klein~\cite{bfl2026flux3klein} \venue{Released 2026-10}
& .345 & .837 & 14.13 & .551 & .393 & .846 & 13.37 & .516
& .572 & .840 & 11.64 & .429 & .638 & .841 & 10.46 & .361 \\
Qwen-Image-2.1-Turbo~\cite{qwen2026image21turbo} \venue{Released 2026-10}
& .640 & .882 & 14.64 & .539 & \underline{.622} & \underline{.878} & 13.21 & .501
& \textbf{.703} & .861 & 12.26 & .464 & \underline{.753} & .843 & 10.46 & .392 \\

\midrule
\rowcolor{gray!15}
\multicolumn{17}{@{}l}{\textbf{(b) Multi-view and video}} \\
MVInpainter~\cite{cao2024mvinpainter} \venue{NeurIPS'24}
& .565 & .877 & 18.48 & .662 & .501 & .863 & 15.20 & .574
& .538 & .848 & 12.05 & .459 & .646 & .831 & 10.87 & .411 \\
VACE~\cite{jiang2025vace} \venue{ICCV'25}
& .610 & .887 & 16.99 & .619 & .553 & .873 & 14.59 & .560
& .583 & .844 & 11.35 & .434 & .720 & .848 & \underline{12.49} & .458 \\
Fillerbuster~\cite{weber2025fillerbuster} \venue{3DV'26}
& .630 & .888 & 18.36 & .664 & .516 & .866 & 14.75 & .557
& .507 & .820 & 12.01 & .495 & .602 & .812 & 10.44 & .418 \\
Omni-3DEdit~\cite{liyi2026omni} \venue{CVPR'26}
& .619 & .889 & 17.67 & .641 & .493 & .871 & 14.55 & .566
& .593 & \underline{.865} & \underline{13.27} & \underline{.521}
& .701 & \underline{.866} & 11.87 & \underline{.462} \\

\midrule
\rowcolor{gray!15}
\multicolumn{17}{@{}l}{\textbf{(c) 3D-based}} \\
TRELLIS~\cite{xiang2025structured} \venue{CVPR'25}
& .527 & .854 & 14.39 & .539 & .495 & .849 & 13.48 & .510
& .515 & .811 & 12.18 & .499 & .672 & .826 & 11.54 & .442 \\
Gen. Obj. Insertion~\cite{zhong2025generative} \venue{VisInf'25}
& .510 & .864 & 17.21 & .638 & .424 & .836 & 14.11 & .555
& .497 & .824 & 11.99 & .520 & .613 & .823 & 10.67 & .454 \\
InstaInpaint~\cite{you2026instainpaint} \venue{NeurIPS'25}
& \underline{.754} & \underline{.915} & \textbf{20.51} & \textbf{.726}
& .556 & .859 & \underline{15.53} & \underline{.604}
& .514 & .822 & 11.57 & .499
& .615 & .817 & 10.90 & .453 \\

\midrule
\rowcolor{ForestGreen!12}
\textbf{ReFOCUS (Ours)}
& \textbf{.871} & \textbf{.948} & \underline{20.26} & \underline{.708}
& \textbf{.772} & \textbf{.924} & \textbf{16.74} & \textbf{.624}
& \underline{.699} & \textbf{.897} & \textbf{14.39} & \textbf{.574}
& \textbf{.803} & \textbf{.909} & \textbf{14.22} & \textbf{.548} \\
\bottomrule
\end{tabular}%
}
\end{table}

\subsection{Real-Capture Results with All Ten Metrics}
\label{sec:apx_quant_real}
Table~\ref{tab:realcap_full} extends Table~\ref{tab:realcap} with DINO, CLIP, PSNR, and SSIM (completing all ten evaluation metrics together with Geo in Table~\ref{tab:realcap}). ReFOCUS ranks first in the six metrics that do not rely on the VLM evaluator and ties for the highest presence rate; it does not lead in SC and PQ.

\begin{table}[t]
\centering
\caption{\textbf{Real-capture results on 17 target views, full image-space metrics (completing all ten metrics with Table~\ref{tab:realcap}).}
Extended version of Table~\ref{tab:realcap}.
Angles span $10.1^\circ$--$155.0^\circ$ (median $55.0^\circ$).
Metrics follow Sec.~\ref{sec:metrics};
best/second-best results are \textbf{bold}/\underline{underlined},
including ties.}
\label{tab:realcap_full}
\vspace{-3pt}
\small
\setlength{\tabcolsep}{5pt}
\renewcommand{\arraystretch}{1.12}
\fitbox{%
\begin{tabular}{@{}l*{9}{c}@{}}
\toprule
Method
& Pres.$\uparrow$
& SC$\uparrow$
& PQ$\uparrow$
& DINO$\uparrow$
& CLIP$\uparrow$
& IoU$\uparrow$
& PSNR$\uparrow$
& SSIM$\uparrow$
& LPIPS$\downarrow$ \\
\midrule

\rowcolor{gray!15}
\multicolumn{10}{@{}l}{\textbf{(a) Single-view insertion and editing}} \\
AnyDoor~\cite{chen2024anydoor} \venue{CVPR'24}
& \textbf{100.0} & .776 & .618 & .552 & .865 & .114 & 10.58 & .402 & .580 \\
OmniPaint~\cite{yu2025omnipaint} \venue{ICCV'25}
& 76.5 & .653 & .612 & .498 & .815 & .132 & 9.51 & .367 & .681 \\
Insert Anything~\cite{song2026insert} \venue{AAAI'26}
& 88.2 & .865 & .829 & .586 & .836 & .129 & 10.86 & .414 & .631 \\
DIRECT~\cite{gong2026direct} \venue{ICML'26}
& \textbf{100.0} & .947 & .882 & .603 & .888 & \underline{.427} & 12.00 & .385 & .581 \\
D2R~\cite{jo2026depth} \venue{arXiv'26}
& \textbf{100.0} & \underline{.959} & \underline{.894} & .630 & .867 & .152 & 11.64 & .449 & .562 \\
FLUX.3-Klein~\cite{bfl2026flux3klein} \venue{Released 2026-10}
& 88.2 & .853 & .853 & .566 & .858 & .220 & 11.10 & .455 & .583 \\
Qwen-Image-2.1-Turbo~\cite{qwen2026image21turbo} \venue{Released 2026-10}
& \textbf{100.0} & \textbf{1.000} & \textbf{.941} & \underline{.666}
& .884 & .248 & 10.83 & .435 & .561 \\

\midrule
\rowcolor{gray!15}
\multicolumn{10}{@{}l}{\textbf{(b) Multi-view and video}} \\
MVInpainter~\cite{cao2024mvinpainter} \venue{NeurIPS'24}
& 70.6 & .629 & .535 & .471 & .840 & .150 & 11.72 & .423 & .590 \\
VACE~\cite{jiang2025vace} \venue{ICCV'25}
& 88.2 & .776 & .706 & .561 & .874 & .134 & 12.62 & .391 & .574 \\
Fillerbuster~\cite{weber2025fillerbuster} \venue{3DV'26}
& 82.4 & .700 & .594 & .463 & .855 & .200 & 11.50 & .431 & .552 \\
Omni-3DEdit~\cite{liyi2026omni} \venue{CVPR'26}
& 82.4 & .741 & .635 & .636 & \underline{.899}
& .123 & 13.39 & .507 & \underline{.433} \\

\midrule
\rowcolor{gray!15}
\multicolumn{10}{@{}l}{\textbf{(c) 3D-based}} \\
TRELLIS~\cite{xiang2025structured} \venue{CVPR'25}
& \underline{94.1} & .682 & .559 & .524 & .835 & .327 & 11.78 & .399 & .643 \\
Gen. Obj. Insertion~\cite{zhong2025generative} \venue{VisInf'25}
& 82.4 & .724 & .571 & .374 & .808 & .129 & 11.51 & .419 & .652 \\
InstaInpaint~\cite{you2026instainpaint} \venue{NeurIPS'25}
& 41.2 & .388 & .282 & .449 & .817 & .130
& \underline{13.57} & \underline{.508} & .572 \\

\midrule
\rowcolor{ForestGreen!12}
\textbf{ReFOCUS (Ours)}
& \textbf{100.0}
& .894
& .829
& \textbf{.715}
& \textbf{.905}
& \textbf{.546}
& \textbf{14.09}
& \textbf{.514}
& \textbf{.419} \\
\bottomrule
\end{tabular}%
}
\end{table}

\subsection{Ablation with All Ten Metrics}
\label{sec:apx_quant_abl}
Table~\ref{tab:ablation_full} extends Table~\ref{tab:ablation}. PSNR and SSIM are slightly higher for Balanced LoRA without the second pass ($19.05$ and $0.677$, versus $18.76$ and $0.671$ with reframing). One possible explanation is the perception--distortion trade-off: sharper high-frequency detail can incur a higher pixel-wise error than a smoother prediction. The other eight metrics (Pres., SC, PQ, Geo, DINO, CLIP, Mask IoU, and LPIPS) improve with reframing.

\begin{table}[t]
\centering
\caption{\textbf{Ablation study, all ten metrics.}
Extended version of Table~\ref{tab:ablation}.
Top: all 475 SE3D-Wide views. Bottom: crop vs.\ rotation
with the same 3D window on the 45 views at angles of at least
$90^\circ$. Best/second-best values are
\textbf{bold}/\underline{underlined} within each block, including ties.}
\label{tab:ablation_full}
\vspace{-3pt}
\small
\setlength{\tabcolsep}{5pt}
\renewcommand{\arraystretch}{1.12}
\fitbox{%
\begin{tabular}{@{}l*{10}{c}@{}}
\toprule
Method
& Pres.$\uparrow$
& SC$\uparrow$
& PQ$\uparrow$
& Geo$\uparrow$
& DINO$\uparrow$
& CLIP$\uparrow$
& IoU$\uparrow$
& PSNR$\uparrow$
& SSIM$\uparrow$
& LPIPS$\downarrow$ \\
\midrule

\rowcolor{gray!15}
\multicolumn{11}{@{}l}{\textbf{(a) Training and reframing ($n=475$)}} \\
Omni-3DEdit~\cite{liyi2026omni}
& 79.8 & .666 & .566 & .657 & .604 & .882 & .238 & 16.34 & .605 & .333 \\
+ LoRA (Standard Loss, 3k)
& 88.2 & .740 & .627 & .764 & .637 & .891 & .445 & 18.11 & .650 & .286 \\
+ Balanced LoRA (3k)
& \textbf{97.1} & \underline{.839} & .715 & .860 & .686 & .901 & .458 & 18.39 & .654 & .271 \\
+ Balanced LoRA (7.5k)
& 96.0 & .827 & .706 & \underline{.864} & .704 & .905
& \underline{.463} & \textbf{19.05} & \textbf{.677} & \underline{.257} \\
\quad + 2D Crop Zoom
& 90.1 & \underline{.839} & \underline{.776} & .738
& \underline{.770} & \underline{.913} & .451 & 16.80 & .607 & .300 \\

\rowcolor{ForestGreen!12}
\textbf{\quad + Geometry-aligned reframing (Ours)}
& \underline{96.8}
& \textbf{.918}
& \textbf{.864}
& \textbf{.888}
& \textbf{.838}
& \textbf{.937}
& \textbf{.533}
& \underline{18.76}
& \underline{.671}
& \textbf{.230} \\

\midrule
\rowcolor{gray!15}
\multicolumn{11}{@{}l}{\textbf{(b) 3D-window variant ($\geq90^\circ$, $n=45$)}} \\
Crop, $K'=AK$
& \underline{97.8}
& \underline{.818}
& \underline{.756}
& \underline{.792}
& \textbf{.805}
& \underline{.902}
& \underline{.343}
& \underline{13.84}
& \underline{.531}
& \underline{.309} \\

\rowcolor{ForestGreen!12}
\textbf{Rotation (Ours)}
& \textbf{100.0}
& \textbf{.836}
& \textbf{.791}
& \textbf{.796}
& \underline{.803}
& \textbf{.909}
& \textbf{.389}
& \textbf{14.22}
& \textbf{.548}
& \textbf{.294} \\
\bottomrule
\end{tabular}%
}
\end{table}

\clearpage

\subsection{Sensitivity to the VLM Evaluator}
\label{sec:apx_quant_vlm}
Qwen3-VL-32B is used both to filter the training data and to evaluate the outputs. To test whether the conclusions depend on this evaluator, the same outputs are scored again with InternVL3.5-38B~\cite{wang2025internvl3} and Gemma-3-27B~\cite{team2025gemma} (Table~\ref{tab:apx_vlm}). Under InternVL3.5-38B, Qwen-Image-2.1-Turbo ranks first and ReFOCUS second in SC and PQ; under Gemma-3-27B, ReFOCUS ranks first in both. Gemma-3-27B reports presence for $36.8\%$ of the object-free control inputs, so its presence rates are less discriminative than those of the other two evaluators.

\begin{table}[t]
\centering
\caption{\textbf{VLM-based metrics under three evaluators}
on SE3D-Wide (475 views) for all 15 methods.
All evaluators receive the same prompt and crops;
Qwen3-VL-32B gives the numbers of
Table~\ref{tab:main_results}.
The method ranking agrees across evaluators
(Spearman 0.79--0.95 for every metric and evaluator pair).
Best/second-best results are
\textbf{bold}/\underline{underlined}.
GT and the object-free input are controls.}
\label{tab:apx_vlm}
\vspace{-3pt}
\small
\setlength{\tabcolsep}{2.5pt}
\renewcommand{\arraystretch}{1.12}
\fitbox{%
\begin{tabular}{@{}l*{9}{c}@{}}
\toprule
& \multicolumn{3}{c}{Qwen3-VL-32B}
& \multicolumn{3}{c}{InternVL3.5-38B}
& \multicolumn{3}{c}{Gemma-3-27B} \\
\cmidrule(lr){2-4}
\cmidrule(lr){5-7}
\cmidrule(lr){8-10}
Method
& Pres. & SC & PQ
& Pres. & SC & PQ
& Pres. & SC & PQ \\
\midrule

\rowcolor{gray!15}
\multicolumn{10}{@{}l}{\textbf{(a) Single-view insertion and editing}} \\
AnyDoor~\cite{chen2024anydoor}
& 94.3 & .777 & .683 & \underline{96.8} & .922 & .947
& 99.4 & .925 & .783 \\
OmniPaint~\cite{yu2025omnipaint}
& \textbf{96.8} & .847 & .752 & 95.4 & .917 & .940
& \underline{99.6} & .950 & .811 \\
Insert Anything~\cite{song2026insert}
& \underline{95.4} & .842 & .775 & 95.6 & .932 & .940
& 99.4 & .946 & .814 \\
DIRECT~\cite{gong2026direct}
& 82.7 & .746 & .647 & 84.2 & .834 & .824
& 88.0 & .838 & .688 \\
D2R~\cite{jo2026depth}
& 84.0 & .636 & .649 & 85.1 & .719 & .762
& 94.3 & .799 & .765 \\
FLUX.3-Klein~\cite{bfl2026flux3klein}
& 68.4 & .640 & .603 & 63.9 & .624 & .627
& 88.2 & .832 & .727 \\
Qwen-Image-2.1-Turbo~\cite{qwen2026image21turbo}
& 91.2 & \underline{.895} & \underline{.838}
& \textbf{97.9} & \textbf{.974} & \textbf{.973}
& \textbf{100.0} & \underline{.986} & \underline{.839} \\

\midrule
\rowcolor{gray!15}
\multicolumn{10}{@{}l}{\textbf{(b) Multi-view and video}} \\
MVInpainter~\cite{cao2024mvinpainter}
& 90.7 & .693 & .589 & 92.4 & .907 & .906
& 97.1 & .889 & .737 \\
VACE~\cite{jiang2025vace}
& 91.4 & .733 & .671 & 86.7 & .836 & .849
& 95.4 & .879 & .767 \\
Fillerbuster~\cite{weber2025fillerbuster}
& 78.1 & .597 & .498 & 77.7 & .773 & .773
& 89.7 & .819 & .671 \\
Omni-3DEdit~\cite{liyi2026omni}
& 79.8 & .666 & .566 & 79.4 & .783 & .785
& 95.2 & .897 & .759 \\

\midrule
\rowcolor{gray!15}
\multicolumn{10}{@{}l}{\textbf{(c) 3D-based}} \\
TRELLIS~\cite{xiang2025structured}
& 82.3 & .560 & .483 & 81.9 & .778 & .766
& 86.9 & .768 & .624 \\
Gen.\ Obj.\ Insertion~\cite{zhong2025generative}
& 72.8 & .546 & .464 & 76.4 & .716 & .715
& 87.4 & .791 & .653 \\
InstaInpaint~\cite{you2026instainpaint}
& 72.6 & .660 & .574 & 74.9 & .745 & .740
& 84.0 & .805 & .682 \\

\midrule
\rowcolor{ForestGreen!12}
\textbf{ReFOCUS (Ours)}
& \textbf{96.8} & \textbf{.918} & \textbf{.864}
& 96.2 & \underline{.962} & \underline{.962}
& \textbf{100.0} & \textbf{.987} & \textbf{.878} \\

\midrule
\rowcolor{gray!15}
\multicolumn{10}{@{}l}{\textbf{(d) Controls}} \\
{\color{gray}GT (control)}
& {\color{gray}97.3} & {\color{gray}.960} & {\color{gray}.939}
& {\color{gray}96.0} & {\color{gray}.960} & {\color{gray}.960}
& {\color{gray}100.0} & {\color{gray}.994} & {\color{gray}.904} \\
{\color{gray}Object-free input (control)}
& {\color{gray}1.7} & {\color{gray}.017} & {\color{gray}.017}
& {\color{gray}0.2} & {\color{gray}.002} & {\color{gray}.002}
& {\color{gray}36.8} & {\color{gray}.372} & {\color{gray}.351} \\
\bottomrule
\end{tabular}%
}
\end{table}

\subsection{3D Reconstruction: Per-Object Results}
\label{sec:apx_quant_recon}
\begin{figure}[t]
\centering
\begin{minipage}[c]{0.40\linewidth}
\includegraphics[width=\linewidth]{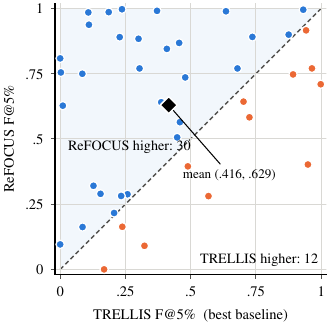}
\end{minipage}\hfill
\begin{minipage}[c]{0.55\linewidth}
\caption{\textbf{Per-object $\text{F@}5\%$ on the $42$ SE3D-Wide objects.} Each point represents one object ($x$: TRELLIS, the best baseline in Table~\ref{tab:3d_reconstruction}; $y$: ReFOCUS). Blue points indicate objects where ReFOCUS outperforms TRELLIS ($30$ objects, above the dashed line $y{=}x$), orange points indicate where TRELLIS is higher ($12$ objects), and the diamond marks the mean.}
\label{fig:apx_recon_scatter}
\end{minipage}
\end{figure}

Table~\ref{tab:3d_reconstruction} averages over $42$ objects from SE3D-Wide. Fig.~\ref{fig:apx_recon_scatter} plots the per-object $\text{F@}5\%$ of ReFOCUS against the best baseline, TRELLIS; ReFOCUS outperforms TRELLIS on $30$ of the $42$ objects.

As detailed in Appendix~\ref{sec:apx_recon}, four additional objects are excluded from the main average to evaluate all $15$ methods on a common subset: one where VGGT-1B fails on the ground-truth views themselves (\texttt{00012132}, precluding scoring for any method), one where the Omni-3DEdit reconstruction fails scene alignment (\texttt{00012138}), and two lacking complete baseline outputs (\texttt{00002524} and \texttt{00005568}). Including the latter three objects (counting the failed Omni-3DEdit reconstruction as $0$) yields a mean $\text{F@}5\%$ of $0.610$ for ReFOCUS, which keeps it first, ahead of MVInpainter ($0.403$) and TRELLIS ($0.401$).

\subsection{Attention Analysis on the Full Test Set}
\label{sec:apx_quant_attn}
\begin{figure}[t]
\centering
\includegraphics[width=\textwidth]{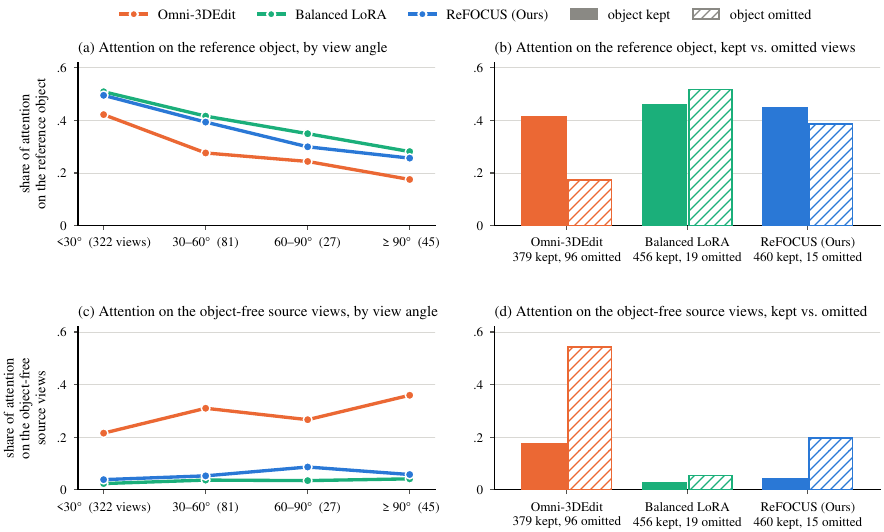}
\caption{\textbf{Attention of generated object tokens on SE3D-Wide ($475$ views; same layer and step as Fig.~\ref{fig:attention}).} \textbf{(a, b)} Share of attention allocated to the edited reference object by viewing angle relative to the reference (a) and for views where each method preserves (solid) or omits (hatched) the object (b). \textbf{(c, d)} Corresponding attention shares allocated to the object-free source views by viewing angle (c) and for preserved vs.\ omitted views (d). View counts are indicated below each angular bin and method label. Balanced LoRA denotes the balanced-loss LoRA at $7.5\text{k}$ steps (ReFOCUS without reframing).}
\label{fig:apx_attn}
\end{figure}

While Fig.~\ref{fig:attention} illustrates a single qualitative scene, Fig.~\ref{fig:apx_attn} reports the same cross-view attention measurement aggregated across all $475$ target views of SE3D-Wide, broken down by viewing angle relative to the reference and by whether the inserted object is preserved or omitted.

\begin{itemize}
\item \textbf{Attention probe and token grouping.} Using the same probe setup as Fig.~\ref{fig:attention}, we extract multi-view self-attention weights from the same representative layer and denoising step (and verify consistency across all $7$ multi-view attention layers and steps $4, 10, 20,$ and $35$). Attention weights are averaged across attention heads and query tokens inside the target ground-truth object mask, and partitioned by key token group into the edited reference object, the object-free source views, and the remaining target-view tokens. We re-run the generations behind Table~\ref{tab:ablation} with the probe enabled using identical inputs, checkpoints, and random seed; the resulting images match the reported outputs up to GPU non-determinism (median absolute pixel difference $<1/255$). A view is classified as omitted when its VLM presence score falls below $5$ (matching the Pres.\ criterion in Table~\ref{tab:ablation}). For ReFOCUS, attention is recorded in whichever pass produces the final output ($450$ of $475$ views in the object-centered pass and $25$ in the global pass).

\item \textbf{Comparison across methods and layer--step robustness.} As shown in Fig.~\ref{fig:apx_attn}(a, c), Omni-3DEdit's attention share on the reference object drops from $0.42$ below $30^\circ$ to $0.18$ at $\ge 90^\circ$, while its attention to the object-free source views rises from $0.22$ to $0.36$. Across its $96$ omitted views (Fig.~\ref{fig:apx_attn}(b, d)), Omni-3DEdit allocates only $0.17$ to the reference object and $0.54$ to the object-free sources, compared to $0.41$ and $0.17$ across its $379$ preserved views. By contrast, the balanced-loss LoRA ($7.5\text{k}$ steps) suppresses source-view attention to $\le 0.04$ in every angular bin (and ReFOCUS to $\le 0.09$), redirecting attention that leaves the reference at wide angles toward the generated target views instead. Beyond $90^\circ$, Balanced LoRA and ReFOCUS retain reference-object shares of $0.28$ and $0.26$, respectively, and rarely omit the object ($19$ and $15$ views out of $475$). Omitted views of Balanced LoRA show no shift toward the object-free sources ($0.05$), whereas those of ReFOCUS draw somewhat more from the sources ($0.20$) while still allocating $0.39$ to the reference object. An earlier $3\text{k}$-step checkpoint of Balanced LoRA exhibits the same trend ($0.50$ to $0.29$ on the reference object; $\le 0.09$ on sources). These patterns hold across layers and timesteps: across all $7$ hooked multi-view attention layers and at denoising steps $4, 10, 20,$ and $35$, both LoRA models assign higher attention to the reference object and lower attention to the object-free source views than Omni-3DEdit at both $<30^\circ$ and $\ge 90^\circ$ ($56$ of $56$ cases), and Omni-3DEdit's omitted views receive lower reference-object attention than its preserved views in all $28$ layer--step pairs.
\end{itemize}

\subsection{WederOOD: Out-of-Distribution Evaluation without Ground Truth}
\label{sec:apx_wederood}
WederOOD evaluates ReFOCUS in an out-of-distribution setting without ground-truth target views: neither its background scenes nor its inserted objects appear in the training data, and each reference image is constructed by compositing a real object photograph into a real scene. We evaluate on $56$ target views randomly sampled from the filtered pool (with $32$ shown in Figs.~\ref{fig:apx_wederood_qual} and~\ref{fig:apx_wederood_qual2}), as detailed in \emph{Evaluated views} below.

\paragraph{Background scenes.}
We use the object-free captures of the $16$ real-world scenes from Weder scenes~\cite{weder2023removing}, each providing a handheld video sequence captured after physically removing a real object, along with camera poses from COLMAP. Every frame is center-cropped to a square and resized to $560\times 560$, with camera intrinsics updated accordingly. All frames of the object-free sequence (roughly $150$ per scene) serve as candidate reference and target views.

\paragraph{Inserted objects and reference images.}
The inserted objects are drawn from the $36$ objects in NAVI~\cite{jampani2023navi}. Each scene is assigned three objects via deterministic round-robin sampling over the sorted object list so that every object is used at least once and never repeated within the same scene ($48$ samples total). Each object is placed at the physical support point beneath the object originally removed in Weder et al.\ (the bottom center of the dataset's 3D object box, with gravity along $-y$), ensuring a physically plausible resting location. Its 3D extent is defined by a cube standing on this support point, scaled so that its projection covers $1.5\%$ of the reference frame ($6$--$30$\,cm in physical size). Among frames where the support point lies at least $15\%$ inside the image border, we select as the reference view the frame that maximizes the widest object-centered viewing angle to the remaining usable frames. The reference image is constructed without any generative model: the first photograph of the object's first NAVI multi-view sequence is segmented using its NAVI mask and composited so that its bottom center aligns with the projected support point and its height matches the projected cube height (with width capped at $1.4\times$ the projected cube width), blended via a $1.5$-pixel feathered alpha matte that also serves as the reference mask.

\paragraph{Target views and evaluation box.}
For each sample, nine target views are selected from frames in which the support point lies in front of the camera and at least $8\%$ inside the image margin, sampled evenly across the reachable object-centered viewing angles relative to the reference (always including the widest angle). In every view, the 2D bounding box of the projected placement cube defines the evaluation box, which depends solely on scene geometry and is identical for every method.

\paragraph{Filtering.}
Two geometric filtering rules remove samples where evaluation would be uninformative: (i) four scenes whose target views span only $23^\circ$--$27^\circ$ are excluded, leaving $12$ scenes and $36$ samples ($324$ target views); and (ii) eight samples are excluded because the reference-only placement box supplied to box-conditioned baselines (Appendix~\ref{sec:apx_boxes}) misses the support point across $43$ of the $324$ target views, which would penalize box-conditioned baselines for our initial box estimation error rather than their own synthesis capability. Because ReFOCUS's reframing relies on the same reference-only estimate, this rule equally removes cases where our own geometric localization fails. The resulting filtered pool contains $28$ samples spanning $22$ distinct objects and $252$ target views across $0^\circ$--$87^\circ$.

\paragraph{Evaluated views.}
Table~\ref{tab:apx_wederood} reports quantitative results on $56$ target views randomly sampled from the filtered pool (with $32$ shown in Figs.~\ref{fig:apx_wederood_qual} and~\ref{fig:apx_wederood_qual2}). Specifically, we randomly sample $14$ distinct objects (one sample per distinct object) and randomly select four target views per sample across the angular range, without inspecting model outputs or conditioning on any method's predictions. This random subset comprises $56$ target views across $14$ distinct objects and $7$ scenes spanning $0^\circ$--$86^\circ$ ($30$ views below $30^\circ$, $16$ at $30^\circ$--$60^\circ$, and $10$ at $\ge 60^\circ$).

\paragraph{Overlap with training data.}
ReFOCUS is fine-tuned exclusively on uCO3D-SE3D++ (Sec.~\ref{sec:data}), which contains neither the Weder et al.\ scenes nor any NAVI object instances. At the level of object categories, several NAVI objects share general classes with uCO3D (e.g., water gun, can, paperweight, figurine, and generic toys), but zero object instances or scenes overlap. All baselines are evaluated using their publicly released checkpoints, whose training distributions are outside our control.

\paragraph{Metrics without ground truth.}
Pres., SC, and PQ use the VLM evaluator of Appendix~\ref{sec:apx_vlm} with two adaptations: the target crop is centered on the evaluation box enlarged by $2\times$ (at least $160$ pixels) rather than a ground-truth box, and the reference crop is centered on the composited reference mask. DINO and CLIP compare only the isolated objects: the reference object is extracted within its reference mask, while the generated object is segmented within the enlarged evaluation box as the largest connected component where the Gaussian-blurred output differs from the blurred object-free input by more than $\max(20, \text{97th percentile of the frame})$, merged with components touching its dilated box and hole-filled. Both regions are tightly cropped ($1.1\times$), composited onto a neutral gray background, and compared via cosine similarity of DINOv2 ViT-g/14 or CLIP ViT-L/14 features. $\mathrm{Size}$ measures scale consistency as the median across views of $|\log_2(r_j/r_{\mathrm{ref}})|$, where $r_j$ is the ratio of the generated object area to the evaluation-box area in view $j$ and $r_{\mathrm{ref}}$ is the corresponding ratio for the composited object in the reference view (so a value of $1$ indicates twice or half the expected projected area). Views with no detected object are excluded from $\mathrm{Size}$ and penalized in Pres. Background preservation is measured via LPIPS (AlexNet, $256$ pixels) across the full frame after replacing the evaluation crop in the output with the corresponding crop from the object-free input.

\paragraph{Geometric correctness without ground truth (Geo-NR).}
Whereas Geo (Appendix~\ref{sec:apx_vlm}) compares the generated output against a ground-truth target image, WederOOD has no ground truth. Geo-NR retains the same VLM judge, four geometric criteria, and execution settings as Geo, but replaces the ground-truth image with the full reference photograph. The judge must infer from scene landmarks visible across both views where the object should stand in the target view, how large it should appear from that camera, which side should face the camera under the viewpoint change, and how it should contact and be occluded by surrounding scene elements. Its inputs are (1) the full reference frame, (2) the object-free target crop, and (3) the generated output crop, with the target crops centered on the evaluation box enlarged by $3\times$ (at least $224$ pixels) and all three images resized to $512$ pixels. Geo-NR is computed as the mean of the position, scale, orientation, and contact/occlusion ratings divided by $10$ (assigning $0$ if no solid object is added). Because Geo-NR operates without target ground truth, its absolute scale differs from Geo and is not directly compared with Geo values.

\begin{itemize}
\item \textbf{Evaluation prompt.} The evaluation prompt, followed in the same message by the three images:
\begin{quote}\small
You are an expert judge of the 3D geometry of object insertion into photographs of a 3D scene. Judge ONLY geometry: where the inserted object is, how large it is, which way it is turned, and how it sits among the scene parts. Ignore colour, texture, sharpness and fine detail.\\
You get three images.\\
Image 1 (REFERENCE): a photo of the scene from another camera, with the object correctly placed. It shows on which surface and at which spot the object stands, how large it is relative to the scene, and which way it faces.\\
Image 2 (BEFORE): a crop of a different camera view of the same scene, before the insertion. The object's spot lies inside this crop.\\
Image 3 (RESULT): the same crop after a method inserted the object.\\
The camera of Images 2 and 3 differs from the camera of Image 1. The object must appear as the same physical object seen from this new camera: at the same physical spot in the scene, with the size implied by its distance to this camera, turned according to the change of viewpoint, resting on the same surface, and hidden by the scene parts that are in front of that spot. Use scene landmarks visible in both Image 1 and Image 2 (edges, furniture, floor or wall patterns) to locate the spot.\\[3pt]
Rate the newly added object in Image 3 from 0 to 10.\\
(a) POSITION: it occupies the spot implied by Image 1, on the same supporting surface. 0 = no object was added, or it is clearly somewhere else. 10 = the right spot.\\
(b) SCALE: its size relative to the scene matches the object in Image 1, seen from this camera. 0 = no object was added, or it is far too large or too small. 10 = the right size.\\
(c) ORIENTATION: it is turned as the object of Image 1 would look from this camera (the side facing this camera follows from the change of viewpoint). 0 = no object was added, or it is clearly turned wrongly (for example the same side faces the camera as in Image 1 although the camera moved around the object). 10 = the right pose.\\
(d) CONTACT\_OCCLUSION: it touches the supporting surface as in Image 1 (not floating, not sunk in), and it hides and is hidden by the scene parts as its spot implies. 0 = no object was added, or this is clearly wrong. 10 = right.\\
Only a newly added solid object counts; objects that were already in Image 2 do not. A blur, smear or faint ghost is not an added object (score 0). Score geometry even if the added object looks different from Image 1 (other colours, blurry, simplified): a different-looking object at the right spot, size and pose still gets high geometry scores, and a perfect-looking object at the wrong spot, size or pose gets low ones.\\[3pt]
Answer with JSON only: \texttt{\{"position": <0-10>, "scale": <0-10>, "orientation": <0-10>, "contact\_occlusion": <0-10>, "reasoning": "<one sentence>"\}}
\end{quote}

\item \textbf{Validation.} We validated Geo-NR on SE3D-Wide, where ground truth is available, across all $72$ target views at $\ge 60^\circ$ and all $15$ methods (1,080 outputs), using identical crops to Geo so that only the ground-truth target image is replaced by the reference photograph. Geo-NR correlates strongly with Geo at the per-output level (Pearson $r=0.897$, Spearman $\rho=0.904$) and preserves the ranking of the $15$ methods almost identically (Spearman $\rho=0.970$). Outputs receiving $\text{Geo}=0$ obtain a mean Geo-NR of $0.045$, versus $0.475$ for all other outputs.

\item \textbf{Execution.} Following the Geo protocol, each view is scored via a separate non-interactive call to Claude Opus 5.5 through the Claude Code CLI (\texttt{effort} set to high, no tools, no session persistence, and prompt caching disabled). All $840$ WederOOD calls ($56\text{ views}\times 15\text{ methods}$) and 1,080 validation calls returned valid JSON scores.
\end{itemize}

\paragraph{Results.}
Table~\ref{tab:apx_wederood} summarizes results across the $56$ randomly sampled evaluation views. On unseen real-world scenes and novel NAVI objects without ground-truth supervision, ReFOCUS achieves $100\%$ object presence (compared with $46.4\%$ for Omni-3DEdit), the lowest scale error ($\mathrm{Size}$ $0.16$), and the highest geometric correctness ($\text{Geo-NR}$ $0.644$, ahead of MVInpainter at $0.609$ and DIRECT at $0.584$). Insert Anything, D2R, and Qwen-Image-2.1-Turbo score higher than ReFOCUS in SC, PQ, and DINO (Qwen-Image-2.1-Turbo also in CLIP), and AnyDoor scores higher in DINO; all four show larger scale deviations ($\mathrm{Size}$ $2.62$--$2.90$). DINO and CLIP are computed on tightly cropped objects and are therefore insensitive to the scale of the inserted object.

\begin{table}[t]
\centering
\caption{\textbf{WederOOD}, $56$ randomly sampled target views ($32$ shown in
Figs.~\ref{fig:apx_wederood_qual} and~\ref{fig:apx_wederood_qual2}; $14$ NAVI objects in $7$ real Weder
scenes, $0^\circ$--$86^\circ$; no ground truth; Appendix~\ref{sec:apx_wederood}).
Pres., SC, PQ: VLM evaluator on crops around the evaluation box.
Geo-NR: geometric correctness judged against the reference photograph.
DINO, CLIP: object-only similarity to the reference object.
Size: median $|\log_2|$ of the drawn area relative to the expected area.
LPIPS: background change outside the object neighborhood.
Best/second-best results are bold/underlined, including ties.}
\label{tab:apx_wederood}
\vspace{-3pt}
\small
\setlength{\tabcolsep}{4.5pt}
\renewcommand{\arraystretch}{1.12}
\fitbox{%
\begin{tabular}{@{}l*{8}{c}@{}}
\toprule
Method
& Pres.$\uparrow$
& SC$\uparrow$
& PQ$\uparrow$
& Geo-NR$\uparrow$
& DINO$\uparrow$
& CLIP$\uparrow$
& Size$\downarrow$
& LPIPS$\downarrow$ \\
\midrule

\rowcolor{gray!15}
\multicolumn{9}{@{}l}{\textbf{(a) Single-view insertion and editing}} \\
AnyDoor~\cite{chen2024anydoor}
& \textbf{100.0} & .811 & .752 & .438 & .754 & .807 & 2.90 & .122 \\
OmniPaint~\cite{yu2025omnipaint}
& 83.9 & .630 & .666 & .460 & .526 & .752 & 2.50 & .072 \\
Insert Anything~\cite{song2026insert}
& \textbf{100.0} & \textbf{.991} & \underline{.904}
& .467 & .848 & .815 & 2.62 & .082 \\
DIRECT~\cite{gong2026direct}
& 92.9 & .868 & .730 & .584 & .677 & .840
& \underline{.24} & \textbf{.002} \\
D2R~\cite{jo2026depth}
& \textbf{100.0} & .959 & .870 & .524 & .782 & .805 & 2.69 & .082 \\
FLUX.3-Klein~\cite{bfl2026flux3klein}
& 85.7 & .771 & .698 & .326 & \underline{.873} & .827
& 4.66 & .316 \\
Qwen-Image-2.1-Turbo~\cite{qwen2026image21turbo}
& \underline{98.2} & \underline{.975} & \textbf{.950}
& .529 & \textbf{.911} & \textbf{.860} & 2.64 & .078 \\

\midrule
\rowcolor{gray!15}
\multicolumn{9}{@{}l}{\textbf{(b) Multi-view and video}} \\
MVInpainter~\cite{cao2024mvinpainter}
& \textbf{100.0} & .657 & .552 & \underline{.609}
& .288 & .702 & .38 & .017 \\
VACE~\cite{jiang2025vace}
& 89.3 & .629 & .584 & .510 & .410 & .711 & 2.38 & .054 \\
Fillerbuster~\cite{weber2025fillerbuster}
& 85.7 & .577 & .455 & .520 & .295 & .693 & .44 & .039 \\
Omni-3DEdit~\cite{liyi2026omni}
& 46.4 & .354 & .271 & .318 & .161 & .613 & 4.43 & .206 \\

\midrule
\rowcolor{gray!15}
\multicolumn{9}{@{}l}{\textbf{(c) 3D-based}} \\
TRELLIS~\cite{xiang2025structured}
& 91.1 & .682 & .593 & .523 & .489 & .795
& .34 & \textbf{.002} \\
Gen.\ Obj.\ Insertion~\cite{zhong2025generative}
& 26.8 & .202 & .159 & .222 & .127 & .611 & 1.40 & .100 \\
InstaInpaint~\cite{you2026instainpaint}
& 66.1 & .579 & .468 & .417 & .334 & .679 & .49 & .071 \\

\midrule
\rowcolor{ForestGreen!12}
\textbf{ReFOCUS (Ours)}
& \textbf{100.0}
& .918
& .789
& \textbf{.644}
& .688
& \underline{.843}
& \textbf{.16}
& \underline{.014} \\
\bottomrule
\end{tabular}%
}
\end{table}

\section{Additional Qualitative Results}
\label{sec:apx_qual}

\subsection{Rendered Scenes}
\label{sec:apx_qual_se3d}
\begin{figure}[t]
\centering
\includegraphics[width=\textwidth]{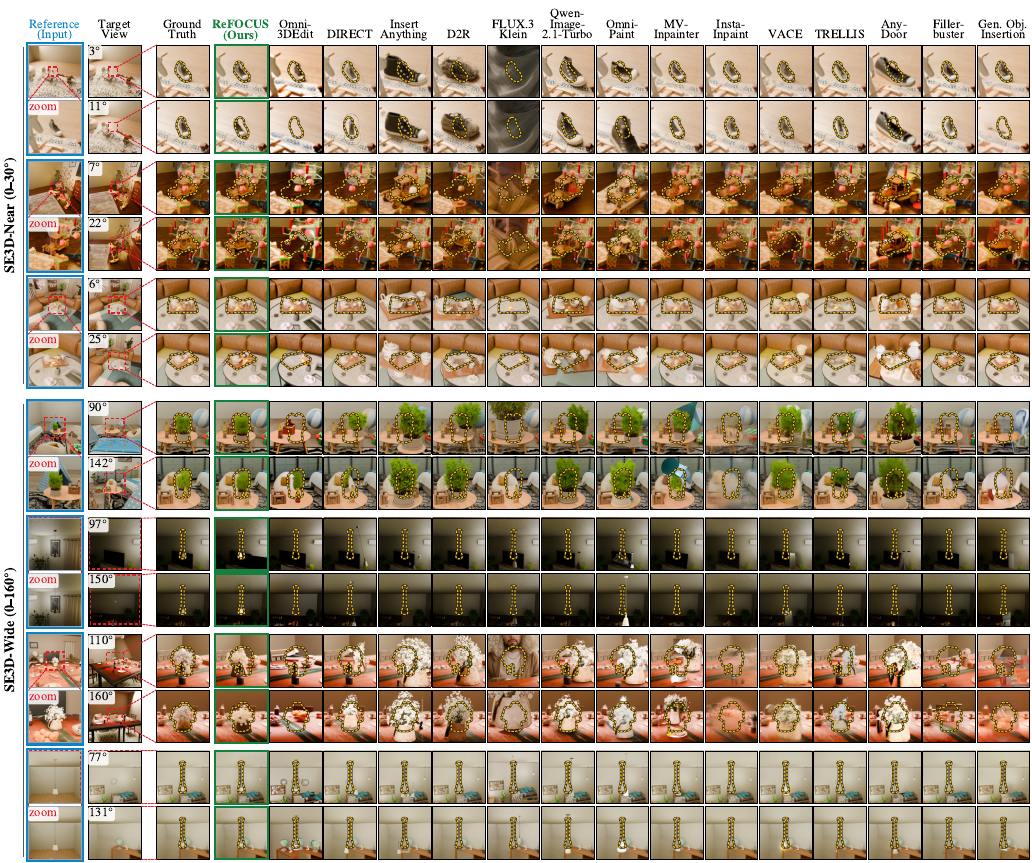}
\caption{\textbf{Additional qualitative comparisons on SE3D-Near and SE3D-Wide.} The layout follows Fig.~\ref{fig:qualitative_comparison} across all $14$ baselines, with the three methods omitted from the main figure (AnyDoor, Fillerbuster, and Gen.\ Obj.\ Insertion) shown in the last three columns. Below each full reference image is a zoomed-in crop of the reference object. The viewing angle relative to the reference is indicated on each target view; seven of the eight SE3D-Wide rows are at $\ge 90^\circ$. The dashed outline marks the ground-truth object mask, drawn slightly outside its boundary so that thin structures remain visible. Scenes are selected without overlap with Fig.~\ref{fig:qualitative_comparison}.}
\label{fig:apx_qual_se3d}
\end{figure}

Fig.~\ref{fig:apx_qual_se3d} presents qualitative comparisons on seven additional scenes not shown in Fig.~\ref{fig:qualitative_comparison} (three from SE3D-Near and four from SE3D-Wide) across all $14$ baselines. Seven of the eight SE3D-Wide target rows are separated by $90^\circ$ or more from the reference view. In five of these wide-angle rows, Omni-3DEdit leaves the target region completely empty (the potted plant at $90^\circ$, the pendant light at $97^\circ$ and $150^\circ$, and the flower vase at $110^\circ$ and $160^\circ$), while in the bedroom scene ($77^\circ$ and $131^\circ$) it duplicates existing room objects such as wall clocks and globes. Single-view 2D insertion and editing models tend to fill the enlarged placement box, rendering objects such as the sneaker and the potted plant at roughly twice their true size. In these examples, ReFOCUS places each object close to the ground-truth location and scale; its remaining discrepancies are minor appearance differences, such as the vase beneath the white flowers appearing darker than in the ground truth.

\subsection{Real Captures}
\label{sec:apx_qual_real}
\begin{figure}[p]
\centering
\includegraphics[width=\textwidth]{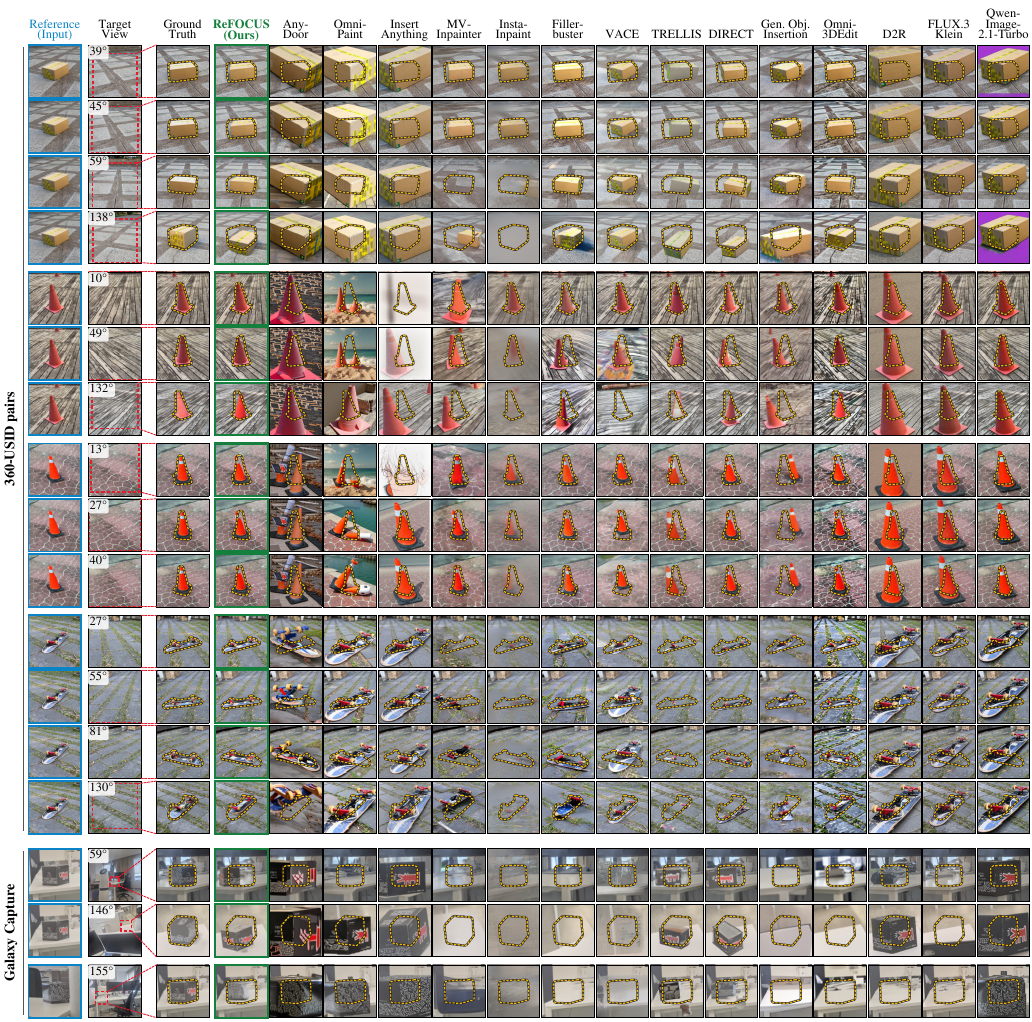}
\caption{\textbf{Qualitative comparison on real-world captures.} Layout as in Fig.~\ref{fig:realcap} across all $14$ baselines: all $14$ target views of the four 360-USID photo pairs (sorted by viewing angle within each scene) and two views of the Galaxy S24+ capture ($59^\circ$ paired with the reference view of Table~\ref{tab:realcap}, and $155^\circ$ paired with the reference view of Fig.~\ref{fig:realcap}).}
\label{fig:apx_qual_real}
\end{figure}

Fig.~\ref{fig:apx_qual_real} compares ReFOCUS against all $14$ baselines across all $14$ target views of the four 360-USID photo pairs and two views of the Galaxy S24+ capture: $59^\circ$ paired with the reference view from Table~\ref{tab:realcap}, and $155^\circ$ paired with the reference view from Fig.~\ref{fig:realcap}. ReFOCUS inserts the reference object at a consistent position, scale, and viewpoint in all $16$ views, whereas Omni-3DEdit omits the object in wide-angle 360-USID views and leaves both Galaxy views completely empty. While 2D insertion and editing baselines retain the object in most views, the reference-only placement boxes span most of the image on 360-USID (Appendix~\ref{sec:apx_boxes}); because these methods tend to fill the provided box, the carton, cones, and skateboard appear noticeably larger than in the ground truth.

\subsection{Stages of Reframing}
\label{sec:apx_qual_stages}
\begin{figure}[t]
\centering
\includegraphics[width=\textwidth]{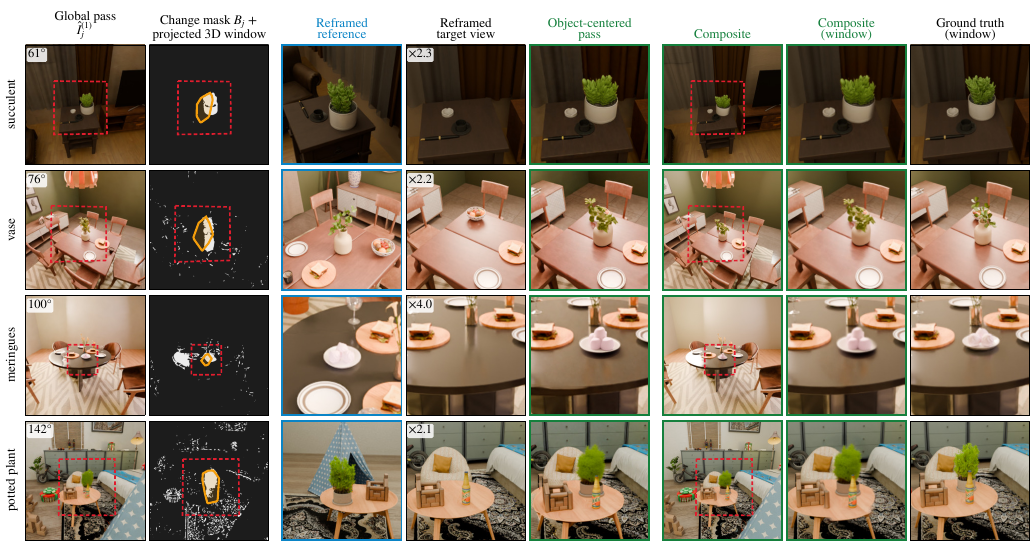}
\caption{\textbf{Intermediate results of geometry-aligned reframing on four SE3D-Wide views.} The first column indicates the viewing angle relative to the reference alongside the global pass $\hat{I}_j^{(1)}$. \textbf{Red dashed box:} field of view of the virtual camera mapped back into the original image. \textbf{White:} binary change mask $B_j$ extracted from the global pass. \textbf{Orange:} projected 3D window. The tag in the top-left corner of each reframed target view denotes the zoom factor ($2.1\times$--$4.0\times$). The composite warps the object-centered output back via $H_j^{-1}$ and blends it inside the paste region while keeping the input view outside; the last two columns show zoomed-in crops of the composite and ground truth within the reframed window.}
\label{fig:apx_qual_stages}
\end{figure}

Fig.~\ref{fig:apx_qual_stages} illustrates the intermediate stages of geometry-aligned reframing across four SE3D-Wide views spanning $61^\circ$--$142^\circ$ (\texttt{succulent}, \texttt{vase}, \texttt{meringues}, and \texttt{potted plant}): the global pass $\hat{I}_j^{(1)}$, the change mask $B_j$ overlaid with the projected 3D window, the reframed reference and target inputs, the object-centered pass, and the final composite. Reframing enlarges the target object by $2.1\times$ to $4.0\times$, so the object-centered pass generates the object at a higher effective resolution before it is warped back into the full frame. In the third row ($100^\circ$, \texttt{meringues}), $B_j$ also flags spurious background changes to the left of the plate; however, because candidate 3D windows are scored by projecting 3D points against $B_j$ (Appendix~\ref{sec:apx_calib}), the selected window remains on the target object. Outside the feathered paste region, the composite preserves the original object-free input image unchanged.

\subsection{Downstream 3D Reconstruction}
\label{sec:apx_qual_recon}
\begin{figure}[t]
\centering
\includegraphics[width=\textwidth]{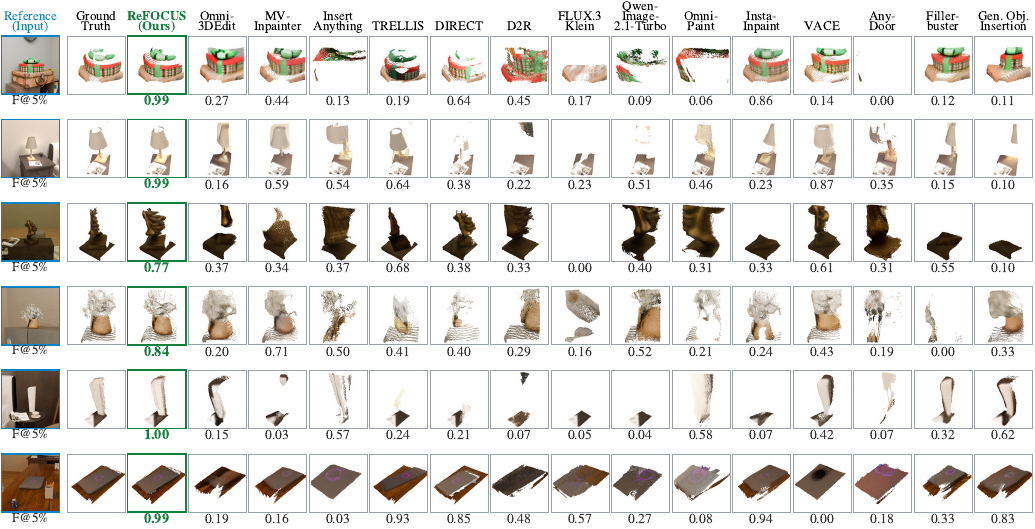}
\caption{\textbf{Additional downstream 3D reconstructions on SE3D-Wide.} Layout as in Fig.~\ref{fig:downstream_3d} across all $14$ baselines: object point clouds extracted from VGGT-1B reconstructions of each method's nine generated target views, rendered $30^\circ$ away from the reference viewing direction. Numbers below each render denote object $\text{F@}5\%$ evaluated against the reconstruction from the ground-truth views. Representative scenes are selected from SE3D-Wide without overlap with Fig.~\ref{fig:downstream_3d}.}
\label{fig:apx_qual_recon}
\end{figure}

Fig.~\ref{fig:apx_qual_recon} presents downstream 3D reconstructions across six additional SE3D-Wide scenes for ReFOCUS and all $14$ baselines. Following Fig.~\ref{fig:downstream_3d}, the nine generated target views of each method are reconstructed using VGGT-1B, and the extracted object point clouds are rendered from a novel viewpoint ($30^\circ$ away from the reference direction) that is unseen in the input views. In these six scenes, ReFOCUS reaches $\text{F@}5\%$ scores between $0.77$ and $1.00$. In contrast, Omni-3DEdit yields sparse or missing point clouds ($\text{F@}5\%$ $0.15$--$0.37$) because it omits the object in wide-angle target views, while single-view 2D editors produce fragmented or distorted reconstructions due to cross-view inconsistency. Some baselines vary widely across scenes (for example, InstaInpaint reaches $0.86$ and $0.94$ on the first and last rows but drops to $0.07$ on the fifth row).

\begin{figure}[p]
\centering
\includegraphics[width=\textwidth]{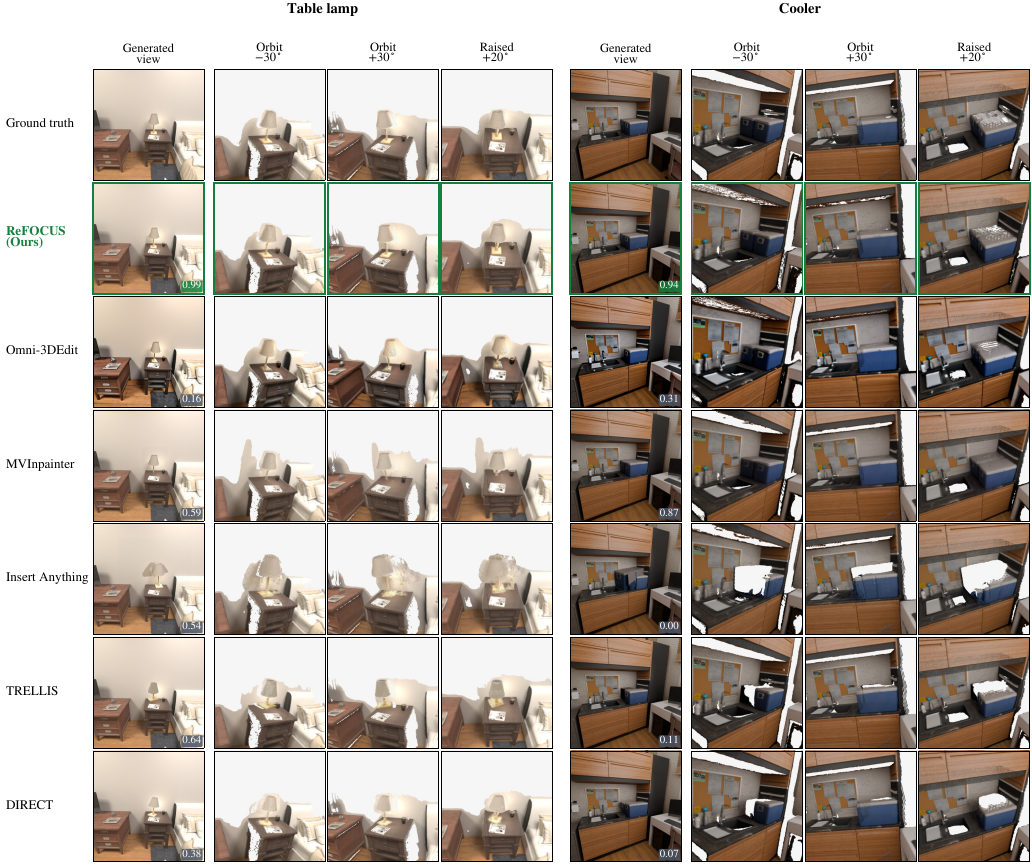}
\caption{\textbf{Multi-view scene reconstructions on SE3D-Wide (1/2).} Full scene point clouds (object and background) reconstructed by VGGT-1B from nine generated target views on \texttt{table lamp} (left) and \texttt{cooler} (right), comparing ReFOCUS against representative baselines across three novel viewpoints ($\text{Orbit }-30^\circ$, $\text{Orbit }+30^\circ$, and $\text{Raised }+20^\circ$). Values in the bottom-right corner of the first column denote object $\text{F@}5\%$. White regions correspond to background areas unobserved across the nine input views.}
\label{fig:apx_qual1_3d}
\end{figure}

\begin{figure}[p]
\centering
\includegraphics[width=\textwidth]{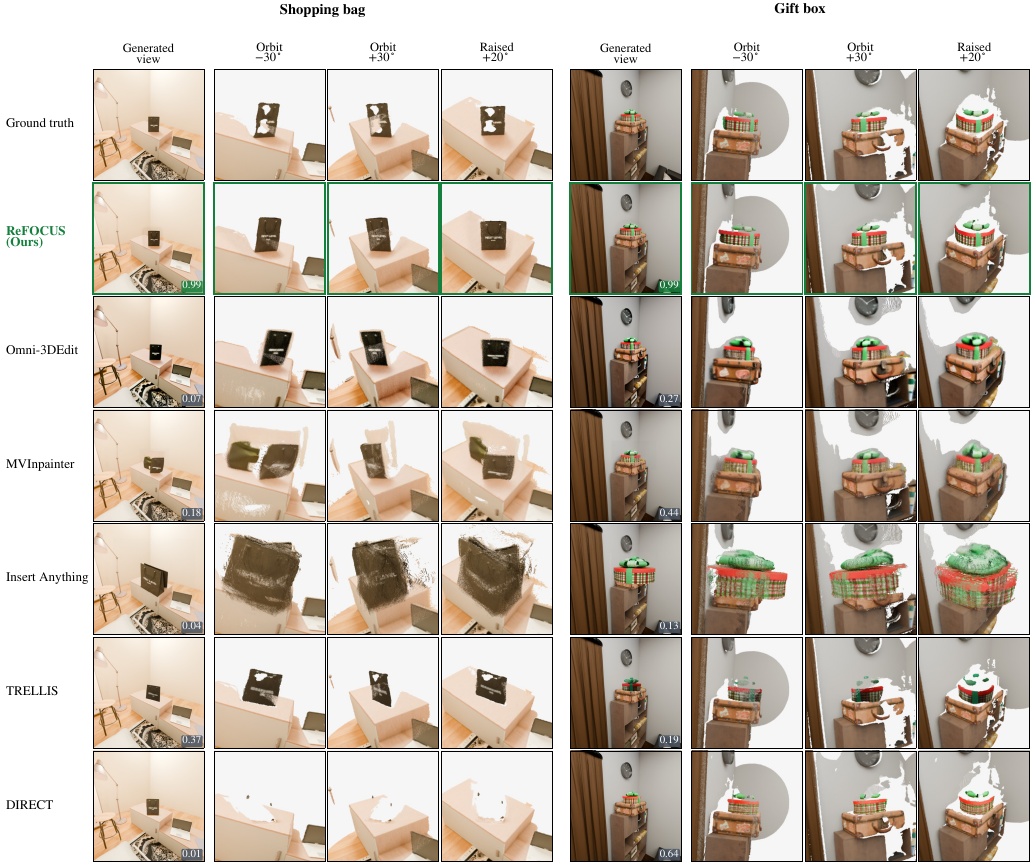}
\caption{\textbf{Multi-view scene reconstructions on SE3D-Wide (2/2).} Full scene point clouds (object and background) reconstructed by VGGT-1B on \texttt{shopping bag} (left) and \texttt{gift box} (right); layout and camera viewpoints follow Fig.~\ref{fig:apx_qual1_3d}.}
\label{fig:apx_qual2_3d}
\end{figure}

Figs.~\ref{fig:apx_qual1_3d} and~\ref{fig:apx_qual2_3d} further visualize full scene reconstructions (combining the inserted object and surrounding background) across four representative scenes (\texttt{table lamp}, \texttt{cooler}, \texttt{shopping bag}, and \texttt{gift box}), comparing ReFOCUS against representative baselines from each group (Omni-3DEdit, MVInpainter, Insert Anything, TRELLIS, and DIRECT) across three novel viewpoints ($\text{Orbit }-30^\circ$, $\text{Orbit }+30^\circ$, and $\text{Raised }+20^\circ$). In these four scenes, ReFOCUS preserves object geometry, scale, and surface contact across the three viewpoints ($\text{F@}5\%$ $0.94$--$0.99$), whereas competing baselines exhibit missing geometry, flattened surfaces, or floating artifacts under novel camera angles. Animated orbital renderings of both object-level and full-scene reconstructions are provided in the supplementary video.

\subsection{WederOOD Qualitative Results}
\label{sec:apx_wederood_qual}
\begin{figure}[p]
\centering
\includegraphics[width=\textwidth]{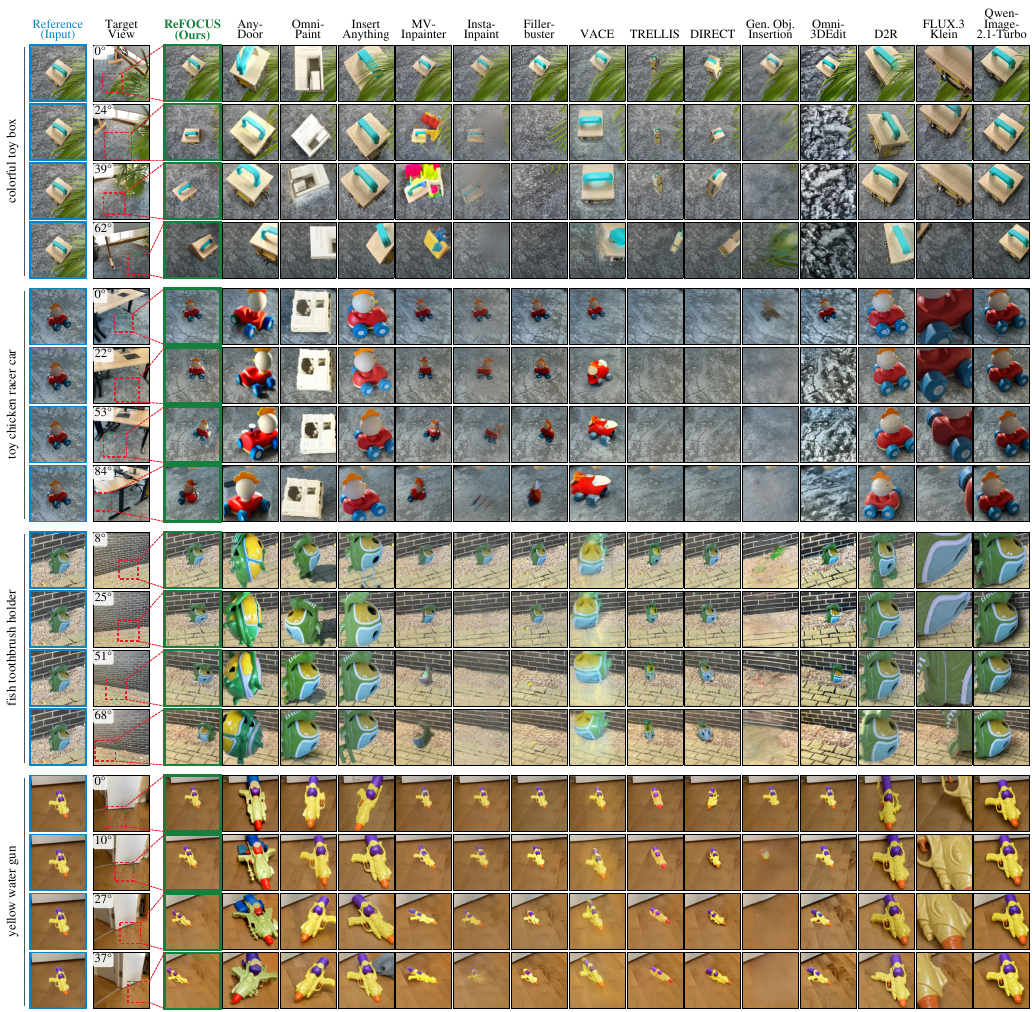}
\caption{\textbf{WederOOD qualitative results (1/2).} Four objects from Table~\ref{tab:apx_wederood} (yellow water gun, fish toothbrush holder, toy chicken racer car, and colorful toy box), with four target views per object sorted by viewing angle alongside all $14$ baselines. No ground truth exists. Each crop shows the reference-derived placement box enlarged by $2.5\times$, identical across all columns. Eight objects ($32$ views) are randomly sampled from the $56$ evaluated views in Table~\ref{tab:apx_wederood}.}
\label{fig:apx_wederood_qual}
\end{figure}

\begin{figure}[p]
\centering
\includegraphics[width=\textwidth]{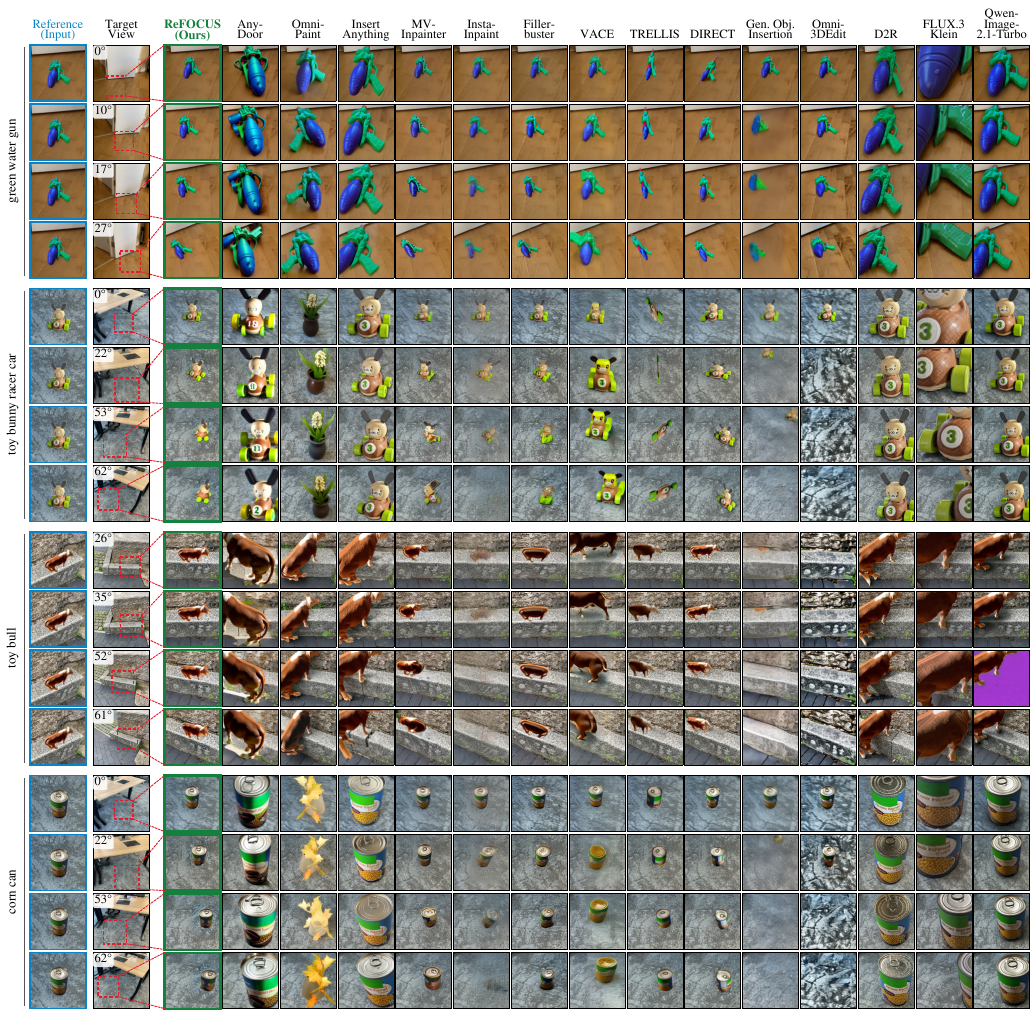}
\caption{\textbf{WederOOD qualitative results (2/2).} Four additional objects from Table~\ref{tab:apx_wederood} (green water gun, toy bunny racer car, toy bull, and corn can); layout and crop settings follow Fig.~\ref{fig:apx_wederood_qual}.}
\label{fig:apx_wederood_qual2}
\end{figure}

Figs.~\ref{fig:apx_wederood_qual} and~\ref{fig:apx_wederood_qual2} present $32$ of the $56$ WederOOD target views evaluated in Table~\ref{tab:apx_wederood}, covering eight of the $14$ objects across five Weder et al.\ scenes from $0^\circ$ to $84^\circ$ alongside all $14$ baselines. Because no ground-truth target images exist, each row displays the reference input, the object-free target crop, and the synthesized outputs. Omni-3DEdit retains the object in $16$ of these $32$ views (VLM presence $p\ge 5$); in most of the remaining views, it either leaves the placement region empty or fills it with noisy background texture (e.g., on the colorful toy box, chicken and bunny racer cars, toy bull, and corn can). Single-view insertion and editing baselines generally preserve the object but render it substantially larger than implied by the reference geometry: the median $\mathrm{Size}$ is $2.6$--$2.8$ for AnyDoor, Insert Anything, D2R, and Qwen-Image-2.1-Turbo (roughly $6\times$ the expected projected area) and $4.7$ for FLUX.3-Klein (over $25\times$ the expected area). OmniPaint also replaces two objects with unrelated semantics (substituting a potted plant for the bunny racer car and yellow leaves for the corn can). ReFOCUS preserves the object across all $32$ displayed views at the expected scale (median $\mathrm{Size}$ $0.15$, and $0.16$ across all $56$ views in Table~\ref{tab:apx_wederood}) while rotating it consistently with the target viewpoint. Within this small sample (56 views, 14 objects, 7 scenes), the results are consistent with generalization to unseen real scenes and objects.

\subsection{Generated Scenes}
\label{sec:apx_qual_gen}

\paragraph{Why generated scenes.}
Our out-of-distribution sets are held out from the training data of ReFOCUS, but not necessarily from that of the strongest baselines. FLUX.3-Klein and Qwen-Image-2.1-Turbo do not disclose their training data, and most of our out-of-distribution scenes and objects come from public datasets (Weder, NAVI, Remove360, 360-USID) that these models may have seen. For them, an out-of-distribution test may in fact be in-distribution. We therefore also test on scenes and objects that did not exist before this work: three sets that we generated with OpenAI's GPT image generation after all compared models had been released (Table~\ref{tab:apx_gen_prompts}). The styles (an anime cyberpunk alley, an underwater research station, a needle-felted miniature kitchen) are also far from the training scenes of ReFOCUS.

\paragraph{Sets.}
The \emph{neon hacker} and \emph{underwater robot} sets each consist of one image with the object and object-free views of the same place at nominal azimuths, and each object-free view comes with a proposed insertion box. We use three target views for each set. The \emph{felt mole} set uses eight views of an empty miniature kitchen, generated one by one from a master view with prompts that fix the room layout, the lighting, and the camera height. Its reference is the front view with a felt mole pasted in, cut out of a generated character turnaround sheet. We use five target views at $20^\circ$--$156^\circ$. The generated views are not renders of one 3D scene. Their cameras are VGGT estimates, and for the underwater robot the estimated angles ($2^\circ$--$3^\circ$) disagree with the nominal azimuths. There is no ground truth, so we show these sets only qualitatively. All methods receive the same inputs. Box-conditioned methods receive the proposed box (neon hacker, underwater robot) or the projection of the 3D box lifted from the reference (felt mole), as in our other sets.

\begin{figure}[t]
\centering
\includegraphics[width=\textwidth]{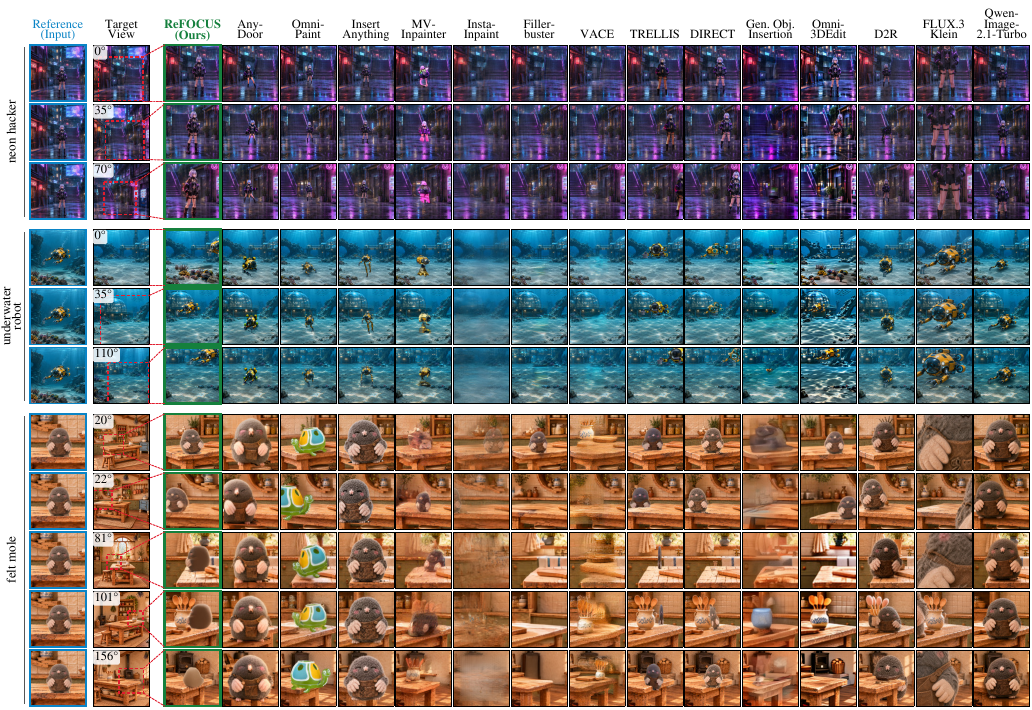}
\caption{\textbf{Generated scenes} (Appendix~\ref{sec:apx_qual_gen}). Three sets generated with GPT image generation for this work, comprising 11 target views without ground truth. The angle tag indicates either the nominal azimuth of the set (neon hacker, underwater robot) or the VGGT-estimated angle relative to the reference camera (felt mole). Each crop shows the placement box enlarged $2.5\times$, which is identical across every column; the reference crop is the box of the reference mask enlarged $2\times$.}
\label{fig:apx_qual_gen}
\end{figure}

\paragraph{Observations.}
Fig.~\ref{fig:apx_qual_gen} shows all 15 methods. The felt mole separates them most clearly. ReFOCUS keeps the mole at its reference size and turns it with the viewpoint, showing its back at $101^\circ$ and $156^\circ$. AnyDoor, Insert Anything, D2R, and Qwen-Image-2.1-Turbo paste the same front face into every view, including the view from behind, and draw the mole larger than in the reference. FLUX.3-Klein covers the table with an oversized mole, and OmniPaint inserts a different object. Omni-3DEdit regenerates the whole kitchen and omits the mole at $81^\circ$, $101^\circ$, and $156^\circ$. In the two other sets, the box-conditioned methods place the object inside the proposed box. ReFOCUS does not receive the boxes and places the object solely from the reference: the hacker is rendered at roughly its size in the reference, and the robot is rendered floating in open water as in the reference rather than resting on the seabed. For the underwater robot, the unreliable cameras make this placement hard to judge.

\begin{table}[t]
\centering
\small
\caption{\textbf{Prompts of the generated sets.} All images were generated with OpenAI's GPT image generation. For the miniature kitchen, camera placement is specified per view (shown for view~02).}
\label{tab:apx_gen_prompts}
\begin{tabular}{@{}p{0.16\textwidth}p{0.80\textwidth}@{}}
\toprule
Set & Prompt \\
\midrule
Neon hacker & Anime cyberpunk, a contact sheet of six panels showing the same rainy night alley in a neon-lit Japanese downtown: a ramen stall with red paper lanterns on the left, a staircase leading up to a large anime billboard, vending machines and a pink neon cat sign on the right, wet pavement reflecting the neon lights. Panel 1: a silver-haired girl in a black hooded jacket stands in the alley facing the camera. Panels 2--6: the same alley without any person, seen from azimuths $0^\circ$, $35^\circ$, $70^\circ$, $110^\circ$, and $145^\circ$. \\
\addlinespace[2pt]
Underwater robot & Cinematic underwater science fiction: a sandy seabed with corals, a natural rock arch, and a glass-domed underwater research station connected by tubes, with light rays from the surface. Reference: a yellow-and-black exploration robot with a dome camera and two manipulator arms hovering above the seabed. Background views: the same place without the robot, seen from azimuths $0^\circ$ to $145^\circ$. \\
\addlinespace[2pt]
Felt mole: kitchen & Photoreal miniature diorama interior of a tiny rustic stone cottage kitchen, built as a handmade craft set for a needle-felted wool character world [\dots]. Fixed room layout (identical in every view): [back, left, right, and front walls and the central worktable listed]. Same soft late-morning daylight in every view. Camera height level with the worktable top, lens pointed level, 28\,mm equivalent. The set is completely empty: no characters, no animals, no people. \emph{View 02:} the camera stands in the front-right corner next to the unlit cast-iron stove and looks diagonally toward the back-left corner. \\
\addlinespace[2pt]
Felt mole: object & Character turnaround sheet of a needle-felted wool mole with a pink star-shaped nose and pink paws, wearing a brown felt apron with soil crumbs; front, three-quarter, side, and back views on a plain cream background. \\
\bottomrule
\end{tabular}
\end{table}

\subsection{Failure Cases}
\label{sec:apx_qual_fail}
\begin{figure}[t]
\centering
\includegraphics[width=\textwidth]{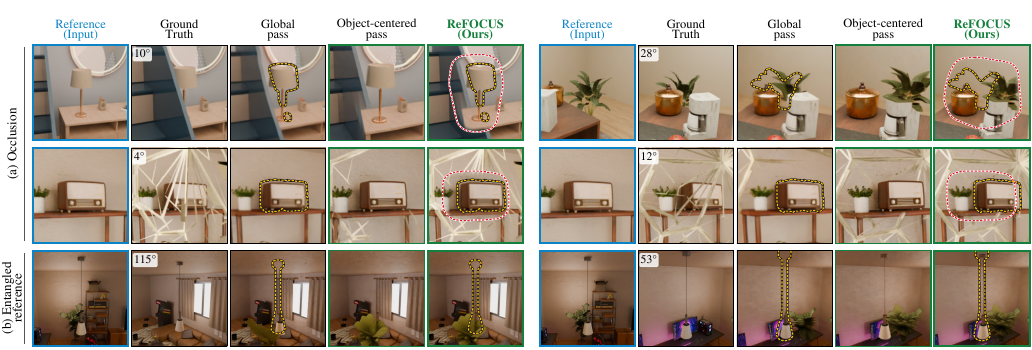}
\caption{\textbf{Failure cases of ReFOCUS.} Each row presents two examples with five columns per example; the viewing angle relative to the reference camera is shown in the Ground Truth cell. \textbf{Global pass:} initial output without reframing. \textbf{Object-centered pass:} output synthesized in the reframed view prior to paste-back. \textbf{ReFOCUS (Ours):} final composited output. \textbf{Yellow dashed outline:} ground-truth object mask. \textbf{Red-and-white dashed outline:} paste-back region. \textbf{(a)} Occlusion failures on SE3D-Near (lamp at $10^\circ$, radio at $4^\circ$ and $12^\circ$) and SE3D-Wide (potted plant at $28^\circ$). \textbf{(b)} Reference entanglement failures on SE3D-Wide ($115^\circ$ and $53^\circ$).}
\label{fig:apx_qual_fail}
\end{figure}

Fig.~\ref{fig:apx_qual_fail} illustrates two representative failure modes of ReFOCUS across the global pass, the object-centered pass, and the final composited output (stages as in Appendix~\ref{sec:apx_qual_stages}).

\noindent\textbf{(a) Occlusion.} Because ReFOCUS does not explicitly model 3D occlusion ordering, foreground structures within the paste-back region (such as the stair stringer at $10^\circ$ or the lattice bars at $4^\circ$ and $12^\circ$) may not be preserved, and the object-centered pass can alter the occlusion ordering relative to the global pass (as in the kitchen scene at $28^\circ$). Incorporating estimated scene depth during compositing is a natural extension.

\noindent\textbf{(b) Entangled reference.} When the target object overlaps background content in the reference image (e.g., the pendant lamp in front of a potted plant at $115^\circ$ and $53^\circ$), unintended background structures can be propagated to target views; Fig.~\ref{fig:apx_qual_fail}(b) includes examples where such errors already appear in the global pass.

\section{Limitations}
\label{sec:apx_limit}
\begin{itemize}
\item \textbf{Computational cost.} Reframing introduces a second diffusion generation pass alongside a VGGT-1B forward pass, increasing inference time to $35.9$\,s per target view compared with $16.3$\,s for Omni-3DEdit (Appendix~\ref{sec:apx_cost}).
\item \textbf{Dependence on estimated geometry.} Constructing the 3D window relies on estimated depth in the reference view and the change mask produced by the global pass; substantial errors in either component can misplace the object-centered window.
\end{itemize}

\section{Extended Discussion of Related Work}
\label{sec:apx_related}

\subsection{Omni-3DEdit and Other Multi-View Editors}
\label{sec:apx_related_mv}
ReFOCUS builds upon the pretrained Omni-3DEdit backbone and fine-tunes only its LoRA modules, sharing the underlying network architecture and conditioning inputs. The two methods differ in three key respects: training pairs are constructed with wide camera baselines (Appendix~\ref{sec:apx_data_stats}), the training objective balances foreground object pixels against the background (Sec.~\ref{sec:loss}), and inference incorporates a second object-centered pass via geometry-aligned reframing (Sec.~\ref{sec:reframing}). The upper block of Table~\ref{tab:ablation} isolates the contributions of the latter two components.

Beyond the attributes summarized in Table~\ref{tab:comparison}, other recent multi-view editors, including Coupled Diffusion Sampling~\cite{alzayer2026coupled}, TINKER~\cite{zhao2025tinker}, and JointEdit3D~\cite{zhu2026jointedit3d}, differ from ReFOCUS in how they achieve cross-view consistency. Coupled Diffusion Sampling is training-free: it jointly samples a pretrained 2D editor and a multi-view diffusion model while pulling their intermediate estimates toward one another, imposing consistency solely at inference time. Its evaluations focus on spatial editing, stylization, and relighting rather than inserting a new object. TINKER fine-tunes an image editor to transfer an edit across views and then interpolates the remaining views using a depth-conditioned video model prior to 3DGS optimization. JointEdit3D performs asymmetric latent inpainting within the joint RGB--geometry latent space of a video backbone, jointly generating the remaining edited RGB views and 3D geometry along an ordered source video without taking camera poses as input. Thus, both TINKER and JointEdit3D rely on an ordered video sequence along a continuous camera trajectory. By contrast, ReFOCUS operates on an unordered set of posed views whose baselines reach up to $160^\circ$, generating all target views jointly via camera conditioning. In our ablation, wide-angle object persistence improves mainly through fine-tuning this multi-view backbone with the balanced loss (Table~\ref{tab:ablation}), and ReFOCUS further refines every view around the inserted object in a second, object-centered pass, which is a geometry-aligned reframing step absent from all three methods.

\subsection{Region-Weighted Training Objectives}
\label{sec:apx_related_loss}
Weighting the foreground object region more strongly than the background has been explored in single-image and video insertion~\cite{li2026insertfuse,chen2025omniinsert}. To compare these objectives with ReFOCUS in a unified notation, let $e_i$ denote the squared prediction error at latent position $i$ of a target view (the velocity error for flow-matching models) and $m_i \in \{0,1\}$ denote the binary region mask at that position. In this notation, ReFOCUS (Sec.~\ref{sec:loss}) minimizes
\begin{equation}
\mathcal{L} = \alpha \, \frac{\sum_i m_i e_i}{\sum_i m_i} + (1-\alpha) \, \frac{\sum_i (1-m_i) \, e_i}{\sum_i (1-m_i)}, \qquad \alpha = \tfrac{1}{2},
\label{eq:apx_related_loss}
\end{equation}
separately for each target view, where $m$ is the ground-truth instance mask of the inserted object in that view.

Prior methods formulate region weighting differently. OmniInsert~\cite{chen2025omniinsert} adds a subject-focused term to the flow-matching loss with equal weight, which reduces to $\mathcal{L} \propto \sum_i (1+m_i)\,e_i$ with a tracked subject mask $m$; while foreground tokens receive twice the per-token weight, the objective applies a single global normalization across all spatial positions, so the subject's total gradient contribution still shrinks in proportion to its projected area. InsertFuse~\cite{li2026insertfuse} normalizes the foreground and background regions by their respective areas as in Eq.~\eqref{eq:apx_related_loss} and combines them with $\lambda_{\text{ins}}=3$ and $\lambda_{\text{bg}}=1$ (equivalent to $\alpha = 3/4$) for single-image insertion using the ground-truth insertion mask. JointEdit3D~\cite{zhu2026jointedit3d} likewise combines separately normalized edit and background terms with $\alpha = 1/2$ across both its RGB and geometry latents (with the geometry loss weighted by $1.5$). However, rather than using an instance mask from data annotations, JointEdit3D derives $m$ by thresholding the normalized latent difference $d_i$ between the source and edited videos ($d_i > 0.15$) and additionally weights positions inside the mask by $1 + 5d_i$.

Normalizing each region by its own area with a fixed mixing weight $\alpha$ is thus shared with InsertFuse and JointEdit3D. ReFOCUS differs in where and how this normalization is applied: inside a multi-view generator, independently for every target view, using the object's instance mask. Consequently, a distant or grazing-angle target view in which the object occupies only a small fraction of the image contributes just as much foreground error signal as a close-up view, so small or wide-angle object projections are not down-weighted. With identical training data and optimization steps, switching to this per-view area-balanced objective alone raises the object presence rate on SE3D-Wide from $88.2\%$ to $97.1\%$ (Table~\ref{tab:ablation}).

\subsection{Second-Pass Refinement and Camera-Aware Cropping}
\label{sec:apx_related_refine}
HierEdit~\cite{zhang2026hieredit} and ReFocusEraser~\cite{zheng2026refocuseraser} both refine a local region of a single image in a second pass. In multi-view object insertion, however, the refined crops must depict the exact same 3D object consistently across all target cameras; ReFOCUS achieves this by deriving all views from a single shared 3D window and regenerating them jointly (Sec.~\ref{sec:reframing}). The lower block of Table~\ref{tab:ablation} compares two geometric strategies for reframing a view around this shared window: image-space cropping and projective camera rotation.

While ReFocusEraser~\cite{zheng2026refocuseraser} shares a similar motivation of magnifying a small masked region so that VAE downsampling does not erase fine details, its camera-adaptive zoom operates on a single image in 2D image space, where only isolated single-view plausibility is required. In contrast, ReFOCUS feeds the magnified views into a camera-conditioned multi-view diffusion model, requiring all zoomed views to form a projectively consistent set of pinhole cameras. Rather than cropping around the projected 3D window in image space ($K'_j = A_j K_j$), ReFOCUS keeps each camera center fixed, rotates its optical axis to point directly at the shared 3D window, and scales the focal length by a single common factor across all views (Appendix~\ref{sec:apx_camera}). Because a pure rotation about the camera center induces a 2D homography, each reframed image remains a pinhole projection of the same 3D scene with its principal point at the image center, whereas image-space cropping shifts the principal point away from the center (and outside the frame in $3.6\%$ of SE3D-Wide views). With the same shared 3D window, camera rotation improves performance over cropping ($K'=AK$) on the $45$ views at $\ge 90^\circ$, raising object presence from $97.8\%$ to $100.0\%$, Mask IoU from $0.343$ to $0.389$, and LPIPS from $0.309$ to $0.294$ (Tables~\ref{tab:ablation} and~\ref{tab:ablation_full}).

\end{document}